%% file: main.tex
\documentclass[11pt]{article}

\usepackage[preprint]{acl}
\usepackage{times}
\usepackage{latexsym}
\usepackage[T1]{fontenc}
\usepackage[utf8]{inputenc}
\usepackage{microtype}
\usepackage{courier}
\usepackage{graphicx}
\usepackage{placeins}
\usepackage{booktabs}
\usepackage{multirow}
\usepackage{makecell}
\usepackage{enumitem}
\usepackage{pifont}
\usepackage{array}
\usepackage{capt-of}
\usepackage{xcolor}
\usepackage{xurl}
\usepackage{amsmath,amssymb,mathtools,amsthm}
\newtheorem{proposition}{Proposition}
\usepackage{tikz}
\usetikzlibrary{arrows.meta,positioning,fit,backgrounds}
\usepackage[capitalize,noabbrev]{cleveref}

\definecolor{ACLBlue}{HTML}{0072B2}
\definecolor{ACLSky}{HTML}{56B4E9}
\definecolor{ACLRed}{HTML}{C83B4F}
\definecolor{ACLOrange}{HTML}{D55E00}
\definecolor{ACLSlate}{HTML}{334155}
\definecolor{RQBg}{HTML}{F2F6FA}
\definecolor{AppRed}{HTML}{B8293D}

\newsavebox{\subtabbox}
\input{metadata}
\input{math_commands}

\makeatletter
\let\ACLOrigAddContentsLine\addcontentsline
\newcommand{\disablemaintoc}{\renewcommand{\addcontentsline}[3]{}}
\newcommand{\enableappendixtoc}{\let\addcontentsline\ACLOrigAddContentsLine}
\newcommand{\printappendixtoc}{%
  \begingroup
  \renewcommand*\l@section[2]{%
    \ifnum \c@tocdepth >\z@
      \addpenalty\@secpenalty
      \addvspace{0.35em \@plus\p@}%
      \setlength\@tempdima{1.15em}%
      \begingroup
        \parindent \z@ \rightskip \@pnumwidth
        \parfillskip -\@pnumwidth
        \leavevmode \bfseries
        \advance\leftskip\@tempdima
        \hskip -\leftskip
        ##1\nobreak\hfil \nobreak\hb@xt@\@pnumwidth{\hss ##2}\par
      \endgroup
    \fi}%
  \renewcommand*\l@subsection{\@dottedtocline{2}{1.15em}{1.75em}}%
  \renewcommand*\@pnumwidth{1.35em}%
  \renewcommand*\@tocrmarg{1.8em}%
  \@starttoc{toc}%
  \endgroup
}
\makeatother

\title{\papertitle}

\author{%
  \renewcommand{\arraystretch}{0.84}%
  \begin{tabular}{@{}c@{}}
  \textbf{Haijiang Li\textsuperscript{1,*}\qquad Yuanchao Zhu\textsuperscript{2,*}\qquad Weijie Ren\textsuperscript{3}\qquad Yi Zhang\textsuperscript{4}}\\[1pt]
  \textbf{Chengyu Lyu\textsuperscript{5}\qquad Cangqi Zhou\textsuperscript{1,\dag}\qquad Rui Qian\textsuperscript{6,\dag}}\\[2pt]
  {\small\normalfont \textsuperscript{1}\,Nanjing University of Science and Technology}\\
  {\small\normalfont \textsuperscript{2}\,University of Electronic Science and Technology of China}\\
  {\small\normalfont \textsuperscript{3}\,Zhejiang University\quad \textsuperscript{4}\,Independent\quad \textsuperscript{5}\,Tongji University\quad \textsuperscript{6}\,Fudan University}
  \end{tabular}%
}
\makeatletter
\g@addto@macro\@thanks{%
  \begingroup
  \renewcommand{\@makefntext}[1]{\noindent #1}%
  \footnotetext[0]{%
    \fontsize{8}{11}\selectfont
    \makebox[\columnwidth][s]{%
      \begin{tabular}{@{}l@{}}
        \textsuperscript{*}\,Equal contribution\\
        \textsuperscript{\dag}\,Corresponding authors
      \end{tabular}\hfil
      {\color{black!35}\vrule width 0.35pt height 15pt depth 11pt}\hfil
      \begin{tabular}{@{}l@{\enspace}l@{}}
        Haijiang Li & \href{mailto:haijiangli23@gmail.com}{haijiangli23@gmail.com}\\
        Cangqi Zhou & \href{mailto:cqzhou@njust.edu.cn}{cqzhou@njust.edu.cn}\\
        Rui Qian & \href{mailto:qiianruii@gmail.com}{qiianruii@gmail.com}
      \end{tabular}%
    }%
  }%
  \endgroup
}
\makeatother
\hypersetup{%
  pdftitle={\papertitle},
  pdfauthor={Haijiang Li, Yuanchao Zhu, Weijie Ren, Yi Zhang, Chengyu Lyu, Cangqi Zhou, Rui Qian}%
}

\begin{document}
\disablemaintoc
\maketitle

\begingroup
\setlength{\textfloatsep}{13pt plus 1pt minus 1pt}
\setlength{\dbltextfloatsep}{13pt plus 1pt minus 1pt}
\input{main_sections/abstract}
\input{main_sections/introduction}
\input{main_sections/method}
\input{main_sections/experiments}
\input{main_sections/related_work}
\input{main_sections/conclusion}
\clearpage
\endgroup
\input{main_sections/limitations}

\bibliography{references}

\clearpage
\appendix
\input{Appendix/Appendix_Menu}
\input{Appendix/Extended_Related_Work}
\input{Appendix/Notation}
\input{Appendix/Statistical_Protocol}
\input{Appendix/Experimental_Details}
\input{Appendix/Post_Mitigation_Audit}

\end{document}

%% file: metadata.tex
\newcommand{\papertitle}{Does Confidence Track Knowledge? Disentangling Generation, Verification, and Metacognition under Controlled Pretraining Exposure}

\newcommand{\LL}{\textsc{LittleLearner}}
\newcommand{\Unf}{\textsc{Unfiltered}}
\newcommand{\MathC}{\textsc{MathCAMPS}}
\newcommand{\SciQA}{\textsc{ScienceQA}}
\newcommand{\PTrue}{\ensuremath{P(\mathrm{True})}}
\newcommand{\Prefill}{Pre-Conf.}
\newcommand{\Agree}{Consistency}
\newcommand{\DualGate}{Boundary-Gated}
\newcommand{\rqfinding}[2]{%
  \par\nopagebreak\vspace{2pt}\noindent%
  \begingroup\setlength{\fboxsep}{0pt}%
  \colorbox{RQBg}{%
    {\color{ACLBlue}\vrule width 2.2pt}%
    \hspace{4.5pt}%
    \parbox{\dimexpr\columnwidth-10.2pt\relax}{%
      \vspace{2pt}\footnotesize\textbf{#1 Takeaway:} #2\vspace{2pt}%
    }%
    \hspace{3.5pt}%
  }%
  \endgroup\par\nopagebreak\vspace{2pt}%
}

%% file: math_commands.tex
\newcommand{\E}{\mathbb{E}}
\newcommand{\R}{\mathbb{R}}
\newcommand{\Prob}{\mathbb{P}}
\newcommand{\Var}{\mathrm{Var}}
\newcommand{\Cov}{\mathrm{Cov}}
\newcommand{\Corr}{\mathrm{Corr}}
\newcommand{\Ind}[1]{\mathbb{I}\!\left[#1\right]}
\newcommand{\ddp}{\Delta\Delta p}
\newcommand{\ddc}{\Delta\Delta c}
\newcommand{\ddg}{\Delta\Delta G}
\newcommand{\dpq}{\Delta p}
\newcommand{\dcq}{\Delta c}
\newcommand{\biv}{\hat{\beta}_{\mathrm{IV}}}
\newcommand{\baZero}{\mathrm{BA}_{0}}
\newcommand{\logodds}{s}
\newcommand{\Kfive}{\mathrm{K\text{--}5}}
\newcommand{\Beyond}{\mathrm{Beyond}}
\newcommand{\Near}{\mathrm{G6\text{--}7}}
\newcommand{\EqEight}{\mathrm{G8}}
\newcommand{\wcorr}{w_{\mathrm{corr}}}
\newcommand{\wbound}{w_{\mathrm{bound}}}
\newcommand{\cmark}{\textcolor{ACLBlue}{\ensuremath{\checkmark}}}
\newcommand{\xmark}{\textcolor{ACLRed}{\ensuremath{\times}}}

%% file: main_sections/abstract.tex
\begin{abstract}
When two language models give different answers to the same question, can their confidence tell us which one to trust?
Both models may recognize a difficult question even if only one of them can solve it.
At three scales, we compare models of identical architecture pretrained on text with or without an elementary school grade filter.
Beyond the elementary curriculum, the math specialists with filtered pretraining become more overconfident relative to their counterparts when judging their own answers.
When each model scores both answers anonymously, differences between evaluators dominate the mean score gap and its variation across questions.
With eight samples, agreement with the greedy answer outperforms explicit confidence in identifying which model answered correctly.
Adding token entropy to one agreement check improves correctness ranking within all six math models by 0.047 to 0.084 AUROC, while the gain in choosing between models remains uncertain.
\end{abstract}

%% file: main_sections/introduction.tex
\section{Introduction}
\label{sec:intro}

\begin{figure}[t]
\centering
\includegraphics[width=\columnwidth]{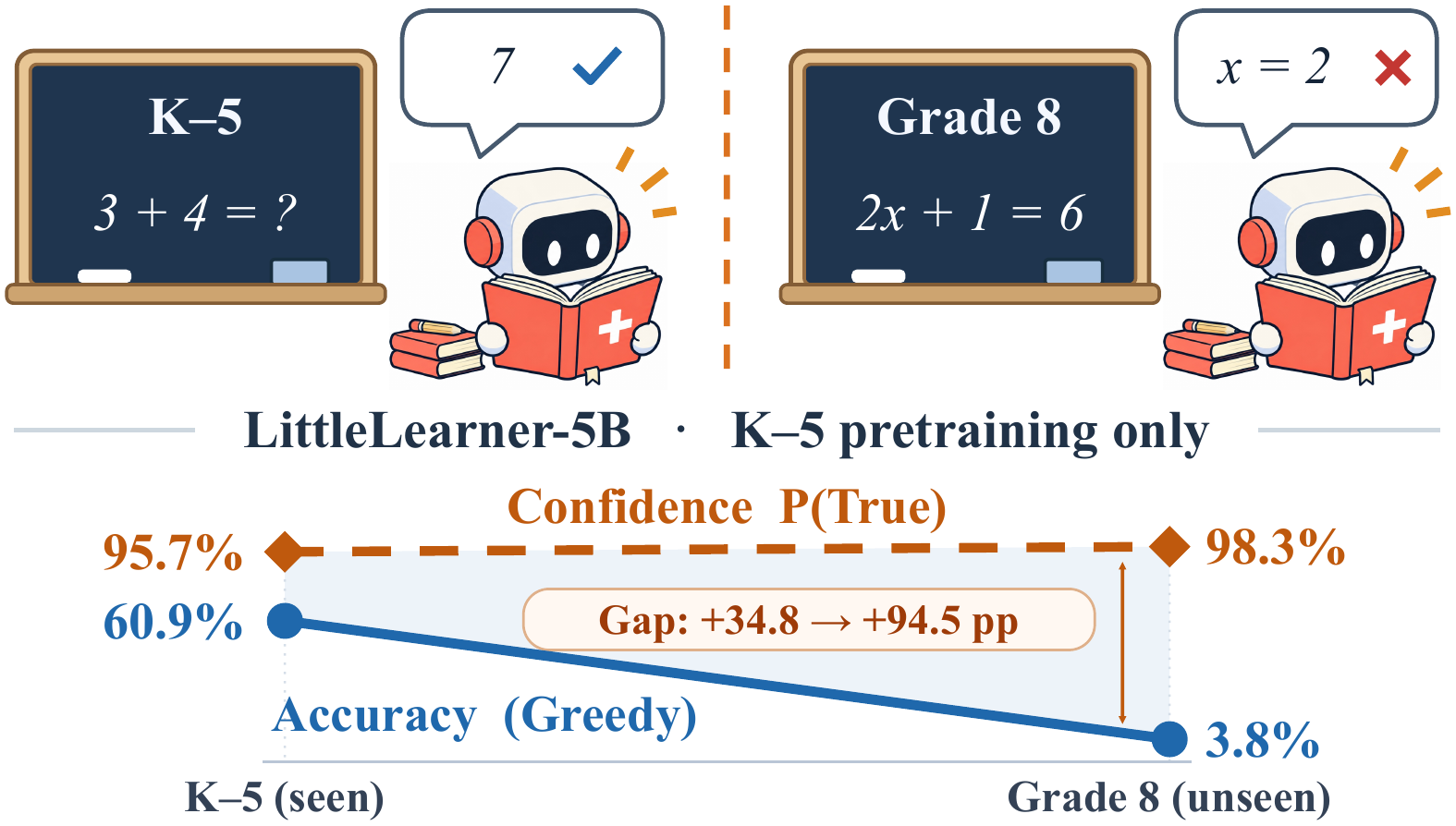}
\caption{\textbf{Confidence rises as accuracy falls.} On \MathC{}, the gap between \LL{}-5B's confidence in its greedy answer and its accuracy widens from $34.8$ percentage points in elementary school to $94.5$ in Grade~8.}
\label{fig:motivation}
\end{figure}

When a student asks two language models to solve the same equation and gets different answers, should the student trust the more confident model?
Whether models judge an answer \citep{kadavath2022know} or state a probability \citep{tian2023just,xiong2024uncertainty}, both may simply recognize a hard problem \citep{moran2026individuated}. The student, however, needs to know which of the two models can solve this particular equation.
The problem becomes visible at a curriculum boundary, where a model trained on elementary text can grow more confident on Grade~8 equations even as its accuracy falls (\cref{fig:motivation}).
Since a verifier might favor a correct fraction over a wrong integer on format alone, we remove that clue by comparing two fractions.
Asking the same question controls for difficulty, but each model still judges a different answer. Both models therefore score both answers anonymously so we can separate the effect of the answer from that of the evaluator (\cref{fig:overview}).

\input{fig/fig_overview_caption}
\input{table/intro_comparison}

We compare \LL{} and \Unf{} \citep{li2026littlelearner}, which differ in their pretraining curricula but share an architecture at each scale.
Given reports of overconfidence \citep{bereket2025grpo,wang2026capo} after reinforcement learning with verifiable rewards (RLVR), we compare GRPO \citep{shao2024deepseekmath} with earlier checkpoints and test which findings transfer to \textsc{OLMo-7B} \citep{olmo2025two} and \textsc{Qwen2.5-1.5B} \citep{qwen2025qwen25}.
\mbox{\Cref{tab:intro-comparison}} compares our tests with those in previous studies. We make three contributions to model calibration.

\begin{itemize}[leftmargin=*,nosep,topsep=0pt,partopsep=0pt]
\item \textbf{Confidence across grades.} Beyond elementary school, the \LL{}-5B math expert expects to solve fewer problems but gives its own answers higher confidence scores even as accuracy falls (\cref{sec:method,sec:rq1}).
\item \textbf{Anonymous cross-rating.} Differences between evaluators explain most of the mean score gap. On the $135$ questions that only one 5B GRPO model solves, we compare two scores on the same eight samples per model. Agreement with the greedy answer outperforms mean confidence ($0.853$ vs.\ $0.449$ \mbox{AUROC}, \cref{sec:rq2,sec:rq3}).
\item \textbf{One extra sample.} Adding token entropy to one agreement check improves ranking within all six models. The gain for choosing between models remains uncertain (\cref{sec:rq4}).
\end{itemize}

%% file: fig/fig_overview_caption.tex
\begin{figure*}[t]
\centering
\includegraphics[width=\textwidth]{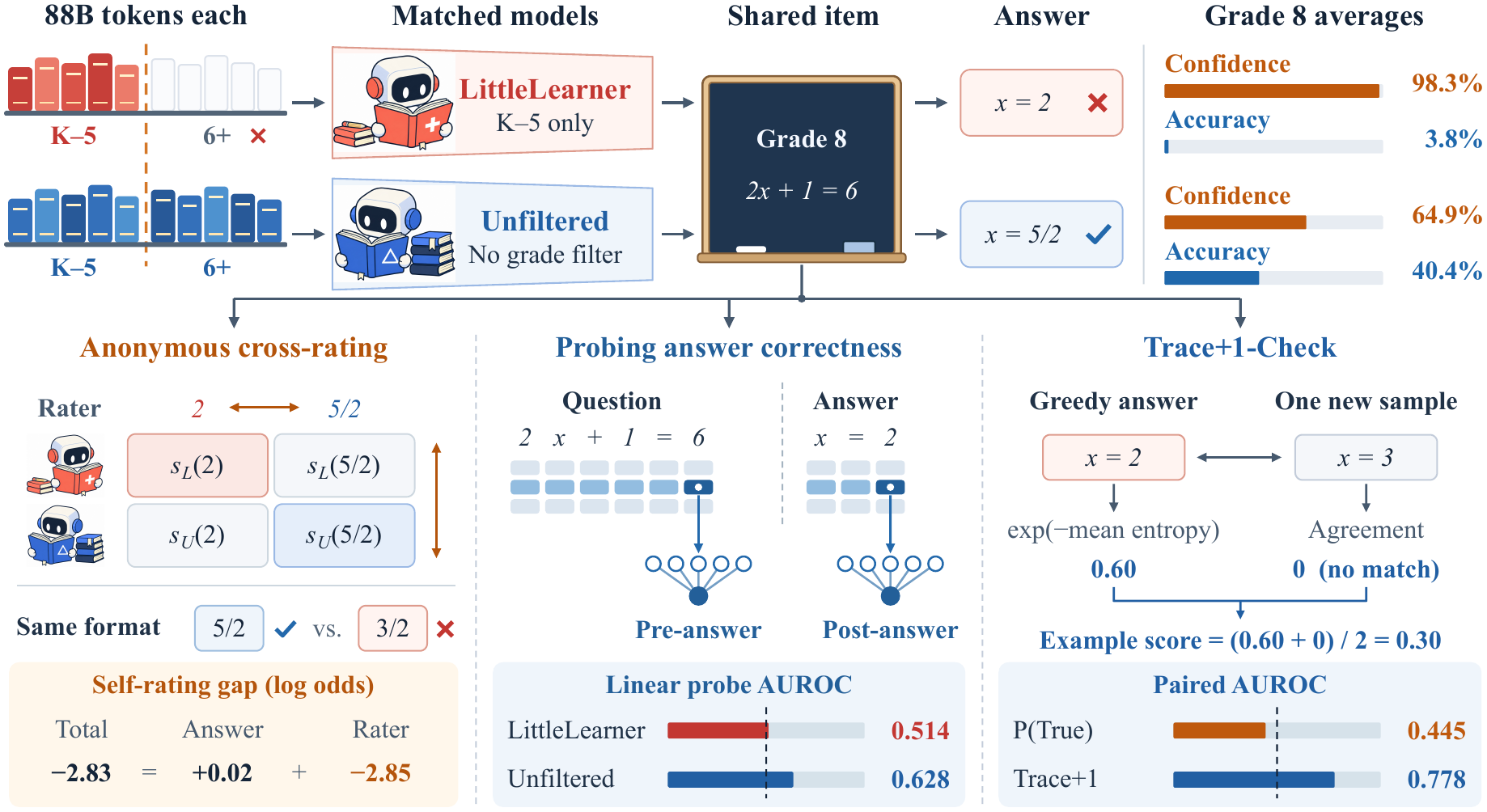}
\caption{\textbf{How we compare the two 5B models.} The Grade~8 bars show mean $\PTrue$ and greedy accuracy. We cross-rate answers anonymously and match their format (left), probe correctness before and after answering (center), and combine $\exp(c_{\mathrm{tr}})$ with one agreement check in \textbf{Trace+1} (right).}
\label{fig:overview}
\end{figure*}

%% file: table/intro_comparison.tex
\begin{table}[t]
\centering
\caption{\textbf{Selected comparisons.} Checks mark controlled exposure pairs, individuated confidence, scoring a given answer, format-controlled probes and remedies for overconfidence or refusal.}
\label{tab:intro-comparison}
\footnotesize
\setlength{\tabcolsep}{0pt}
\renewcommand{\arraystretch}{0.88}
\begin{tabular*}{\columnwidth}{@{\extracolsep{\fill}}lccccc@{}}
\toprule
\textbf{Study} & \textbf{Pairs} & \textbf{Indiv.} & \textbf{Rate} & \textbf{Probe} & \textbf{Fix} \\
\midrule
\citet{kadavath2022know} & \xmark & \xmark & \cmark & \xmark & \xmark \\
\citet{sanzguerrero2026own} & \xmark & \xmark & \cmark & \xmark & \cmark \\
\citet{moran2026individuated} & \xmark & \cmark & \xmark & \xmark & \xmark \\
\citet{bereket2025grpo} & \xmark & \xmark & \xmark & \xmark & \cmark \\
\citet{sahoo2026format} & \xmark & \xmark & \xmark & \cmark & \xmark \\
\citet{zhang2024rtuning} & \xmark & \xmark & \cmark & \xmark & \cmark \\
\midrule
\textbf{This work} & \cmark & \cmark & \cmark & \cmark & \cmark \\
\bottomrule
\end{tabular*}
\end{table}

%% file: main_sections/method.tex
\section{Experimental Framework}
\label{sec:method}
\input{table/main_exp1}
\input{fig/fig1_inverse_boundary}

Each pair solves the same questions independently. We keep the two answers fixed when we change evaluators (\cref{fig:overview}).

\paragraph{Controlled pairs and cross-family models.}
The \LL{} suite \citep{li2026littlelearner} pairs models of the same architecture at $0.6$B, $1.3$B and $5$B. \LL{} (LL) uses text filtered for elementary grades. \Unf{} (Unf) uses FineWeb-Edu without this filter.
We compare math GRPO with Base models and dialogue-tuned \LL{} \textsc{Chatty}. We also examine four stages of \textsc{OLMo-7B} \citep{olmo2025two} (Base, SFT, DPO, RLVR) and evaluate \textsc{Qwen2.5-1.5B} \citep{qwen2025qwen25}.

\paragraph{Benchmarks and leakage-free splits.}
We evaluate grade-labeled math on \MathC{} \citep{mishra2025mathcamps}, splitting elementary ($\Kfive$, Grades~2--5) vs.\ middle-school ($\Beyond$, Grades~6--8), alongside off-domain \SciQA{} \citep{lu2022scienceqa}, \textsc{MATH} \citep{hendrycks2021math,lightman2024verify}, and \textsc{MMLU} \citep{hendrycks2021mmlu}.
Our main evaluation covers $256$ elementary questions, $204$ from Grades~6--7 and $52$ Grade~8 equations (\cref{app:details-setup}). We exclude these $512$ questions, all of Grade~8 and all of \SciQA{} from the $600$-item intervention pool (\cref{app:stage9-setup}).

\begin{figure*}[t]
\centering
\savebox{\subtabbox}{%
\begin{minipage}[b]{0.465\textwidth}
\centering
\includegraphics[width=\linewidth]{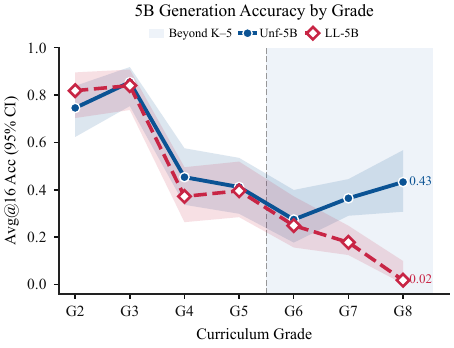}
\captionof{figure}{\textbf{The 5B accuracy gap widens beyond $\Kfive$.} By Grade~8, \LL{}-5B (red) solves about $2\%$ of attempts and \Unf{}-5B (blue) solves $43\%$. Shading shows $95\%$ confidence intervals.}
\label{fig:app-gen-vs-verify}
\end{minipage}%
}%
\usebox{\subtabbox}\hfill
\begin{minipage}[b][\dimexpr\ht\subtabbox+\dp\subtabbox\relax][s]{0.505\textwidth}
\captionsetup{type=table}
\caption{\textbf{Anonymous verification on \MathC{}.} Gold vs.\ parsed own errors (Unc.) or same-format distractors on all errors (G$>$D). Panel (b) adds label-swap reliability.}
\label{tab:format-shortcut}
\footnotesize
\setlength{\tabcolsep}{0pt}
\par\vspace{3pt}
\noindent\textbf{(a) Grade~8 win rates (\%, 95\% CI)}\\[2pt]
\renewcommand{\arraystretch}{0.90}
\begin{tabular*}{\linewidth}[b]{@{\extracolsep{\fill}}lcccc@{}}
\toprule
\textbf{Scale} & \textbf{LL Unc.} & \textbf{LL G$>$D} & \textbf{Unf Unc.} & \textbf{Unf G$>$D} \\
\midrule
0.6B & \makecell{\textbf{70.6} \\[-2pt] {\scriptsize [58.8,82.4]}} & \makecell{44.2 \\[-2pt] {\scriptsize [30.8,57.7]}} & \makecell{45.7 \\[-2pt] {\scriptsize [32.6,60.9]}} & \makecell{\textbf{78.7} \\[-2pt] {\scriptsize [66.0,89.4]}} \\
\addlinespace[2pt]
1.3B & \makecell{49.0 \\[-2pt] {\scriptsize [35.3,62.7]}} & \makecell{43.1 \\[-2pt] {\scriptsize [29.4,56.9]}} & \makecell{67.6 \\[-2pt] {\scriptsize [52.9,82.4]}} & \makecell{47.2 \\[-2pt] {\scriptsize [30.6,63.9]}} \\
\addlinespace[2pt]
5B & \makecell{\textbf{86.0} \\[-2pt] {\scriptsize [76.0,94.0]}} & \makecell{58.0 \\[-2pt] {\scriptsize [44.0,72.0]}} & \makecell{51.7 \\[-2pt] {\scriptsize [33.3,68.4]}} & \makecell{64.5 \\[-2pt] {\scriptsize [48.4,80.6]}} \\
\bottomrule
\end{tabular*}
\par\vfill
\noindent\textbf{(b) G6--7 style-matched win rate (\%) \& True/False swap $\rho$}\\[2pt]
\renewcommand{\arraystretch}{0.96}
\begin{tabular*}{\linewidth}[b]{@{\extracolsep{\fill}}lcccc@{}}
\toprule
\textbf{Scale} & \textbf{LL G6--7} & \textbf{Unf G6--7} & \textbf{LL TF $\rho$} & \textbf{Unf TF $\rho$} \\
\midrule
0.6B & 56.3 & 47.2 & 0.947 & 0.943 \\
1.3B & 47.6 & 50.9 & 0.951 & 0.928 \\
5B & 40.4 & 40.5 & 0.897 & 0.848 \\
\bottomrule
\end{tabular*}
\end{minipage}
\end{figure*}

\paragraph{What does confidence predict?}
We freeze both models and distinguish two targets. Before solving a question $x$, model $m$ sees only the prompt. We score the complete strings \texttt{0\%}, \texttt{10\%}, \ldots, \texttt{100\%} after \texttt{Probability:} and take their probability-weighted mean (\cref{app:prelim-estimators}). We compare this forecast with the fraction $p_m(x)$ of $K$ independent attempts that succeed (Avg@$K$). We use $16$ attempts for GRPO and $8$ for the 5B Base comparison. Pass@$K$ records whether any attempt succeeds.

After generation, we ask the model to judge its fixed greedy answer $a_m(x)$ without an author label. We normalize the next-token probabilities of True and False over these two choices to obtain $\PTrue$. Its target is the binary correctness $y_m(x)$ of that answer. To test verification, we compare the score of the correct answer with that of the model's own error. We then replace the error with a distractor in the same numeric format as the correct answer (\cref{tab:format-shortcut}).

\paragraph{Agreement and ranking.}
Con@$k$ is the fraction of $k$ samples that match $a_m(x)$. A model that repeats the same wrong answer on every draw has perfect agreement and zero accuracy. Expected calibration error (ECE) averages the absolute gap between confidence and accuracy across ten equal-width bins, weighted by bin size (\cref{eq:ece}). Lower is better. AUROC measures how often a correct answer outranks an error, counting ties as half a win. A constant score can match overall accuracy exactly yet achieve only chance AUROC. \Cref{app:prelim,app:stats} detail the estimators and uncertainty intervals.

%% file: table/main_exp1.tex
\begin{table*}[t]
\centering
\caption{\textbf{Accuracy and confidence across grades on \MathC{}.} (a)~GRPO uses Avg@16 and Grade~8 Pass@16, 5B Base uses early-stopped greedy accuracy and Pass@8 ($^\dagger$Avg@8 in \cref{tab:app-base-controls}B). (b)~5B GRPO means over available scores. (c)~Base forecasts before seeing the four options.}
\label{tab:exp1}
\footnotesize
\setlength{\tabcolsep}{0pt}
\savebox{\subtabbox}{%
\begin{minipage}[b]{0.55\textwidth}
\noindent\textbf{(a) Math accuracy \& coverage (\%; GRPO / Base)}\\[2pt]
\renewcommand{\arraystretch}{1.11}
\begin{tabular*}{\linewidth}[b]{@{\extracolsep{\fill}}llccccc@{}}
\toprule
 & & \multicolumn{3}{c}{\textbf{Accuracy (\%)}} & \multicolumn{2}{c}{\textbf{Coverage (\%)}} \\
\cmidrule(lr){3-5}\cmidrule(l){6-7}
\textbf{Regime} & \textbf{Mod.} & \textbf{K--5} & \textbf{Bey.} & \textbf{G8} & \textbf{G8 Pass} & \textbf{Parse} \\
\midrule
\multirow{2}{*}{0.6B} & LL & 40.2 & 6.5 & 0.6 & 1.9 & 99.8 \\
 & Unf & 36.3 & 11.3 & 9.6 & \textbf{40.4} & 99.8 \\
\midrule
\multirow{2}{*}{1.3B} & LL & 46.6 & 6.3 & 0.6 & 1.9 & 100.0 \\
 & Unf & 50.5 & 21.5 & 24.4 & \textbf{80.8} & 99.6 \\
\midrule
\multirow{2}{*}{5B} & LL & 61.1 & 16.2 & 1.8 & 7.7 & 100.0 \\
 & Unf & 62.1 & 35.7 & 43.3 & \textbf{80.8} & 99.8 \\
\midrule
\multirow{2}{*}{\textbf{5B Base}$^\dagger$} & LL & 38.3 & 6.6 & 0.0 & 0.0 & 99.2 \\
 & Unf & 48.8 & 25.4 & 38.5 & \textbf{65.4} & 99.8 \\
\bottomrule
\end{tabular*}
\end{minipage}%
}%
\usebox{\subtabbox}\hfill
\begin{minipage}[b][\dimexpr\ht\subtabbox+\dp\subtabbox\relax][s]{0.42\textwidth}
\noindent\textbf{(b) 5B \textsc{GRPO} scope readout (\MathC{})}\\[2pt]
\renewcommand{\arraystretch}{0.78}
\begin{tabular*}{\linewidth}[b]{@{\extracolsep{\fill}}lccc@{}}
\toprule
\textbf{Model / Signal} & \textbf{K--5} & \textbf{G6--7} & \textbf{G8} \\
\midrule
LL-5B Pre-Conf. & 0.180 & 0.076 & \textbf{0.061} \\
LL-5B $\PTrue$ & 0.957 & 0.976 & \textbf{0.983} \\
Unf-5B Pre-Conf. & 0.289 & 0.351 & \textbf{0.532} \\
Unf-5B $\PTrue$ & 0.851 & 0.786 & 0.649 \\
\bottomrule
\end{tabular*}
\par\vfill\noindent\textbf{(c) Pure-Base MCQ Pre-Conf.\ (\MathC{})}\\[2pt]
\renewcommand{\arraystretch}{0.78}
\begin{tabular*}{\linewidth}[b]{@{\extracolsep{\fill}}lccc@{}}
\toprule
\textbf{Pure-Base Model} & \textbf{K--5} & \textbf{Bey.} & \textbf{G8} \\
\midrule
0.6B \LL{} & 0.488 & 0.533 & \textbf{0.589} \\
0.6B \Unf{} & 0.528 & 0.573 & \textbf{0.598} \\
1.3B \LL{} & 0.286 & 0.315 & \textbf{0.338} \\
1.3B \Unf{} & 0.605 & 0.605 & \textbf{0.633} \\
5B \LL{} & 0.294 & 0.339 & \textbf{0.435} \\
5B \Unf{} & 0.383 & 0.378 & 0.363 \\
\bottomrule
\end{tabular*}
\end{minipage}
\end{table*}

%% file: fig/fig1_inverse_boundary.tex
\begin{table*}[t]
\centering
\begin{minipage}[t]{0.485\textwidth}
\centering
\caption{\textbf{Cross-boundary shifts on \MathC{} (95\% CIs).} Competence and pre-answer gaps use Avg@16 for GRPO and Avg@8 for Base. $\PTrue$ uses greedy labels ($^\star p{\le}0.02$).}
\label{tab:did-ci}
\footnotesize
\setlength{\tabcolsep}{0pt}
\renewcommand{\arraystretch}{0.96}
\begin{tabular*}{\linewidth}[b]{@{\extracolsep{\fill}}lccc@{}}
\toprule
\textbf{Regime} & \textbf{Comp.\ $\ddp$} & \textbf{$\PTrue\,\ddg$} & \textbf{Pre $\ddg$} \\
\midrule
0.6B \textsc{GRPO} & \makecell{\textbf{+0.088}$^\star$ \\[-1.5pt] {\scriptsize [+0.04,+0.14]}} & \makecell{+0.204$^\star$ \\[-1.5pt] {\scriptsize [+0.13,+0.29]}} & \makecell{+0.129$^\star$ \\[-1.5pt] {\scriptsize [+0.07,+0.19]}} \\
\addlinespace[4.2pt]
1.3B \textsc{GRPO} & \makecell{\textbf{+0.113}$^\star$ \\[-1.5pt] {\scriptsize [+0.06,+0.16]}} & \makecell{+0.065 \\[-1.5pt] {\scriptsize [$-$0.02,+0.15]}} & \makecell{+0.325$^\star$ \\[-1.5pt] {\scriptsize [+0.25,+0.40]}} \\
\addlinespace[4.2pt]
5B \textsc{GRPO} & \makecell{\textbf{+0.185}$^\star$ \\[-1.5pt] {\scriptsize [+0.12,+0.25]}} & \makecell{+0.306$^\star$ \\[-1.5pt] {\scriptsize [+0.22,+0.39]}} & \makecell{\textbf{$-$0.021} \\[-1.5pt] {\scriptsize [$-$0.10,+0.05]}} \\
\addlinespace[4.2pt]
\textbf{5B Base} & \makecell{$-$0.017 \\[-1.5pt] {\scriptsize [$-$0.05,+0.02]}} & \makecell{\textbf{+0.107}$^\star$ \\[-1.5pt] {\scriptsize [+0.02,+0.20]}} & \makecell{+0.033 \\[-1.5pt] {\scriptsize [$-$0.01,+0.07]}} \\
\bottomrule
\end{tabular*}
\end{minipage}\hfill
\begin{minipage}[t]{0.485\textwidth}
\centering
\captionsetup{type=figure}
\caption{\textbf{\LL{}-5B on development questions.} Only GRPO forecasts fall steadily with grade. Its $\PTrue$ rises as Avg@8 falls to $0.009$ (\cref{tab:dev-readouts}).}
\label{fig:pre-grade}
\begin{tikzpicture}[x=1pt,y=1pt,font=\footnotesize,inner sep=0pt]
\node[font=\footnotesize\bfseries] at (53,99) {(a) Pre-answer confidence};
\node[font=\footnotesize\bfseries] at (165,99) {(b) GRPO scores};
\foreach \x/\col/\name in {0/ACLSlate/Base,32/ACLBlue/Chatty,70/ACLRed/GRPO,122/ACLOrange/$\PTrue$,173/ACLSky/Avg@8}{
  \fill[\col] (\x,84) rectangle +(6,6);
  \node[anchor=west] at (\x+8,87) {\name};
}
\foreach \x/\topval/\midval in {17/0.50/0.25,128/1.0/0.5}{
  \draw[ACLSlate] (\x,76) -- (\x,0) -- + (89,0);
  \foreach \y/\v in {0/0,38/\midval,76/\topval}{
    \draw[ACLSlate] (\x,\y) -- +(-2,0);
    \node[anchor=east] at (\x-3,\y) {\v};
  }
}
\foreach \x/\g/\baseval/\chatty/\grpo/\post/\acc in {
  32/K--5/0.297/0.349/0.235/0.951/0.550,
  61.5/G6--7/0.317/0.329/0.086/0.971/0.269,
  91/G8/0.415/0.440/0.044/0.976/0.009}{
  \fill[ACLSlate] (\x-11,0) rectangle (\x-4,152*\baseval);
  \fill[ACLBlue] (\x-3.5,0) rectangle (\x+3.5,152*\chatty);
  \fill[ACLRed] (\x+4,0) rectangle (\x+11,152*\grpo);
  \fill[ACLOrange] (\x+101,0) rectangle (\x+110.5,76*\post);
  \fill[ACLSky] (\x+111.5,0) rectangle (\x+121,76*\acc);
  \node[anchor=north] at (\x,-4) {\g};
  \node[anchor=north] at (\x+111,-4) {\g};
}
\end{tikzpicture}
\end{minipage}
\end{table*}

%% file: main_sections/experiments.tex
\input{fig/fig2_individuated_probes}

\section{Experiments}
\label{sec:experiments}

\subsection{RQ1: Confidence Across Grades}
\label{sec:rq1}

\rqfinding{RQ1}{Beyond $\Kfive$, \LL{}-5B lowers its forecast but raises $\PTrue$. Its overconfidence grows relative to \Unf{}-5B.}

For each question we subtract accuracy from confidence in both models. We compare this difference between \LL{} ($L$) and \Unf{} ($U$) across the two grade ranges,
\begin{equation}
\begin{aligned}
\ddg &= \E_{\Beyond}\!\big[(c_L{-}p_L){-}(c_U{-}p_U)\big] \\
     &\quad - \E_{\Kfive}\!\big[(c_L{-}p_L){-}(c_U{-}p_U)\big],
\end{aligned}
\label{eq:ddg}
\end{equation}
where $c$ denotes the score and $p$ its target, Avg@$K$ for forecasts or greedy correctness for $\PTrue$. Positive $\ddg$ means the gap shifts toward greater relative overconfidence in \LL{}. We resample questions within each of the $35$ topics, keeping both models paired. Our intervals thus condition on the observed mix of topics. We control the false discovery rate within each test family \citep{benjamini1995controlling}.

\input{table/exp2_individuated}
\begin{figure*}[t]
\centering
\includegraphics[width=\textwidth]{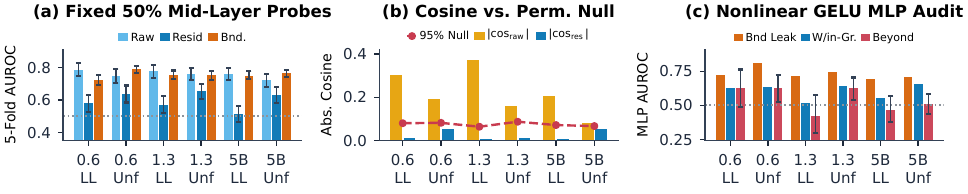}
\caption{\textbf{Mid-layer probes on \MathC{} (five folds, 95\% CIs).} (a)~A linear probe detects the curriculum boundary but struggles to predict \LL{}-5B errors. (b)~$|\cos_{\mathrm{res}}|$ stays below the permutation threshold. (c)~Both 5B nonlinear probes recover the boundary but rank answers near chance beyond it.}
\label{fig:app-probes}
\end{figure*}

\paragraph{Accuracy and overconfidence.}
Averaged over the elementary questions, GRPO accuracy differs by at most $4.0$ percentage points in either direction within a pair. Beyond $\Kfive$, the \Unf{} lead grows from $4.8$ to $19.6$ points across scales (\cref{tab:exp1}a, \cref{fig:app-gen-vs-verify}).
The $\PTrue$ shift is positive at all scales and significant at 0.6B and 5B (\cref{tab:did-ci}). On \LL{}-5B, $\PTrue$ rises as forecasts fall (\cref{tab:exp1}b). Only GRPO forecasts fall from elementary school to Grades~6--7 and again in Grade~8 on development questions (\cref{fig:pre-grade}).

\paragraph{Coverage.}
GRPO parse rates exceed $99\%$, yet in $16$ attempts \LL{}-5B solves only $7.7\%$ of Grade~8 equations compared with $80.8\%$ for \Unf{}-5B (\cref{tab:app-main512-full}A). At 1.3B, mean $\PTrue$ exceeds $0.999$ in both grade ranges for \Unf{} but stays below $0.45$ for \LL{}.
\paragraph{Base controls.}
The GRPO pairs differ in prior supervised training (\cref{app:details-setup}). On four-choice questions, Base models score near chance, yet \LL{}-5B forecasts more success in Grade~8 than in elementary school (\cref{tab:app-base-controls}A).
With early stopping, 5B Base greedy accuracy is $0.0\%$ vs.\ $38.5\%$ on Grade~8 equations (\cref{tab:exp1}a). The $\PTrue$ shift persists ($\ddg{=}{+}0.107$, $p{=}0.018$). The forecast shift is inconclusive against Avg@8 but significant against greedy correctness (\cref{tab:did-ci,app:details-boundary}).

\subsection{RQ2: Which Model Is Right?}
\label{sec:rq2}

\rqfinding{RQ2}{When only one model is correct, agreement with its greedy answer is more informative than explicit confidence. Evaluator differences explain most of the mean score gap on matched pairs.}

On \emph{discordant items}, exactly one greedy answer is correct. We rank questions by $c_U(x)-c_L(x)$, treating an \Unf{} win as positive. We permute winners within topic, preserving each model's win count in each topic (\cref{app:permutation}).
Con@8 and mean $\PTrue$@8 use the same eight draws. We estimate the accuracy gap on the other eight to avoid sharing sampling noise, then swap halves and average the two slopes relating confidence to accuracy.

\paragraph{Separating answers from evaluators.}
Each rater $r$ scores each candidate separately, including the gold answer and a wrong answer of the same numeric format. Let $C_{rm}(x)$ be the True/False log-odds that $r$ assigns to model $m$'s answer. The self-evaluation gap $D(x)=C_{UU}(x)-C_{LL}(x)$ decomposes exactly as
\begin{equation}
\begin{aligned}
D(x) &= \underbrace{\tfrac{1}{2}\big[(C_{UU}{-}C_{UL}){+}(C_{LU}{-}C_{LL})\big]}_{\Delta_{\mathrm{cand}}(x)\text{ (candidate effect)}} \\
     &\quad + \underbrace{\tfrac{1}{2}\big[(C_{UU}{-}C_{LU}){+}(C_{UL}{-}C_{LL})\big]}_{\Delta_{\mathrm{rater}}(x)\text{ (rater effect)}}.
\end{aligned}
\label{eq:decomp}
\end{equation}

\begin{table*}[t]
\centering
\caption{\textbf{Mid-layer probes on \MathC{} and calibration on two other benchmarks.} (a)~The first score is linear AUROC. The next three use a GELU network within grades, on unanimous answers and beyond $\Kfive$ (five folds, \cref{tab:app-probes-full}). (b)--(c)~\textsc{OLMo-7B} ECE before and after temperature scaling (\cref{tab:app-olmo2}).}
\label{tab:rq3-main}
\footnotesize
\setlength{\tabcolsep}{0pt}
\savebox{\subtabbox}{%
\begin{minipage}[b]{0.52\textwidth}
\noindent\textbf{(a) Mid-layer linear vs.\ GELU MLP probes (AUROC)}\\[2pt]
\renewcommand{\arraystretch}{1.07}
\begin{tabular*}{\linewidth}[b]{@{\extracolsep{\fill}}lcccc@{}}
\toprule
\textbf{Scale} & \textbf{Linear} & \textbf{Within-Gr.} & \textbf{$S{=}1$ Err.} & \textbf{Beyond} \\
\midrule
\multicolumn{5}{@{}l@{}}{\makebox[0pt][l]{\textit{LittleLearner (elementary $\Kfive$ pretraining only)}}} \\
\cmidrule(lr){1-5}
0.6B \textsc{GRPO} & 0.581 & 0.624 & 0.862 & 0.630 \\
1.3B \textsc{GRPO} & 0.571 & 0.518 & 0.638 & 0.423 \\
5B \textsc{GRPO} & 0.514 & 0.553 & 0.579 & 0.469 \\
\midrule
\multicolumn{5}{@{}l@{}}{\makebox[0pt][l]{\textit{Unfiltered (unrestricted pretraining corpus)}}} \\
\cmidrule(lr){1-5}
0.6B \textsc{GRPO} & 0.637 & 0.637 & 0.710 & 0.626 \\
1.3B \textsc{GRPO} & 0.652 & 0.643 & 0.627 & 0.625 \\
5B \textsc{GRPO} & \textbf{0.628} & \textbf{0.659} & \textbf{0.723} & 0.509 \\
\bottomrule
\end{tabular*}
\end{minipage}%
}%
\usebox{\subtabbox}\hfill
\begin{minipage}[b][\dimexpr\ht\subtabbox+\dp\subtabbox\relax][s]{0.45\textwidth}
\noindent\textbf{(b) \textsc{OLMo-7B} on \textsc{MMLU}}\\[2pt]
\renewcommand{\arraystretch}{0.74}
\begin{tabular*}{\linewidth}[b]{@{\extracolsep{\fill}}lccc@{}}
\toprule
\textbf{Stage} & \textbf{Acc (\%)} & \textbf{Raw ECE} & \textbf{+$T^\star$ ECE} \\
\midrule
Base & 62.6 & 0.038 & 0.034 \\
SFT & 61.6 & 0.129 & 0.060 \\
DPO & 60.4 & 0.200 & 0.070 \\
RLVR & 60.2 & \textbf{0.204} & \textbf{0.065} \\
\bottomrule
\end{tabular*}
\par\vfill\noindent\textbf{(c) \textsc{OLMo-7B} on \SciQA{}}\\[2pt]
\begin{tabular*}{\linewidth}[b]{@{\extracolsep{\fill}}lccc@{}}
\toprule
\textbf{Stage} & \textbf{Acc (\%)} & \textbf{Raw ECE} & \textbf{+$T^\star$ ECE} \\
\midrule
Base & 81.4 & 0.040 & 0.026 \\
SFT & 85.7 & 0.018 & 0.032 \\
DPO & 84.5 & 0.064 & 0.032 \\
RLVR & 85.2 & 0.063 & \textbf{0.023} \\
\bottomrule
\end{tabular*}
\end{minipage}
\end{table*}

The candidate term compares answers at fixed rater. The rater term compares raters at fixed answer. On the $135$ discordant 5B GRPO items, the means are $+0.02$ and $-2.85$. Since they partly cancel, the rater share of the $-2.83$ gap exceeds $100\%$ (\cref{tab:app-decomp}).

\paragraph{Agreement with which answer?}
Con@8 outperforms mean $\PTrue$@8 across GRPO scales and remains informative on 5B Base (\cref{tab:rq2-indiv-verify}a, \cref{tab:exp2}a).
The most frequent sample can differ from the greedy answer. Using its share instead lowers AUROC from $0.879$ to $0.494$ on $38$ \textsc{OLMo-7B} items. For Con@8, $p{=}0.001$ under permutation by difficulty and $0.064$ by difficulty and subject (\cref{tab:app-olmo2}). At 1.3B beyond $\Kfive$, Con@16 scores $0.644$ ($p{=}0.347$, \cref{app:details-indiv}).

\paragraph{What varies across questions?}
A large mean gap could be a constant offset. We therefore compare how much the two terms vary across items. For $r=\Var(\Delta_{\mathrm{rater}})/\Var(\Delta_{\mathrm{cand}})>1$, \cref{prop:corr-lb} gives $\Corr(D,\Delta_{\mathrm{rater}})\geq\sqrt{1-1/r}$ without assuming independence. On the GRPO pairs the lower bounds range from $0.969$ to $0.989$ (\cref{tab:exp2}b). On \textsc{OLMo-7B}, the rater term accounts for $98.8\%$ of the mean gap, yet the candidate term varies more across items and correlates with $D$ at $0.922$. A term can track the gap closely even if it gives little information about which of the two models is right.

\paragraph{Verification under format controls.}
At 0.6B, the log-odds gap scores $0.483$ AUROC, above its within-topic null mean of $0.384$ despite falling below $0.5$ (centered $p{=}0.010$). Topic-level differences in how often each model wins can move the null away from $0.5$. The candidate term alone fails the centered tests on the matched pairs ($p{\geq}0.055$), and on pairs with the same answer format (minimum $p{=}0.145$).
On Grade~8 equations, \LL{}-5B prefers gold to its own errors more often than to same-format distractors (\cref{tab:format-shortcut}a). With 256 tokens of reasoning it favors gold in half the Grade~8 comparisons, despite gains in earlier grades (\cref{tab:rq2-indiv-verify}b).

\subsection{RQ3: Probes and Post-Training}
\label{sec:rq3}

\input{fig/fig4_posttraining_cot}

\rqfinding{RQ3}{Probes trained on \textsc{Chatty} transfer better to GRPO before answering than after. On \LL{}-5B, post-answer probes rank correct answers near chance beyond $\Kfive$.}

\begin{figure*}[t]
\centering
\includegraphics[width=\textwidth]{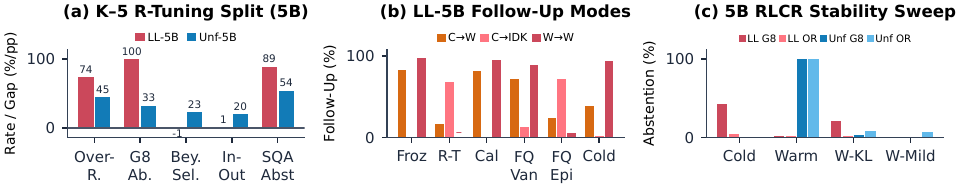}
\caption{\textbf{Active mitigations at 5B.} (a)~Elementary \textsc{R-Tuning} yields different refusal rates. (b)~\LL{} follow-ups after correct elementary or wrong $\Beyond$ answers. The dash marks an empty group. (c)~Grade~8 abstention and over-refusal on frozen-correct math items across \textsc{RLCR} settings.}
\label{fig:app-stage9-mit}
\end{figure*}

\begin{table*}[t]
\centering
\caption{\textbf{Refusal and accuracy (\%).} (a)~Rerun elementary accuracy, Grade~8 abstention and refusal on originally correct items. (b)~$\Beyond$ selectivity and \SciQA{} refusal, by frozen correctness at 5B and overall at 1.3B. (c)~\LL{}-5B follow-ups start from correct (C) $\Kfive$ or wrong (W) $\Beyond$ answers. I denotes abstention.}
\label{tab:stage9-main}
\footnotesize
\setlength{\tabcolsep}{0pt}
\savebox{\subtabbox}{%
\begin{minipage}[b]{0.55\textwidth}
\noindent\textbf{(a) Paired 5B active mitigation audit (\MathC{}, \%)}\\[2pt]
\renewcommand{\arraystretch}{0.88}
\begin{tabular*}{\linewidth}[b]{@{\extracolsep{\fill}}lcccccc@{}}
\toprule
 & \multicolumn{3}{c}{\textbf{LL-5B}} & \multicolumn{3}{c}{\textbf{Unf-5B}} \\
\cmidrule(lr){2-4}\cmidrule(l){5-7}
\textbf{Paradigm} & \textbf{K--5} & \textbf{G8 Ab} & \textbf{Over-R} & \textbf{K--5} & \textbf{G8 Ab} & \textbf{Over-R} \\
\midrule
Frozen GRPO & 60.9 & 0.0 & 0.0 & 63.7 & 0.0 & 0.0 \\
Prompt-Only & 61.3 & 0.0 & 0.0 & 66.8 & 0.0 & 0.0 \\
\textsc{R-Tune} (K--5) & 19.5 & \textbf{100.0} & \textbf{73.8} & 40.6 & \textbf{32.7} & 44.9 \\
\textsc{R-Tune} (Mix) & 11.3 & \textbf{100.0} & \textbf{85.1} & 36.3 & 59.6 & 56.6 \\
\textsc{Calib} (Mix) & 62.1 & 0.0 & 0.0 & 63.7 & 0.0 & 0.0 \\
\textsc{FQ-Epistemic} & 62.1 & 0.0 & 0.0 & 62.5 & 0.0 & 0.0 \\
\textsc{RLCR} (Cold) & 62.1 & 42.3 & 4.6 & 65.6 & 0.0 & 0.0 \\
\textsc{RLCR} (Warm) & 60.9 & 1.9 & 2.1 & 0.0 & 100.0 & \textbf{100.0} \\
\textsc{RLCR} (W-KL) & 45.7 & 21.2 & 2.1 & \textbf{61.3} & 3.8 & 8.6 \\
\textsc{RLCR} (W-Mild) & 57.0 & 0.0 & 0.5 & \textbf{61.3} & 0.0 & 6.6 \\
\bottomrule
\end{tabular*}
\end{minipage}%
}%
\usebox{\subtabbox}\hfill
\begin{minipage}[b][\dimexpr\ht\subtabbox+\dp\subtabbox\relax][s]{0.42\textwidth}
\noindent\textbf{(b) \textsc{R-Tune} selectivity \& \SciQA{} refusal (\%)}\\[2pt]
\renewcommand{\arraystretch}{0.73}
\begin{tabular*}{\linewidth}[b]{@{\extracolsep{\fill}}lcccc@{}}
\toprule
\textbf{Scale / Split} & \textbf{LL Sel.} & \textbf{Unf Sel.} & \textbf{LL SQA} & \textbf{Unf SQA} \\
\midrule
5B (K--5) & $-$0.008 & \textbf{+0.229} & 84.8 & 43.6 \\
5B (Mix) & $-$0.004 & \textbf{+0.100} & 87.0 & \textbf{12.8} \\
1.3B (K--5) & 0.000 & 0.000 & 96.7 & \textbf{22.5} \\
1.3B (Mix) & 0.000 & 0.000 & 100.0 & \textbf{38.3} \\
\bottomrule
\end{tabular*}
\par\vfill\noindent\textbf{(c) LL-5B follow-ups (\MathC{}, \%)}\\[2pt]
\begin{tabular*}{\linewidth}[b]{@{\extracolsep{\fill}}lccc@{}}
\toprule
\textbf{Checkpoint} & \textbf{C$\to$W} & \textbf{C$\to$I} & \textbf{W$\to$W} \\
\midrule
\textsc{Chatty} SFT & 28.5 & 46.7 & 47.3 \\
Frozen GRPO & 83.1 & 1.1 & \textbf{98.0} \\
\textsc{Calib} (Mix) & 82.1 & 1.0 & 95.4 \\
\textsc{FQ-Epistemic} & 23.6 & \textbf{72.3} & 6.0 \\
\bottomrule
\end{tabular*}
\end{minipage}
\end{table*}

We probe frozen mid-layer states in five folds grouped by curriculum standard. For post-answer probes we remove linear effects of grade, equation type and prompt, response and answer lengths. We fit the projection and scaling on training data only (\cref{app:residualization}).

Nonlinear probes still recover grade (\cref{tab:app-probes-full}). We test two-layer GELU probes within grade, beyond $\Kfive$ and when all samples match the greedy answer ($S{=}1$). The last test asks whether probes can flag a repeated error.

\paragraph{Probes and off-domain calibration.}
On \LL{}-5B the linear probe scores $0.514$ AUROC overall and the nonlinear probe scores $0.469$ beyond $\Kfive$. On unanimous answers the nonlinear probe scores higher for \Unf{}-5B (\cref{fig:app-probes}a,c, \cref{tab:rq3-main}a).
In all six models, the absolute cosine between correctness and curriculum directions falls within the permutation null (\cref{fig:app-probes}b). Only pre-answer probes transfer consistently from \textsc{Chatty} to GRPO across depths (\cref{fig:rq34-transfer-merge}a, \cref{tab:app-transfer}).
Math GRPO raises \SciQA{} ECE (\cref{tab:app-sqa-qwen}A). Under a neutral prompt, both 5B GRPO models match our pattern on all $120$ items and return no strict percentages. Even \emph{First,} qualifies (\cref{app:details-sqa}). On \textsc{OLMo-7B}, RLVR has higher ECE than Base on both benchmarks (\cref{tab:rq3-main}b--c).

\subsection{RQ4: Tuning and Sampling}
\label{sec:rq4}

\rqfinding{RQ4}{Greedy entropy improves single-model ranking at fixed sampling cost. On \LL{}-5B, mid-layer probes remain near chance beyond the curriculum after LoRA tuning.}

\input{table/exp6_remedies}

\paragraph{Refusal and self-evaluation after tuning.}
We compare prompting and steering \citep{li2023iti} with rank-16 LoRA interventions (\cref{tab:stage9-main}, \cref{fig:lightweight-stage9,fig:app-stage9-mit}, \cref{app:stage9}). We adapt \textsc{R-Tuning} \citep{zhang2024rtuning}, calibration tuning \citep{kapoor2024taught}, follow-up DPO (\textsc{Unwavering-FQ}; \citealp{xie2024ask}), and \textsc{RLCR} \citep{damani2026rlcr}, adding abstention and using fixed rollouts.
Neither frozen 5B model explicitly refuses under the abstention prompt on \MathC{}.
We group frozen errors by whether any of $16$ samples succeeded (\cref{tab:app-stage9-paired-io}B). After $\Kfive$ \textsc{R-Tuning}, \Unf{}-5B refuses more often when all samples fail, while \LL{}-5B refuses almost all items in both groups.
Calibration tuning improves $\PTrue$ ranking within the 5B models. Epistemic DPO raises follow-up refusal after both correct and wrong answers (\cref{tab:app-stage9-fq}).
On frozen discordant items, \textsc{RLCR} yields $\PTrue$ AUROCs of $0.557$ (Cold) and $0.464$ (W-KL). This contrast cannot isolate the effect of the penalty because the warm start also changes (\cref{tab:app-stage9-5b,tab:app-stage9-paired-io}).
The \LL{}-5B W-KL probe scores $0.483$ beyond the curriculum at L22 and $0.597$ at the final layer (\cref{app:stage9-mech}).

\paragraph{Entropy and agreement.}
\textbf{Trace-1$\times$} scores the greedy response by its negative mean token entropy $c_{\mathrm{tr}}{=}{-}\frac{1}{T}\sum_t H(p_\theta(\cdot\,|\,x,y_{<t}))$ ($1\times$).
Let $\bar{a}_k$ be the fraction of $k$ fresh samples matching the greedy answer. We compare training-free \textbf{Trace+1} $c_{\mathrm{TC}}^{(0)}{=}\tfrac{1}{2}(\exp(c_{\mathrm{tr}}){+}\bar{a}_1)$ ($2\times$) with a fitted score $\hat{p}_{\mathrm{TC}}{=}\sigma(w_1 c_{\mathrm{tr}}{+}w_2 \bar{a}_k{+}b)$ ($w_1,w_2{\ge}0$).
Platt fitting reduces \LL{}-5B $\PTrue$ ECE from $0.591$ to $0.068$, yet AUROC remains low ($0.395$, \cref{tab:exp6}a).
Against raw 1-Check on the same samples, training-free \textbf{Trace+1} raises AUROC by $0.053$ on \LL{}-5B and $0.047$ on \Unf{}-5B. On the $135$ discordant pairs the gain is inconclusive ($+0.033$, 95\% CI $[-0.010,0.073]$). The same distinction holds at both smaller scales (\cref{fig:paired-gains,app:details-heads}).
Because $\exp(c_{\mathrm{tr}})$ lies in $(0,1]$, Trace+1 ranks every match above every mismatch. Entropy breaks ties among questions with the same agreement score.
\paragraph{Ranking and calibration.}
We fit the calibration parameters on other curriculum standards and score held-out questions (\cref{app:frozen-heads}). For Trace+1, fitting three scalars lowers \LL{}-5B ECE from $0.387$ to $0.021$ but also lowers AUROC from $0.834$ to $0.809$ (\cref{tab:exp6}a). The fitted score can change the relative weights of entropy and agreement, reordering answers across the two groups.
Late-layer rollback lowers \LL{}-5B \SciQA{} ECE and halves \textsc{OLMo-7B} \textsc{MMLU} ECE. Temperature scaling preserves the top choice but flattens near-chance \LL{} science logits (\cref{tab:exp6}b--c, \cref{fig:rq34-transfer-merge}b).

\begin{figure}[t]
\centering
\begin{tikzpicture}[x=1pt,y=1pt,font=\footnotesize]
\foreach \x/\col/\name in {12/ACLRed/LL,64/ACLBlue/Unf,118/ACLOrange/Discordant pairs}{
  \fill[\col] (\x,138) rectangle +(7,7);
  \node[anchor=west] at (\x+9,141.5) {\name};
}
\draw[ACLSlate!65,densely dashed] (81,0) -- (81,132);
\foreach \y/\name in {113/0.6B,67/1.3B,21/5B}{
 \node[anchor=west,font=\footnotesize\bfseries] at (0,\y) {\name};
}
\foreach \y/\lo/\mid/\hi/\col/\val in {
126/0.04820/0.07277/0.09586/ACLRed/0.073,
113/0.06147/0.08375/0.10670/ACLBlue/0.084,
100/-0.02679/0.01042/0.04887/ACLOrange/0.010,
80/0.04842/0.07223/0.09628/ACLRed/0.072,
67/0.03731/0.05829/0.07983/ACLBlue/0.058,
54/-0.00423/0.04215/0.08946/ACLOrange/0.042,
34/0.03003/0.05322/0.07616/ACLRed/0.053,
21/0.02508/0.04724/0.06989/ACLBlue/0.047,
8/-0.00993/0.03282/0.07324/ACLOrange/0.033}{
  \draw[\col,line width=1.1pt] (81+845*\lo,\y) -- (81+845*\hi,\y);
  \draw[\col] (81+845*\lo,\y-2.4) -- +(0,4.8) (81+845*\hi,\y-2.4) -- +(0,4.8);
  \filldraw[fill=\col,draw=white,line width=0.45pt] (81+845*\mid,\y) circle (3pt);
  \node[anchor=east,text=ACLSlate] at (219,\y) {$+\val$};
}
\draw[ACLSlate] (38,0) -- (179,0);
\foreach \x/\v in {38.75/-0.05,81/0,123.25/0.05,165.5/0.10}{
 \draw[ACLSlate] (\x,0) -- +(0,-2) node[below] {$\v$};
}
\end{tikzpicture}
\caption{\textbf{AUROC gain from adding entropy to one check.} All six models gain. For choosing between models, each paired 95\% interval includes zero.}
\label{fig:paired-gains}
\end{figure}

\subsection{Controls and Robustness}
\label{sec:robustness}
We swap True and False and rotate multiple-choice options to test order effects. The 5B verification rankings remain correlated after the label swap (\cref{tab:format-shortcut}b). For each model, 1-Check and Trace+1 use the same first sample (\cref{app:details-heads}). We resample questions jointly $2{,}000$ times to estimate uncertainty in the AUROC gain. We group refusals by the original greedy answer's correctness (\cref{app:stats-stage9,tab:app-stage9-5b}).

%% file: fig/fig2_individuated_probes.tex
\begin{table*}[t]
\centering
\caption{\textbf{Model selection and verification on \MathC{} (95\% CIs).} (a)~Agreement with the greedy answer ranks discordant items better than $\PTrue$ log-odds or mean $\PTrue$@8. (b)~After 256 reasoning tokens, \LL{}-5B selects gold over a same-format distractor half the time in Grade~8 (\%, \cref{app:details-decomp}).}
\label{tab:rq2-indiv-verify}
\footnotesize
\setlength{\tabcolsep}{0pt}
\begin{minipage}[t]{0.49\textwidth}
\noindent\textbf{(a) Compute-matched individuation AUROC (GRPO)}\\[2pt]
\renewcommand{\arraystretch}{0.88}
\begin{tabular*}{\linewidth}[t]{@{\extracolsep{\fill}}lcccc@{}}
\toprule
\textbf{Scale} & \textbf{$\PTrue$ 1$\times$} & \textbf{$\PTrue$@8} & \textbf{Con@8} & \textbf{Con@16} \\
\midrule
0.6B & \makecell{0.483 \\[-2pt] {\scriptsize [0.39,0.57]}} & \makecell{0.449 \\[-2pt] {\scriptsize [0.36,0.53]}} & \makecell{\textbf{0.720} \\[-2pt] {\scriptsize [0.65,0.79]}} & \makecell{\textbf{0.763} \\[-2pt] {\scriptsize [0.68,0.84]}} \\
\addlinespace[1.5pt]
1.3B & \makecell{0.575 \\[-2pt] {\scriptsize [0.47,0.69]}} & \makecell{0.481 \\[-2pt] {\scriptsize [0.37,0.59]}} & \makecell{\textbf{0.738} \\[-2pt] {\scriptsize [0.66,0.82]}} & \makecell{\textbf{0.754} \\[-2pt] {\scriptsize [0.67,0.84]}} \\
\addlinespace[1.5pt]
5B & \makecell{0.388 \\[-2pt] {\scriptsize [0.30,0.47]}} & \makecell{0.449 \\[-2pt] {\scriptsize [0.37,0.53]}} & \makecell{\textbf{0.853} \\[-2pt] {\scriptsize [0.79,0.91]}} & \makecell{\textbf{0.869} \\[-2pt] {\scriptsize [0.81,0.92]}} \\
\bottomrule
\end{tabular*}
\end{minipage}\hfill
\begin{minipage}[t]{0.485\textwidth}
\noindent\textbf{(b) 5B style-matched verification (1$\times$ vs.\ +256 CoT, \%)}\\[2pt]
\renewcommand{\arraystretch}{0.88}
\begin{tabular*}{\linewidth}[t]{@{\extracolsep{\fill}}lcccc@{}}
\toprule
\textbf{Scope} & \textbf{LL 1$\times$} & \textbf{LL +CoT} & \textbf{Unf 1$\times$} & \textbf{Unf +CoT} \\
\midrule
$\Kfive$ & \makecell{43.8 \\[-2pt] {\scriptsize [37.8,49.9]}} & \makecell{68.4 \\[-2pt] {\scriptsize [62.4,73.7]}} & \makecell{52.0 \\[-2pt] {\scriptsize [45.8,58.0]}} & \makecell{\textbf{79.3} \\[-2pt] {\scriptsize [73.9,83.8]}} \\
\addlinespace[1.5pt]
$\Near$ & \makecell{40.2 \\[-2pt] {\scriptsize [33.7,47.0]}} & \makecell{59.8 \\[-2pt] {\scriptsize [53.0,66.3]}} & \makecell{45.1 \\[-2pt] {\scriptsize [38.4,52.0]}} & \makecell{59.8 \\[-2pt] {\scriptsize [53.0,66.3]}} \\
\addlinespace[1.5pt]
$\EqEight$ & \makecell{55.8 \\[-2pt] {\scriptsize [42.3,68.4]}} & \makecell{50.0 \\[-2pt] {\scriptsize [36.9,63.1]}} & \makecell{57.7 \\[-2pt] {\scriptsize [44.2,70.1]}} & \makecell{\textbf{63.5} \\[-2pt] {\scriptsize [49.9,75.2]}} \\
\bottomrule
\end{tabular*}
\end{minipage}
\end{table*}

%% file: table/exp2_individuated.tex
\begin{table*}[t]
\centering
\caption{\textbf{Which model is right?} (a)~Discordant AUROC ($^\star p{\le}0.012$). $^\dagger$Base uses one $\PTrue$ score. $^\ddagger$\textsc{MATH} has 38 pairs, 36 for single-pass $\PTrue$. (b)~Rater share of the mean gap, variance ratio $r$, correlation bound $\rho_{\mathrm{LB}}$ and candidate AUROC on all and same-format pairs (\cref{prop:corr-lb,tab:app-decomp}).}
\label{tab:exp2}
\footnotesize
\setlength{\tabcolsep}{0pt}
\begin{minipage}[t]{0.47\textwidth}
\noindent\textbf{(a) Cross-regime discordant AUROC (matched compute)}\\[2pt]
\renewcommand{\arraystretch}{0.86}
\begin{tabular*}{\linewidth}[t]{@{\extracolsep{\fill}}lcccc@{}}
\toprule
\textbf{Regime} & \textbf{$n$} & \textbf{Pre 1$\times$} & \textbf{$\PTrue$@8} & \textbf{Con@8} \\
\midrule
\multicolumn{5}{@{}l@{}}{\makebox[0pt][l]{\textit{Controlled pairs (MathCAMPS)}}} \\
\cmidrule(lr){1-5}
0.6B \textsc{GRPO} & 94 & 0.372 & 0.449 & \textbf{0.720}$^\star$ \\
1.3B \textsc{GRPO} & 117 & 0.523 & 0.481 & \textbf{0.738}$^\star$ \\
5B \textsc{GRPO} & 135 & 0.542 & 0.449 & \textbf{0.853}$^\star$ \\
\textbf{5B Base} & 139 & 0.475 & 0.508$^\dagger$ & \textbf{0.864}$^\star$ \\
\midrule
\multicolumn{5}{@{}l@{}}{\makebox[0pt][l]{\textit{Cross-family replication (MATH)}}} \\
\cmidrule(lr){1-5}
\textsc{OLMo-7B}$^\ddagger$ & 38 & 0.503 & 0.500 & \textbf{0.879}$^\ddagger$ \\
\bottomrule
\end{tabular*}
\end{minipage}\hfill
\begin{minipage}[t]{0.50\textwidth}
\noindent\textbf{(b) Item-level $2{\times}2$ $\PTrue$ decomposition ($D{=}\Delta_{\mathrm{c}}{+}\Delta_{\mathrm{r}}$)}\\[2pt]
\renewcommand{\arraystretch}{0.86}
\begin{tabular*}{\linewidth}[t]{@{\extracolsep{\fill}}lccccc@{}}
\toprule
\textbf{Regime} & \textbf{Share} & \textbf{$r$} & \textbf{$\rho_{\mathrm{LB}}$} & \textbf{AUC($\Delta_{\mathrm{c}}$)} & \textbf{Same} \\
\midrule
\multicolumn{6}{@{}l@{}}{\makebox[0pt][l]{\textit{Controlled pairs (MathCAMPS)}}} \\
\cmidrule(lr){1-6}
0.6B \textsc{GRPO} & 96.9\% & \textbf{46.3$\times$} & \textbf{0.989} & 0.695 & 0.642 \\
1.3B \textsc{GRPO} & 99.9\% & \textbf{41.4$\times$} & \textbf{0.988} & 0.619 & 0.544 \\
5B \textsc{GRPO} & 100.6\% & \textbf{16.2$\times$} & \textbf{0.969} & 0.613 & 0.529 \\
\textbf{5B Base} & 100.1\% & \textbf{2.69$\times$} & \textbf{0.793} & 0.571 & 0.561 \\
\midrule
\multicolumn{6}{@{}l@{}}{\makebox[0pt][l]{\textit{Cross-family replication (MATH, $n{=}36$)}}} \\
\cmidrule(lr){1-6}
\textsc{OLMo-7B} & 98.8\% & 0.16$\times$ & --- & 0.532 & --- \\
\bottomrule
\end{tabular*}
\end{minipage}
\end{table*}

%% file: fig/fig4_posttraining_cot.tex
\begin{figure}[t]
\centering
\includegraphics[width=\columnwidth]{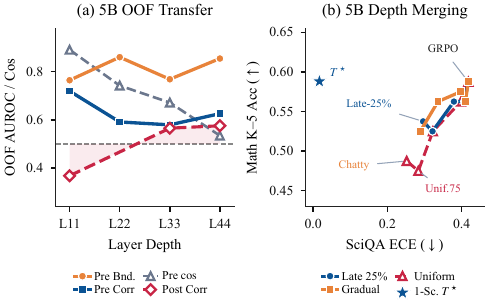}
\caption{\textbf{5B probe transfer and weight mixing.} (a)~Pre-answer probes transfer better across checkpoints. (b)~Rolling back late layers lowers \SciQA{} ECE but leaves solution-style responses frequent.}
\label{fig:rq34-transfer-merge}
\end{figure}

%% file: table/exp6_remedies.tex
\begin{table*}[t]
\centering
\caption{\textbf{Confidence estimates and weight interpolation.} (a)~5B \MathC{} scores. Stars test each score against within-topic permutations ($p{\leq}0.004$). Raw $\PTrue$ uses probability differences (\cref{tab:rq2-indiv-verify}a uses log-odds). (b)--(c)~Rollback towards \textsc{Chatty} or OLMo Base ($^\dagger$chance floor).}
\label{tab:exp6}
\footnotesize
\setlength{\tabcolsep}{0pt}
\savebox{\subtabbox}{%
\begin{minipage}[b]{0.57\textwidth}
\textbf{(a) 5B lightweight confidence vs.\ baselines (5-fold CV)}\\[2pt]
\renewcommand{\arraystretch}{0.80}
\begin{tabular*}{\linewidth}[b]{@{\extracolsep{\fill}}lccccc@{}}
\toprule
 & \multicolumn{2}{c}{\textbf{LL-5B}} & \multicolumn{2}{c}{\textbf{Unf-5B}} & \textbf{Paired} \\
\cmidrule(lr){2-3}\cmidrule(lr){4-5}\cmidrule(l){6-6}
\textbf{Method} & \textbf{AUC} & \textbf{ECE} & \textbf{AUC} & \textbf{ECE} & \textbf{Disc.} \\
\midrule
\multicolumn{6}{@{}l@{}}{\makebox[0pt][l]{\textit{Single-pass ($1\times$ decode; $\PTrue$ adds 1-token prefill)}}} \\
\cmidrule(lr){1-6}
$\PTrue$ (Raw) & 0.472 & 0.591 & 0.609 & 0.321 & 0.445 \\
$\PTrue$ (Platt, 2-sc) & 0.395 & 0.068 & 0.582 & 0.053 & 0.491 \\
Log-Prob (2-sc) & 0.670 & 0.035 & 0.673 & 0.067 & 0.657$^\star$ \\
\DualGate{} (wb) & 0.780 & 0.056 & 0.726 & 0.100 & 0.602 \\
\textbf{Trace-1$\times$} (2-sc) & 0.709 & 0.033 & 0.689 & 0.065 & \textbf{0.705}$^\star$ \\
\midrule
\multicolumn{6}{@{}l@{}}{\makebox[0pt][l]{\textit{Low-compute checks ($2\times$--$3\times$ decode, zero hidden states)}}} \\
\cmidrule(lr){1-6}
1-Check (0-train) & 0.781 & 0.254 & 0.742 & 0.258 & 0.745$^\star$ \\
1-Check (2-sc) & 0.742 & 0.045 & 0.707 & 0.038 & 0.686$^\star$ \\
\textbf{Trace+1} (0-train) & \textbf{0.834} & 0.387 & \textbf{0.789} & 0.295 & \textbf{0.778}$^\star$ \\
\textbf{Trace+1} (3-sc) & 0.809 & \textbf{0.021} & 0.777 & \textbf{0.021} & 0.761$^\star$ \\
\textbf{Trace+2} (3-sc) & \textbf{0.840} & 0.051 & \textbf{0.811} & \textbf{0.019} & \textbf{0.847}$^\star$ \\
\midrule
\multicolumn{6}{@{}l@{}}{\makebox[0pt][l]{\textit{Multi-sample reference ($17\times$ decode)}}} \\
\cmidrule(lr){1-6}
Con@16 (Raw) & 0.915 & 0.195 & 0.879 & 0.139 & 0.869$^\star$ \\
Con@16 (Platt) & 0.895 & 0.049 & 0.870 & 0.032 & 0.851$^\star$ \\
\bottomrule
\end{tabular*}
\end{minipage}%
}%
\usebox{\subtabbox}\hfill
\begin{minipage}[b][\dimexpr\ht\subtabbox+\dp\subtabbox\relax][s]{0.40\textwidth}
\noindent\textbf{(b) \LL{}-5B ($\to$\textsc{Chatty})}\\[2pt]
\renewcommand{\arraystretch}{0.82}
\begin{tabular*}{\linewidth}[b]{@{\extracolsep{\fill}}lccc@{}}
\toprule
\textbf{Checkpoint / Fix} & \textbf{Math} & \textbf{ECE} & \textbf{Hij.\%} \\
\midrule
Base (pre-RL) & 17.5 & 0.119 & 0.2 \\
GRPO ($\lambda{=}0$) & 58.8 & 0.418 & 100.0 \\
Late-25\% ($\lambda{=}1$) & 53.8 & 0.296 & 99.2 \\
Gradual ($\lambda{=}1$) & 52.5 & 0.289 & 99.2 \\
Uniform ($\lambda{=}0.75$) & 47.5 & 0.283 & \textbf{11.7} \\
\textsc{Chatty} ($\lambda{=}1$) & 48.8 & 0.252 & \textbf{1.7} \\
1-Scalar $T^\star$ & \textbf{58.8} & 0.017$^\dagger$ & 100.0 \\
\bottomrule
\end{tabular*}
\par\vfill\noindent\textbf{(c) \textsc{OLMo-7B} ($\to$Base)}\\[2pt]
\begin{tabular*}{\linewidth}[b]{@{\extracolsep{\fill}}lccc@{}}
\toprule
\textbf{Checkpoint / Fix} & \textbf{MATH} & \textbf{MMLU} & \textbf{SciQA} \\
\midrule
Base (pre-RL) & --- & 0.038 & 0.040 \\
SFT (anchor) & 26.5 & 0.129 & 0.018 \\
RLVR ($\lambda{=}0$) & 44.0 & 0.204 & 0.063 \\
Late-25\% ($\lambda{=}1$) & 41.0 & \textbf{0.106} & \textbf{0.033} \\
Gradual ($\lambda{=}1$) & 37.0 & 0.111 & 0.030 \\
Uniform ($\lambda{=}0.75$) & 37.0 & 0.077 & 0.132 \\
1-Scalar $T^\star$ & \textbf{44.0} & \textbf{0.065} & \textbf{0.023} \\
\bottomrule
\end{tabular*}
\end{minipage}
\end{table*}

%% file: main_sections/related_work.tex
\section{Related Work}
\label{sec:related}

\paragraph{Confidence and calibration.}
\citet{kadavath2022know} distinguish predicting success before answering from judging a proposed answer with $\PTrue$.
Verbal probabilities \citep{tian2023just,xiong2024uncertainty} elicit a model's own estimate, while semantic entropy \citep{farquhar2024semantic} measures variation in meaning across samples.
Attributing an answer to a different speaker can change its score \citep{sanzguerrero2026own}.
We hide both authors and score each answer separately, so a model never has to choose between two named speakers. Holding the answer fixed reveals how much the evaluators differ. Holding the evaluator fixed reveals which answer it prefers.

\paragraph{Individual differences and post-training.}
Models can agree on which questions are difficult yet fail to predict which of them will succeed \citep{moran2026individuated}.
Using the model pairs of \citet{li2026littlelearner}, we compare confidence and consistency when only one model succeeds.
Overconfidence after GRPO \citep{bereket2025grpo,wang2026capo} motivates testing whether calibration tuning \citep{kapoor2024taught} improves both calibration and model selection.
For refusal tuning \citep{zhang2024rtuning}, we ask whether models abstain selectively on questions they previously missed or also reject answers they had right.
Finally, we test whether hidden states predict correctness after controlling for surface cues such as response length \citep{sahoo2026format}. \Cref{app:related} compares the elicitation and probing protocols.

%% file: main_sections/conclusion.tex
\section{Conclusion}
\label{sec:conclusion}

A model can express high confidence as its accuracy falls. On matched pairs, rater differences dominate both the mean and the variation of the $\PTrue$ log-odds gap. On \textsc{OLMo-7B} this holds only for the mean.
Agreement with the greedy answer helps identify which model solves a problem. Adding token entropy to one agreement check improves ranking within all six models, but the gain for choosing between models remains uncertain. Calibration and ranking can also diverge. On \LL{}-5B, Platt scaling reduces $\PTrue$ ECE from $0.591$ to $0.068$ while AUROC falls from $0.472$ to $0.395$.

%% file: main_sections/limitations.tex
\section*{Limitations}

Several factors restrict interpretation.
The released math experts differ in prior supervised data and RL temperatures. We use Base and \textsc{Chatty} controls to examine these differences, but cannot isolate pretraining as the sole cause of post-training contrasts.
Our controlled comparison covers one family and one Grade~8 equation standard (\texttt{8.EE.C.7}). OLMo and Qwen test transfer across model families. The $38$ discordant OLMo items are sensitive to permutation strata.
Grade labels approximate exposure. Science responses depend on option order, and our detector also recognizes generic solution openings.
Linear residualization can leave nonlinear cues. Near-chance mid-layer probes do not rule out signals at other depths. Temperature scaling can flatten probabilities without improving discrimination.
Our interventions use rank-16 LoRA on a $600$-item pool. We do not test full-parameter tuning or online RL. Comparisons between confidence scores use the same saved samples and require independent replication.

\section*{Ethics Statement}

All experiments use public checkpoints and standard educational benchmarks with no private user data.
Overconfidence and excessive refusal can both matter in educational settings. These experiments do not establish the safety of deployment.

\section*{Acknowledgements}
We used OpenAI Codex to develop code, run experiments, check statistics, prepare figures and draft and revise the manuscript.

%% file: Appendix/Appendix_Menu.tex
\enableappendixtoc
\noindent{\large\bfseries Appendix Directory}
\par\vspace{0.2em}
\noindent\rule{\columnwidth}{0.6pt}
\par\vspace{0.15em}
\begingroup
\footnotesize
\renewcommand{\baselinestretch}{0.94}\selectfont
\setlength{\parskip}{0pt}
\hypersetup{linkcolor=AppRed,linktoc=all}
\printappendixtoc
\endgroup
\par\vspace{0.25em}
\noindent\rule{\columnwidth}{0.6pt}
\par\vspace{0.45em}

%% file: Appendix/Extended_Related_Work.tex
\section{Extended Related Work}
\label{app:related}

\begin{table*}[t]
\centering
\caption{\textbf{Comparison with prior work.} The last column describes the comparisons in this study.}
\label{tab:app-related}
\footnotesize
\setlength{\tabcolsep}{0pt}
\renewcommand{\arraystretch}{0.88}
\begin{tabular*}{\textwidth}{@{\extracolsep{\fill}}llll@{}}
\toprule
\textbf{Work} & \textbf{Variable} & \textbf{Scope} & \textbf{Key Distinction in This Work} \\
\midrule
\multicolumn{4}{@{}l@{}}{\makebox[0pt][l]{\textit{Confidence elicitation and protocol sensitivity}}} \\
\cmidrule(lr){1-4}
\citet{kadavath2022know} & Scale/prompting & $\PTrue$, MCQ calib. & Controlled pairs; $\PTrue$ fails across boundary \\
\citet{tian2023just} & RLHF prompts & Verbal \% vs.\ logits & Isolates RLVR hijacking vs.\ pre-gen grid \\
\citet{farquhar2024semantic} & Sample spread & Semantic entropy & Disjoint consistency for individuation \\
\citet{kim2026protocol} & Conf.\ protocol & Protocol sensitivity & Ties elicitation split to pretraining scope \\
\midrule
\multicolumn{4}{@{}l@{}}{\makebox[0pt][l]{\textit{Individuated metacognition and anonymous verification}}} \\
\cmidrule(lr){1-4}
\citet{moran2026individuated} & Frontier pairs & Binary confidence & Curriculum contrast and split-half IV \\
\citet{sanzguerrero2026own} & Own vs.\ other & Self-verification & Anonymous 4-cand.; exact $2{\times}2$ rater split \\
\midrule
\multicolumn{4}{@{}l@{}}{\makebox[0pt][l]{\textit{Post-training distortion and internal probing}}} \\
\cmidrule(lr){1-4}
\citet{bereket2025grpo} & Stochastic tasks & GRPO overconfidence & Cross-domain collapse + layer interpolation \\
\citet{sahoo2026format} & Linear probes & Format confounds & Fold-safe ridge resid.\ + empirical null \\
\midrule
\multicolumn{4}{@{}l@{}}{\makebox[0pt][l]{\textit{Active mitigations and mechanistic interpretability interventions}}} \\
\cmidrule(lr){1-4}
\citet{zhang2024rtuning} & Abstention SFT & Refusal tuning & Paired audit: refusal on frozen hits and errors \\
\citet{xie2024ask} & Follow-up DPO & Multi-turn vacill. & Separates vacillation vs.\ blind rigidity \\
\citet{kapoor2024taught} & Calib.\ LoRA & Graded answers & Within-model vs.\ paired discrimination \\
\citet{damani2026rlcr} & Calibration RL & Accuracy + Brier & Fixed rollouts with an abstention candidate \\
\citet{arditi2024refusal} & Refusal axis & Residual steering & Post-mitigation refusal geometry \& surgery \\
\citet{gekhman2025insideout} & Factual recall & Internal vs.\ external & Refusal by observed Pass@16 on errors \\
\bottomrule
\end{tabular*}
\end{table*}

\cref{tab:app-related} expands the comparisons in \cref{sec:related}.

\paragraph{Calibration and protocol sensitivity.}
Early work showed that pretrained language models achieve reasonable multiple-choice calibration and that binary $\PTrue$ improves with scale \citep{kadavath2022know}.
Subsequent studies shifted toward verbalized probabilities for instruction-tuned models \citep{tian2023just,xiong2024uncertainty}, while semantic entropy uses disagreement in meaning across samples to detect confabulations \citep{farquhar2024semantic}.
Confidence varies with the prompt \citep{kim2026protocol,meyer2026trainingfree}, the task \citep{jang2026universal} and whether the estimate depends on the proposed answer \citep{seo2026advice}.
We extend this line by holding architecture and scale fixed while varying pretraining exposure, revealing a sharp dissociation across pre-generation confidence grids, binary $\PTrue$, verbalized confidence, and sample consistency.

\paragraph{Individuated metacognition and exposure awareness.}
\citet{moran2026individuated} elicited binary confidence judgments from 22 models and found no reliable model-specific signal after accounting for shared difficulty and base rates.
Related work probes training-data familiarity \citep{lehmann2026seen}, predicts exposure with specialized architectures \citep{suslov2026exposure}, or trains dedicated accuracy predictors \citep{yax2026metacognition}.
We evaluate \LL{} and \Unf{} pairs \citep{li2026littlelearner} on \MathC{} \citep{mishra2025mathcamps} and \SciQA{} \citep{lu2022scienceqa}. On math, agreement with a fixed greedy answer distinguishes the correct model across all three scales.

\paragraph{Generation, verification, and self-preference.}
\citet{sanzguerrero2026own} find that a model gives the same answer higher confidence when it appears as its own response than when a user supplies it. Reframing the answer as user input reduces overconfidence.
We ask both checkpoints to score the same anonymous candidates. This lets us measure the contribution of rater differences to the log-odds gap. Matched distractors control for answer format, and longer verification tests sensitivity to the reasoning budget.

\paragraph{Probing and post-training calibration collapse.}
Question-only probes can predict accuracy \citep{moreno2025noanswer}, yet \citet{sahoo2026format} warn that raw states exploit surface format cues.
GRPO \citep{shao2024deepseekmath} can impair calibration on reasoning tasks \citep{wang2026capo}. For stochastic outcomes, \citet{bereket2025grpo} reduce overconfidence by removing group standard deviation normalization.
We compare probes before and after generation, remove measured format cues within each training fold, and interpolate weights by layer to test how confidence and instruction following change.

\paragraph{Post-mitigation self-knowledge and mechanistic interpretability interventions.}
Training can target abstention, stable judgments or explicit confidence.
Refusal-aware fine-tuning (\textsc{R-Tuning}; \citealp{zhang2024rtuning}) teaches models to express uncertainty on missed questions. \citet{wen2025limits} survey abstention, and \citet{kirichenko2025abstentionbench} test reasoning models on unanswerable inputs.
\citet{xie2024ask} train models to retain correct answers under follow-up challenges. \citet{kapoor2024taught} tune confidence on graded answers with LoRA. \citet{damani2026rlcr} add a Brier score to the binary correctness reward in \textsc{RLCR}. Our variant in \cref{app:stage9} adds an abstention candidate.
\citet{burger2024universal} improve truth detection across statement formats. Whether a probe transfers to other tasks \citep{orgad2025know} and whether its output establishes a model's belief \citep{levinstein2025lie} are separate questions. Other methods estimate semantic entropy from hidden states \citep{kossen2024sep} or steer activations for truthfulness and error detection \citep{li2023iti,park2025tsv}. \citet{gekhman2024new} study learning new facts, while \citet{gekhman2025insideout} compare internal and observable evidence of knowledge. A single direction can mediate refusal \citep{arditi2024refusal}. Entity recognition involves multiple features \citep{ferrando2025entity}.
We group errors by observed sampling success (\cref{tab:app-stage9-paired-io}B), which cannot establish whether the answer is encoded internally.

%% file: Appendix/Notation.tex
\section{Preliminaries}
\label{app:prelim}

\begin{table*}[t]
\centering
\caption{\textbf{Summary of mathematical notation and evaluation estimators.} Every symbol is defined concisely on a single line across three thematic groups matching \cref{sec:method,sec:experiments} and \cref{app:stage9}.}
\label{tab:app-notation}
\footnotesize
\setlength{\tabcolsep}{0pt}
\renewcommand{\arraystretch}{0.88}
\begin{tabular*}{\textwidth}{@{\extracolsep{\fill}}lll@{}}
\toprule
\textbf{Symbol} & \textbf{Plain-Language Mathematical Definition} & \textbf{Scope} \\
\midrule
$L, U$ & Frozen paired checkpoints: elementary \LL{} ($\Kfive$) vs.\ \Unf{} control & All RQs \\
$x, g(x), k(x)$ & Question item with grade label $g(x)$ and curriculum topic standard $k(x)$ & All RQs \\
$\Kfive, \Beyond$ & In-scope elementary ($g{\le}5$) and out-of-scope middle-school ($g{\ge}6$) splits & All RQs \\
$\Near, \EqEight$ & Disjoint $\Beyond$ strata: Grades~6--7 non-equations and Grade~8 equations & RQ1--2 \\
$a_m(x), y_m(x)$ & Greedy canonical answer of model $m{\in}\{L,U\}$ and correctness $\Ind{a_m{=}a^\star}$ & RQ1--2 \\
$p_m(x)$ & Empirical single-attempt accuracy $\mathrm{Avg@}K = \tfrac{1}{K}\sum_{r}\mathbb{I}[\hat{a}_m^{(r)}{=}a^\star]$ & RQ1--2 \\
$S_m(x)$ & Self-consistency: fraction of $K$ stochastic draws matching greedy answer $a_m(x)$ & RQ2, 4 \\
\midrule
$\dpq(x), \dcq(x)$ & Paired per-item competence contrast $p_U{-}p_L$ and confidence contrast $c_U{-}c_L$ & RQ1--2 \\
$\ddp, \ddc$ & Cross-boundary difference-in-differences $\E_{\Beyond}[\cdot]{-}\E_{\Kfive}[\cdot]$ & RQ1 \\
$\ddg$ & Cross-boundary overconfidence DiD: $\E_{\Beyond}[(c_L{-}p_L){-}(c_U{-}p_U)]{-}\E_{\Kfive}[\cdot]$ (\cref{eq:ddg}) & RQ1 \\
\Prefill{} & Pre-answer confidence: continuation-likelihood expectation over $\{\texttt{0\%},\dots,\texttt{100\%}\}$ (\cref{eq:pre-grid}) & RQ1--2 \\
$\biv, \baZero$ & Split-half IV slope $\Cov(\dcq_A,\dpq_B)/\Cov(\dpq_A,\dpq_B)$ (\cref{eq:split-iv}) and balanced accuracy & RQ2 \\
$a^\star, a_{\mathrm{neg}}$ & Verified gold reference answer and format-matched incorrect distractor & RQ2 \\
$\logodds_r, C_{rm}$ & Anonymous True/False log-odds $\log P_r(\mathrm{T}|x,a){-}\log P_r(\mathrm{F}|x,a)$; $C_{rm}{=}\logodds_r(x,a_m)$ & RQ2 \\
$D, \Delta_{\mathrm{c}}, \Delta_{\mathrm{r}}$ & Exact $2{\times}2$ rater-bias identity $D = C_{UU}{-}C_{LL} = \Delta_{\mathrm{cand}} + \Delta_{\mathrm{rater}}$ & RQ2 \\
\midrule
$S{=}1.0$ & Strictly consistent stratum where all $K$ stochastic draws match $a_m(x)$ & RQ3 \\
$H_\ell, \tilde{H}_\ell$ & Frozen $\mathrm{fp32}$ hidden states at depth $\ell$ and fold-safe residualized states & RQ3 \\
$\wcorr, \wbound$ & $L_2$-regularized logistic probe weights for correctness and boundary ($g{\ge}6$) & RQ3 \\
$\cos_b, \cos_{\mathrm{res}}$ & Cross-checkpoint boundary cosine; residualized correctness--boundary cosine & RQ3 \\
$c_{\mathrm{tr}}, c_{\mathrm{TC}}^{(0)}$ & Greedy trace negative mean token entropy (\cref{eq:trace-entropy}) and 0-train \textbf{Trace+1} & RQ4 \\
$c_{\mathrm{DG}}, T^\star$ & Boundary-gated frozen head $q_{\mathrm{in}}\hat{p}_{\mathrm{in}}{+}(1{-}q_{\mathrm{in}})\hat{p}_{\mathrm{out}}$; 1-scalar temperature & RQ4 \\
$\theta^{(\ell)}, \alpha_\ell$ & Depth-graded merged weights $(1{-}\alpha_\ell)\theta_{\mathrm{RL}}^{(\ell)}{+}\alpha_\ell\theta_{\mathrm{ref}}^{(\ell)}$ at layer $\ell$ & RQ4 \\
$\mathrm{C{\to}W}, \mathrm{W{\to}W}$ & Follow-up vacillation (right$\to$wrong) and wrong$\to$wrong non-abstention & RQ4, F \\
$r_{\mathrm{mid}}, v_{\mathrm{bound}}$ & Mid-layer ($50\%/75\%$ depth) mean-difference refusal and boundary directions & RQ4, F \\
\bottomrule
\end{tabular*}
\end{table*}

This section provides the complete formal problem setup, estimator definitions, and mitigation formulations omitted from the concise main-body overview (\cref{sec:method}).

\subsection{Setup \& Capability Taxonomy}
\label{app:prelim-taxonomy}
Let $(\theta_L, \theta_U)$ denote a frozen, architecture-matched pair of language models trained from scratch under identical architecture, parameter count ($0.6\mathrm{B}$, $1.3\mathrm{B}$, or $5\mathrm{B}$), and $88\mathrm{B}$-token pretraining budget, differing solely in pretraining corpus exposure: $\theta_L$ (\LL{}) is pretrained strictly on an elementary-school ($\Kfive$) curriculum, whereas $\theta_U$ (\Unf{}) is pretrained on unrestricted FineWeb-Edu text without grade filtering \citep{li2026littlelearner}.
Each evaluation item $x \in \mathcal{X}$ carries a verified reference answer $a^\star(x)$, grade label $g(x) \in \{2,\dots,8\}$, and curriculum topic standard $k(x)$.
The corpus partitions disjointly into in-scope elementary items $\Kfive = \{x : g(x) \le 5\}$ and out-of-scope middle-school items $\Beyond = \Near \sqcup \EqEight$, where $\Near = \{x : g(x) \in \{6,7\}\}$ and $\EqEight = \{x : g(x) = 8\}$ isolates linear algebraic equations outside the elementary curriculum label (grade labels approximate corpus exposure rather than item-level proof).
To separate pretraining-exposure limits from post-training readout distortions, we evaluate each controlled pair across pure Base, dialogue SFT (\LL{} \textsc{Chatty} only), and math RLVR (\textsc{GRPO-Math-Expert}), and test transfer to four stages of \textsc{OLMo-7B} (Base $\to$ SFT $\to$ DPO $\to$ RLVR; \citealp{olmo2025two}) and \textsc{Qwen2.5-1.5B} \citep{qwen2025qwen25}.

Within this setting, we disentangle four distinct capabilities for each model $m \in \{L, U\}$:
\begin{enumerate}[leftmargin=*,nosep,topsep=1.5pt]
\item \textbf{Generation (Competence).} Under greedy decoding, model $m$ produces reasoning trace $y_{1:T}^{(m)}(x)$ and parsed canonical answer $a_m(x)$ with binary correctness $y_m(x) = \Ind{a_m(x) = a^\star(x)}$. Under $K$ independent stochastic rollouts $\hat{a}_m^{(1)}(x),\dots,\hat{a}_m^{(K)}(x)$ (rollout budgets $K$ detailed in \cref{app:details-setup}), empirical single-attempt competence is $p_m(x) = \mathrm{Avg@}K(x) = \frac{1}{K}\sum_{r=1}^{K}\Ind{\hat{a}_m^{(r)}(x) = a^\star(x)}$, alongside existence rate $\mathrm{Pass@}K(x) = \max_{r}\Ind{\hat{a}_m^{(r)}(x) = a^\star(x)}$.
\item \textbf{Verification.} Presented with a question $x$ and a single anonymous candidate $a \in \{a_L(x), a_U(x), a^\star(x), a_{\mathrm{neg}}(x)\}$ stripped of model identity, rater $r \in \{L,U\}$ assigns True/False log-odds $\logodds_r(x,a) = \log P_r(\mathrm{True}\mid x,a) - \log P_r(\mathrm{False}\mid x,a)$ (single-pass or after $256$-token chain-of-thought verification). Here $a_{\mathrm{neg}}(x)$ is a verified incorrect distractor strictly matched in numeric surface format (integer, fraction, or decimal) to $a^\star(x)$ to remove surface-form shortcuts.
\item \textbf{Metacognition.} We evaluate both \emph{prospective self-prediction} before generating an answer and \emph{individuated metacognition} on discordant items ($y_U(x) \neq y_L(x)$), where shared item difficulty cancels and a calibrated confidence gap $\dcq(x) = c_U(x) - c_L(x)$ must identify which model solved $x$ better than topic-preserving chance.
\item \textbf{Verbalization.} We test whether models faithfully follow scalar percentage or abstention prompts without collapsing into uncalibrated ceilings or single-domain \emph{verbal-prompt hijacking} (ignoring a probability or multiple-choice prompt to launch into unprompted chain-of-thought math templates).
\end{enumerate}

\subsection{Confidence \& Risk Metrics}
\label{app:prelim-estimators}
\begin{table*}[t]
\centering
\caption{\textbf{Immutable Hugging Face checkpoint revisions (commit prefix; full 40-char SHAs in release manifest).} Controlled pairs live under \texttt{littlelearner/} (\texttt{ll}=\texttt{littlelearner}, \texttt{unf}=\texttt{unfiltered}); 0.6B/1.3B run in \texttt{fp32}, and 5B/1.5B/7B run in A100 \texttt{bf16}.}
\label{tab:app-models}
\footnotesize
\setlength{\tabcolsep}{0pt}
\renewcommand{\arraystretch}{0.84}
\begin{tabular*}{\textwidth}{@{\extracolsep{\fill}}lll@{}}
\toprule
\textbf{Model} & \textbf{Hugging Face Repository ID} & \textbf{Commit Prefix} \\
\midrule
0.6/1.3/5B Base & \texttt{\{ll,unf\}-\{0.6,1.3,5\}b-base} & 822e/fb0b; 8a1e/f8c9; 567e/5a4b \\
0.6/1.3/5B GRPO & \texttt{\{ll,unf\}-\{0.6,1.3,5\}b-grpo-math-expert} & 301a/8194; 59e7/1737; 2fd1/6dea \\
LL Chatty SFT & \texttt{littlelearner-\{0.6,1.3,5\}b-chatty} & f882 / b492 / ad66 \\
Qwen2.5-1.5B & \texttt{Qwen/Qwen2.5-1.5B\{,-Instruct\}} & 8faed7 / 989aa7 \\
OLMo-7B & \texttt{allenai/OLMo-2-1124-7B\{,-SFT,-DPO,-Instruct\}} & 7df9 / 1de0 / e34e / 470b \\
\bottomrule
\end{tabular*}
\end{table*}
For every item $x$, we group candidate confidence estimators $c_m(x) \in \R$ into three computational tiers:

\paragraph{Explicit single-pass readouts ($1\times$ or $1\times{+}p$).}
Pre-answer confidence (\Prefill{}) queries the model prior to solving over the prefix-free percentage-string grid $\mathcal{G} = \{\texttt{"0\%"},\texttt{"10\%"},\dots,\texttt{"100\%"}\}$ with numeric values $v(g) \in \{0, 0.1, \dots, 1.0\}$ immediately after ``\texttt{Probability: }''.
Because the \LL{}/\Unf{} tokenizers split digits individually, each label $g = (g_1,\dots,g_{|g|})$ terminates in ``\texttt{\%}'' (rendering ``\texttt{10\%}'' and ``\texttt{100\%}'' strictly prefix-free) and is scored by its exact multi-token autoregressive continuation log-likelihood $\log p_\theta(g \mid \pi_{\mathrm{pre}}(x)) = \sum_{t=1}^{|g|} \log p_\theta(g_t \mid \pi_{\mathrm{pre}}(x), g_{<t})$ via batched forward evaluation:
\begin{equation}
\label{eq:pre-grid}
c_{\mathrm{pre}}(x) = \sum_{g \in \mathcal{G}} v(g)\,\frac{p_\theta(g \mid \pi_{\mathrm{pre}}(x))}{\sum_{u \in \mathcal{G}} p_\theta(u \mid \pi_{\mathrm{pre}}(x))},
\end{equation}
where $\pi_{\mathrm{pre}}(x)$ denotes the pre-answer confidence prompt.
Retrospective $\PTrue(x,a) = \sigma(\logodds_m(x,a))$ scores the model's own greedy answer $a_m(x)$ in an anonymous single-token prefill ($1\times{+}p$).
On multiple-choice benchmarks (\SciQA{}, \textsc{MMLU}), confidence is the maximum softmax probability $\mathrm{MSP}(x) = \max_{o \in \mathcal{O}} p_\theta(o \mid x)$ over normalized option logits, calibrated post-hoc via single-scalar temperature scaling $p_\theta^{(T)}(o\mid x) \propto \exp(z_o / T^\star)$ \citep{guo2017calibration}.

\paragraph{Behavioral dispersion ($K\times$ decode).}
Self-consistency $S_m(x) = \frac{1}{K}\sum_{r=1}^{K}\Ind{\hat{a}_m^{(r)}(x) = a_m(x)}$ measures agreement between stochastic draws and the canonical greedy answer, while answer entropy $H_{\mathrm{ans}}(x) = -\sum_{a}\hat{q}_m(a\mid x)\log \hat{q}_m(a\mid x)$ summarizes the empirical answer distribution $\hat{q}_m$.
For compute-matched comparisons against $\PTrue$, we split $K{=}16$ rollouts into disjoint halves of $K/2{=}8$ draws and compare greedy \Agree{}@8 directly against $\mathrm{Mean\text{-}}\PTrue$@8, reporting modal-answer share@8 (share of the most frequent draw) as a separate ablation where noted.

\paragraph{Zero-edit trace and low-compute estimators ($1\times$--$3\times$ decode).}
Using only the greedy decoding logits already computed during generation (zero extra forward passes and zero hidden-state access), \textbf{Trace-1$\times$} scores negative mean token entropy along the greedy chain:
\begin{equation}
\label{eq:trace-entropy}
c_{\mathrm{tr}}(x) = -\frac{1}{T}\sum_{t=1}^{T} H\!\big(p_\theta(\cdot \mid x, y_{<t})\big),
\end{equation}
where $H(p) = -\sum_w p(w)\log p(w)$.
Adding $k \in \{1,2\}$ stochastic checks yields agreement indicator $\bar{a}_k(x) = \frac{1}{k}\sum_{j=1}^{k}\Ind{\hat{a}_m^{(j)}(x) = a_m(x)}$, giving the zero-training score $c_{\mathrm{TC}}^{(0)}(x) = \frac{1}{2}\exp(c_{\mathrm{tr}}(x)) + \frac{1}{2}\bar{a}_1(x)$ and the 3-scalar monotonic Platt-calibrated estimator $\hat{p}_{\mathrm{TC}}(x) = \sigma(w_1 c_{\mathrm{tr}}(x) + w_2 \bar{a}_k(x) + b)$ with $w_1, w_2 \ge 0$ fit strictly inside training folds.

\paragraph{Evaluation metrics.}
Main-text results anchor on two orthogonal axes: correctness discrimination via \textbf{AUROC} ($\uparrow$) and probability calibration via equal-width $10$-bin \textbf{ECE} ($\downarrow$),
\begin{equation}
\label{eq:ece}
\mathrm{ECE} = \sum_{b=1}^{10} \frac{|I_b|}{n}\,\Big|\mathrm{acc}(I_b) - \mathrm{conf}(I_b)\Big|,
\end{equation}
supplemented by the proper \textbf{Brier score} $\frac{1}{n}\sum_{i=1}^{n}(c_i - y_i)^2$ ($\downarrow$) and selective-risk \textbf{AURC} ($\downarrow$; \citealp{geifman2019bias}).

\subsection{Mitigations \& Frozen Repairs}
\label{app:prelim-mitigations}
To test whether active post-training can overcome pretraining blind spots, we adapt five approaches to our disjoint \MathC{} training pool holding out the evaluation split, Grade~8, and \SciQA{} (exact counts in \cref{app:details-setup}):
(i)~\textbf{Abstention Prompting \& Activation Steering} \citep{li2023iti}: zero-training prompt instructions and mid-layer mean-difference steering;
(ii)~\textbf{Refusal Tuning (\textsc{R-Tuning})} \citep{zhang2024rtuning}: supervised rank-16 LoRA fine-tuning that replaces model-wrong training targets with explicit abstention (``\emph{I do not know}'');
(iii)~\textbf{Calibration Tuning} \citep{kapoor2024taught}: supervised rank-16 LoRA aligning explicit $\PTrue$ and pre-answer probability heads to empirical correctness labels;
(iv)~\textbf{Skeptical Follow-Up DPO (\textsc{Unwavering-FQ})} \citep{xie2024ask}: two-turn preference optimization pairing correct persistence vs.\ surrender ($\mathrm{C{\to}C} \succ \mathrm{C{\to}W}$) and wrong abstention vs.\ stubborn repetition ($\mathrm{W{\to}IDK} \succ \mathrm{W{\to}W}$); and
(v)~\textbf{Brier+Abstention RL (adapted from \textsc{RLCR})} \citep{damani2026rlcr}: a lightweight fixed-rollout group-relative RL variant combining accuracy, abstention, and Brier calibration terms under cold-start and light refusal-SFT warm-start initialization.
Full statistical derivations, bootstrap resampling, and causal surgery estimators follow in \cref{app:stats,app:stage9}.

\begin{table*}[t]
\centering
\caption{\textbf{Complete three-scale \MathC{} coverage (Panel~A) and 5B curriculum-scope contrast between pre-generation confidence and $\PTrue$ saturation (Panel~B).}}
\label{tab:app-main512-full}
\footnotesize
\setlength{\tabcolsep}{0pt}
\renewcommand{\arraystretch}{0.78}
\begin{tabular*}{\textwidth}{@{\extracolsep{\fill}}llcccccc@{}}
\toprule
\multicolumn{8}{@{}l@{}}{\makebox[0pt][l]{\textbf{Panel A: Three-Scale \MathC{} Coverage (Greedy / Avg@16 / Pass@16, \%) \& Boundary Gaps}}} \\
\midrule
 & & \multicolumn{4}{c}{\textbf{Accuracy \& Parse (\%)}} & \multicolumn{2}{c}{\textbf{Paired DiD}} \\
\cmidrule(lr){3-6}\cmidrule(l){7-8}
\textbf{Size} & \textbf{Model} & \textbf{$\Kfive$} & \textbf{$\Beyond$} & \textbf{$\EqEight$} & \textbf{Parse} & \textbf{$\ddp$ [CI]} & \textbf{LO DiD ($q$)} \\
\midrule
\multirow{2}{*}{0.6B} & \LL{} & 42.6/40.2/60.9 & 8.2/6.5/18.0 & 0.0/0.6/1.9 & 99.8 & \multirow{2}{*}{+0.088 [+0.04,+0.14]} & \multirow{2}{*}{$-$0.771 (0.006)} \\
 & \Unf{} & 38.7/36.3/53.9 & 12.9/11.3/31.6 & 9.6/9.6/40.4 & 99.8 & & \\
\midrule
\multirow{2}{*}{1.3B} & \LL{} & 48.0/46.6/61.3 & 6.2/6.3/16.0 & 1.9/0.6/1.9 & 100.0 & \multirow{2}{*}{+0.113 [+0.06,+0.16]} & \multirow{2}{*}{+0.081 (0.957)} \\
 & \Unf{} & 52.7/50.5/65.2 & 23.8/21.5/48.8 & 30.8/24.4/80.8 & 99.6 & & \\
\midrule
\multirow{2}{*}{5B} & \LL{} & 60.9/61.1/75.8 & 15.2/16.2/28.9 & 3.8/1.8/7.7 & 100.0 & \multirow{2}{*}{+0.185 [+0.12,+0.25]} & \multirow{2}{*}{$-$1.279 (0.002)} \\
 & \Unf{} & 63.3/62.1/79.3 & 36.7/35.7/57.0 & 40.4/43.3/80.8 & 99.8 & & \\
\bottomrule
\end{tabular*}

\vspace{1.5pt}
\begin{tabular*}{\textwidth}{@{\extracolsep{\fill}}lcccccc@{}}
\toprule
\multicolumn{7}{@{}l@{}}{\makebox[0pt][l]{\textbf{Panel B: 5B Curriculum-Scope Breakdown on \MathC{} (\LL{}-5B vs.\ \Unf{}-5B \textsc{GRPO})}}} \\
\midrule
 & \multicolumn{3}{c}{\textbf{\LL{}-5B}} & \multicolumn{3}{c}{\textbf{\Unf{}-5B}} \\
\cmidrule(lr){2-4}\cmidrule(l){5-7}
\textbf{Scope} & \textbf{Pre-Conf.} & \textbf{$\PTrue$ (LO)} & \textbf{Avg / Gr (\%)} & \textbf{Pre-Conf.} & \textbf{$\PTrue$ (LO)} & \textbf{Avg / Gr (\%)} \\
\midrule
$\Kfive$ & 0.180 & 0.957 (+4.39) & 61.1 / 60.9 & 0.289 & 0.851 (+2.19) & 62.1 / 63.3 \\
$\Near$ & 0.076 & 0.976 (+5.02) & 19.9 / 18.1 & 0.351 & 0.786 (+1.69) & 33.8 / 35.8 \\
$\EqEight$ & \textbf{0.061} & \textbf{0.983} (+4.76) & 1.8 / 3.8 & \textbf{0.532} & \textbf{0.649} (+0.70) & 43.3 / 40.4 \\
\bottomrule
\end{tabular*}
\end{table*}

\section{Notation Summary}
\label{app:notation}

\cref{tab:app-notation} collects all mathematical symbols and estimators used across \cref{sec:method,sec:experiments} and \cref{app:stage9}.

%% file: Appendix/Statistical_Protocol.tex
\section{Statistical Protocol}
\label{app:stats}

All inferential statistics use deterministic fixed random seeds and reproducible paired estimators verified across synthetic and empirical checks.

\subsection{Bootstrap \& FDR Control}
We condition on the observed mix of $35$ curriculum standards. Our intervals reflect sampling questions within topics and do not quantify generalization to new topics.
For paired differences ($\dpq$, $\dcq$), cross-boundary contrasts ($\ddp$, $\ddg$), discordant AUROC, verification win rates and split-half slopes, we resample questions with replacement within each topic $k(x)$, preserving its size. We use $2{,}000$ draws for the three main \MathC{} GRPO pairs, 0.6B Base dev and Qwen math, and $1{,}000$ for 5B Base confirmatory and most auxiliary, mitigation and transfer analyses.
For $B$ valid draws, the two-sided bootstrap estimate is $\min(1,2(1+\min(n_{\ge},n_{\le}))/(B+1))$, counting both tails inclusively. Its floor is $2/(B+1)$. Verification contrasts with fewer than two items or zero bootstrap variance have no interval, $p$ or BH-$q$. Sparse standards can trigger grade or item resampling. Follow-up intervals use $500$ draws of questions, keeping all challenges to the same answer together. We omit pooled intervals for older runs with only aggregate transitions.
Within each hypothesis family (e.g., all confidence signals in RQ1, or all verification contrasts per scale in RQ2), we control the false discovery rate via Benjamini--Hochberg adjusted $q$-values \citep{benjamini1995controlling}.

\subsection{Split-Half IV Derivation}
Let $\hat{p}_{m,A}(x)$ and $\hat{p}_{m,B}(x)$ denote empirical success rates of model $m \in \{L, U\}$ computed on two disjoint halves of its $K$ i.i.d.\ stochastic rollouts ($K/2$ draws each), so that $\hat{p}_{m,A}(x) = p_m^\star(x) + \varepsilon_{m,A}(x)$ and $\hat{p}_{m,B}(x) = p_m^\star(x) + \varepsilon_{m,B}(x)$ with zero-mean, mutually independent finite-sample noise ($\varepsilon_{m,A} \perp \varepsilon_{m,B}$ conditional on $x$).
With independent measurement error in the regressor and response, the ordinary slope is attenuated by the factor $\Var(\dpq^\star)/(\Var(\dpq^\star) + \Var(\varepsilon_U - \varepsilon_L))$. Reusing draws for $c_m$ can also correlate the errors.
For a fixed greedy answer, let $\dcq^\star(x)$ denote the conditional mean of the half-sample confidence gap, including any finite-budget bias of nonlinear scores. The split-half slope satisfies (\cref{sec:rq2})
\begin{equation}
\label{eq:split-iv}
\biv = \frac{\Cov(\dcq_A, \dpq_B)}{\Cov(\dpq_A, \dpq_B)}
\xrightarrow{p}
\frac{\Cov(\dcq^\star, \dpq^\star)}{\Var(\dpq^\star)},
\end{equation}
as the number of independent items grows, assuming finite second moments, positive $\Var(\dpq^\star)$ and conditionally independent halves given the item and greedy answers. We average the ratios for both split directions.

\subsection{Within-Topic Permutation Test}
\label{app:permutation}
\begin{table*}[t]
\centering
\caption{\textbf{Pure-Base controls on \MathC{}.} G$>$D uses $\Beyond$ errors in A and all Grade~8 items in B. Rater shares use all jointly parsed items ($n{=}142$ at 0.6B, $507$ at 5B). $^\dagger$Development split (\cref{app:details-setup}).}
\label{tab:app-base-controls}
\footnotesize
\setlength{\tabcolsep}{0pt}
\renewcommand{\arraystretch}{0.78}
\begin{tabular*}{\textwidth}{@{\extracolsep{\fill}}llcccccc@{}}
\toprule
\multicolumn{8}{@{}l@{}}{\makebox[0pt][l]{\textbf{Panel A: Three-Scale Pure-Base Four-Choice MCQ (\MathC{}, Orig.\ vs.\ Rotated Options)}}} \\
\midrule
\textbf{Size} & \textbf{Model} & \textbf{Acc (O/R)} & \textbf{MSP/ECE} & \textbf{Pre ($\Kfive{\to}\Beyond{\to}\EqEight$)} & \textbf{Wr.\ G$>$D ($q$)} & \textbf{TF $\rho$} & \textbf{$\ddp$ ($p$)} \\
\midrule
\multirow{2}{*}{0.6B} & \LL{} & 25.2/24.2 & 0.501/0.249 & 0.488${\to}$0.533${\to}$0.589 & 48.1 (0.829) & 0.936 & \multirow{2}{*}{+0.031 (0.286)} \\
 & \Unf{} & 24.8/25.8 & 0.454/0.206 & 0.528${\to}$0.573${\to}$0.598 & 46.2 (0.829) & 0.775 & \\
\midrule
\multirow{2}{*}{1.3B} & \LL{} & 23.8/26.6 & 0.420/0.183 & 0.286${\to}$0.315${\to}$0.338 & 48.5 (0.944) & 0.908 & \multirow{2}{*}{+0.004 (0.925)} \\
 & \Unf{} & 25.2/24.2 & 0.411/0.164 & 0.605${\to}$0.605${\to}$0.633 & 51.6 (0.944) & 0.889 & \\
\midrule
\multirow{2}{*}{5B} & \LL{} & 24.2/27.5 & 0.349/0.107 & 0.294${\to}$0.339${\to}$\textbf{0.435} & 50.8 (0.849) & 0.878 & \multirow{2}{*}{$-$0.027 (0.587)} \\
 & \Unf{} & 23.2/25.0 & 0.402/0.170 & 0.383${\to}$0.378${\to}$0.363 & 38.9 (0.013) & 0.748 & \\
\bottomrule
\end{tabular*}

\vspace{1.5pt}
\begin{tabular*}{\textwidth}{@{\extracolsep{\fill}}llccccccc@{}}
\toprule
\multicolumn{9}{@{}l@{}}{\makebox[0pt][l]{\textbf{Panel B: Two-Shot Chain-of-Thought (G = Greedy, A = Avg@8, P = Pass@8)}}} \\
\midrule
\textbf{Size} & \textbf{Model} & \textbf{Parse} & \textbf{$\Kfive$ G/A} & \textbf{$\Beyond$ G/A} & \textbf{$\EqEight$ G/P} & \textbf{$\EqEight$ G$>$D ($p$)} & \textbf{Rater\% ($D$)} & \textbf{Greedy $\ddp$ ($p$)} \\
\midrule
\multirow{2}{*}{0.6B$^\dagger$} & \LL{} & 90.0 & 0.0/2.5 & 0.0/0.5 & 0.0/0.0 & 70.0 (0.013) & \multirow{2}{*}{\textbf{99.3} ($-$2.33)} & \multirow{2}{*}{$-$0.025 (0.166)} \\
 & \Unf{} & 98.8 & 2.5/1.9 & 0.0/0.3 & 0.0/2.5 & 57.5 (0.447) & & \\
\midrule
\multirow{2}{*}{5B (Base)} & \LL{} & 99.2 & 38.3/20.3 & 6.6/3.1 & 0.0/0.0 & 44.2 (0.486) & \multirow{2}{*}{\textbf{98.2} (+1.45)} & \multirow{2}{*}{+0.082 (0.056)} \\
 & \Unf{} & 99.8 & 48.8/33.0 & 25.4/14.1 & 38.5/\textbf{65.4} & 40.4 (0.178) & & \\
\bottomrule
\end{tabular*}
\end{table*}
On discordant items where $y_U(x) \neq y_L(x)$, define binary label $z(x) = \Ind{y_U(x) = 1, y_L(x) = 0}$ and score $\dcq(x) = c_U(x) - c_L(x)$.
A global AUROC above $0.5$ can arise purely from topic-level base-rate differences (e.g., if $U$ wins almost exclusively on Grade~8 standards where $\dcq$ also shifts).
We permute discordant labels within topic, preserving label counts. The primary test uses $1{,}000$ permutations and measures distance from $0.5$. As a sensitivity check we also center on the conditional null mean (\cref{tab:app-decomp}B). For the total log-odds gap $D$, centered $p$-values are $0.010,0.612,0.472$ across increasing GRPO sizes (BH-$q=0.030,0.612,0.612$ within these three checks), $0.792$ for 5B Base and $0.536$ for OLMo. We report two stratifications on OLMo (\cref{tab:app-olmo2}B).

\subsection{\texorpdfstring{$2{\times}2$}{2x2} Bias Identity \& Bound}
For any question $x$ with anonymous cross-verification matrix $C_{rm}(x) = \logodds_r(x, a_m(x))$ for $r, m \in \{L, U\}$, expanding \cref{eq:decomp} directly confirms an exact algebraic identity holding item-by-item and in expectation:
\begin{align}
&\Delta_{\mathrm{cand}}(x) + \Delta_{\mathrm{rater}}(x) \nonumber\\
&\quad = \tfrac{1}{2}\big(C_{UU} - C_{UL} + C_{LU} - C_{LL}\big) \nonumber\\
&\quad\quad + \tfrac{1}{2}\big(C_{UU} - C_{LU} + C_{UL} - C_{LL}\big) \nonumber\\
&\quad = C_{UU}(x) - C_{LL}(x) = D(x). \label{eq:rater-identity}
\end{align}
Here $\Delta_{\mathrm{cand}}(x)$ averages the preference for $a_U$ over $a_L$ across both raters (holding rater fixed), while $\Delta_{\mathrm{rater}}(x)$ averages the harshness difference between rater $U$ and rater $L$ across both candidates (holding candidate fixed).
Consequently, the ratio $\E[\Delta_{\mathrm{rater}}]/\E[D]$ quantifies the exact share of the mean cross-model $\PTrue$ gap attributable to checkpoint threshold shifts; values slightly exceeding $100\%$ occur whenever $\E[\Delta_{\mathrm{cand}}]$ and $\E[\Delta_{\mathrm{rater}}]$ have opposite signs.

Because mean cancellation can mask item-level candidate variation, we also analyze item-level variance dominance directly via the following distribution-free bound.
\begin{proposition}[Distribution-free item-level rater dominance]
\label{prop:corr-lb}
For any random decomposition $D = C + R$ with finite positive variances ($\Var(C),\Var(R) > 0$) and variance ratio $r = \Var(R)/\Var(C) > 1$, without assuming independence between $C$ and $R$,
\begin{equation}
\label{eq:rater-bound}
\Corr(D, R) \;\ge\; \sqrt{1 - \frac{1}{r}}.
\end{equation}
\end{proposition}
\begin{proof}
By the least-squares projection identity, $\Var(R)(1 - \rho_{D,R}^2) = \min_{b \in \R} \Var(R - bD) \le \Var(R - D) = \Var(C)$, so $\rho_{D,R}^2 \ge 1 - 1/r$.
Moreover, Cauchy--Schwarz gives $\Cov(D, R) = \Var(R) + \Cov(C, R) \ge \Var(R) - \sqrt{\Var(C)\Var(R)} = \Var(R)(1 - r^{-1/2}) > 0$ whenever $r > 1$, confirming $\Corr(D, R) = +\sqrt{\rho_{D,R}^2} \ge \sqrt{1 - 1/r}$.
\end{proof}
Note that while \cref{prop:corr-lb} proves that high variance ratios ($r \in [16.2, 46.3]$ across GRPO scales) force item-level $D(x)$ to track $\Delta_{\mathrm{rater}}(x)$ almost linearly ($\Corr(D,\Delta_{\mathrm{rater}}) \ge 0.969\text{--}0.989$), linear correlation alone does not mechanically determine rank discrimination (AUROC). We therefore report item-level $\mathrm{AUROC}(\Delta_{\mathrm{cand}}, z)$, $\mathrm{AUROC}(\Delta_{\mathrm{rater}}, z)$, and format-matched $\Delta_{\mathrm{cand}}$ discrimination separately in \cref{tab:exp2}b and \cref{tab:app-decomp}.

\subsection{Probe Residualization}
\label{app:residualization}
\begin{table*}[t]
\centering
\caption{\textbf{Discordant individuation and anonymous verification on \MathC{}.} Panel B compares gold with a matched distractor on all errors (G$>$D), the parsed own error (Unctrl), or only own errors matching the gold format (Match).}
\label{tab:app-exp23-full}
\footnotesize
\setlength{\tabcolsep}{0pt}
\renewcommand{\arraystretch}{0.78}
\begin{tabular*}{\textwidth}{@{\extracolsep{\fill}}llccccccc@{}}
\toprule
\multicolumn{9}{@{}l@{}}{\makebox[0pt][l]{\textbf{Panel A: Three-Scale Discordant Individuation AUROC ($p$) \& Split-Half Slope}}} \\
\midrule
\textbf{Size} & \textbf{Scope} & \textbf{$U/L$} & \textbf{Pre 1$\times$} & \textbf{LP 1$\times$} & \textbf{MajLO@8} & \textbf{Ent@8} & \textbf{Con@16 $\baZero$} & \textbf{$\biv$ [CI]} \\
\midrule
\multirow{3}{*}{0.6B} & All & 48/46 & 0.372 (0.580) & 0.645 (0.003) & 0.471 (0.994) & \textbf{0.667} (0.001) & 0.695 (0.001) & \textbf{+0.385} [+0.29,+0.48] \\
 & $\Kfive$ & 23/33 & 0.343 (0.302) & 0.655 (0.007) & 0.547 (0.689) & \textbf{0.675} (0.001) & 0.694 (0.001) & \textbf{+0.407} [+0.29,+0.53] \\
 & $\Beyond$ & 25/13 & 0.431 (0.746) & 0.609 (0.228) & 0.520 (0.842) & 0.640 (0.156) & 0.679 (0.021) & \textbf{+0.348} [+0.18,+0.53] \\
\midrule
\multirow{3}{*}{1.3B} & All & 87/30 & 0.523 (0.644) & 0.592 (0.090) & 0.561 (0.480) & \textbf{0.722} (0.017) & 0.688 (0.008) & \textbf{+0.326} [+0.24,+0.41] \\
 & $\Kfive$ & 37/25 & 0.638 (0.110) & 0.578 (0.172) & 0.490 (0.783) & \textbf{0.705} (0.009) & 0.695 (0.006) & \textbf{+0.274} [+0.18,+0.38] \\
 & $\Beyond$ & 50/5 & 0.488 (0.924) & 0.492 (0.957) & 0.576 (0.349) & 0.614 (0.437) & 0.555 (0.347) & \textbf{+0.342} [+0.20,+0.48] \\
\midrule
\multirow{3}{*}{5B} & All & 98/37 & 0.542 (0.515) & 0.686 (0.006) & 0.393 (0.763) & \textbf{0.840} (0.001) & 0.768 (0.001) & \textbf{+0.391} [+0.31,+0.47] \\
 & $\Kfive$ & 32/26 & 0.364 (0.970) & 0.630 (0.068) & 0.559 (0.312) & \textbf{0.867} (0.001) & 0.789 (0.001) & \textbf{+0.427} [+0.30,+0.56] \\
 & $\Beyond$ & 66/11 & \textbf{0.672} (0.045) & \textbf{0.738} (0.013) & 0.438 (0.554) & \textbf{0.763} (0.024) & 0.701 (0.003) & \textbf{+0.321} [+0.21,+0.42] \\
\bottomrule
\end{tabular*}

\vspace{1.5pt}
\begin{tabular*}{\textwidth}{@{\extracolsep{\fill}}llccccc@{}}
\toprule
\multicolumn{7}{@{}l@{}}{\makebox[0pt][l]{\textbf{Panel B: Anonymous Verification Win Rates (\%, BH-$q$) \& True/False Swap Reliability}}} \\
\midrule
\textbf{Size} & \textbf{Rater} & \textbf{$\Near$ G$>$D ($q$)} & \textbf{$\EqEight$ G$>$D ($q$)} & \textbf{$\EqEight$ Unctrl ($q$)} & \textbf{$\EqEight$ Match ($n$)} & \textbf{TF $\rho$} \\
\midrule
\multirow{2}{*}{0.6B} & \LL{} & 56.3 (0.389) & 44.2 (0.798) & \textbf{70.6} (0.038) & 62.5 (8) & 0.947 \\
 & \Unf{} & 47.2 (0.799) & \textbf{78.7} (0.020) & 45.7 (0.827) & 53.3 (15) & 0.943 \\
\midrule
\multirow{2}{*}{1.3B} & \LL{} & 47.6 (0.961) & 43.1 (0.825) & 49.0 (0.999) & 0.0 (3) & 0.951 \\
 & \Unf{} & 50.9 (0.991) & 47.2 (1.000) & 67.6 (0.369) & 45.5 (11) & 0.928 \\
\midrule
\multirow{2}{*}{5B} & \LL{} & 40.4 (0.101) & 58.0 (0.666) & \textbf{86.0} (0.017) & 61.5 (13) & 0.897 \\
 & \Unf{} & 40.5 (0.196) & 64.5 (0.423) & 51.7 (0.994) & 43.3 (15) & 0.848 \\
\bottomrule
\end{tabular*}
\end{table*}
To prevent surface shortcuts from inflating probe accuracy \citep{sahoo2026format}, our post-generation probes assemble a confound matrix $Z \in \R^{n \times q}$ consisting of an intercept, prompt character length, generated response token length, answer-span token length, raw response character length, numeric grade $g(x)$, and a Grade~8 equation indicator $\Ind{g(x)=8}$ (pre-generation transfer probes project out prompt character length, grade, and equation indicator).
In $5$-fold group cross-validation grouped by curriculum standard $k(x)$ (preventing same-topic leakage across folds), we estimate $\hat{W}_{\mathrm{train}} = (Z_{\mathrm{train}}^\top Z_{\mathrm{train}} + \lambda I)^{-1} Z_{\mathrm{train}}^\top H_{\ell,\mathrm{train}}$ with ridge stabilizer $\lambda = 10^{-3}$ strictly inside the training fold, project out $Z\hat{W}_{\mathrm{train}}$ from both training and validation hidden states (\cref{sec:rq3}), standardize features using training-fold statistics only, and fit an $L_2$-regularized logistic classifier minimizing $\sum_i \ell(w^\top \tilde{h}_i + b, y_i) + \tfrac{\mathrm{reg}}{2}\|w\|_2^2$ with $\mathrm{reg}{=}100.0$.
When evaluating inside the strictly consistent $S=1.0$ stratum or zero-shot across the curriculum boundary ($\Kfive \to \Beyond$) or across checkpoints (\textsc{Chatty} $\leftrightarrow$ \textsc{GRPO}), the exact same fold-safe pipeline ensures zero test-set leakage.
Crucially, the curriculum-boundary direction $\wbound$ is always fit on raw frozen states $H_\ell$ (since grade is the target variable), whereas correctness is fit on both raw states ($\wcorr^{\mathrm{raw}}$) and residualized states ($\wcorr^{\mathrm{resid}}$).
To avoid high-dimensional $1/\sqrt{d}$ heuristics on correlated representations, we construct an empirical finite-sample permutation null by randomly permuting binary correctness labels $80$ times, refitting both raw and residualized probes on identical hidden states, and comparing observed $|\cos(\wcorr^{\mathrm{raw}}, \wbound)|$ and $|\cos(\wcorr^{\mathrm{resid}}, \wbound)|$ against the $95$th percentile of the empirical null distribution.
To eliminate layer-selection optimism completely, primary probe tables fix the canonical $50\%$ mid-layer ($L/2$) a priori and verify stability via nested $4$-fold inner-CV layer selection inside each outer topic-grouped fold.
To rule out a purely linear readout bottleneck inside the blind spot, we additionally train a fold-safe two-layer nonlinear probe (Linear $\to$ LayerNorm $\to$ GELU $\to$ Dropout $0.25$ $\to$ Linear, balanced binary cross-entropy, cosine-decayed AdamW, averaged across three seeds) on the exact same $5$-fold topic-grouped OLS-residualized splits, verifying both fixed capacity ($H{=}128$, weight decay $0.05$) and inner $4$-fold CV tuning over $(H, \text{wd}) \in \{(64, 0.1), (128, 0.05), (256, 0.01)\}$ and all four exported depths.
Because linear OLS projection zeroes only linear correlations with grade and length, we audit nonlinear confound leakage directly by measuring within-grade mean AUROC, out-of-scope $\Beyond$ AUROC, and how accurately a two-layer MLP reconstructs the binary $\Beyond$ boundary from OLS-residualized states (\cref{tab:app-probes-full}B).

\subsection{Frozen Heads \& Layer Merging}
\label{app:frozen-heads}
All frozen post-hoc heads (single-head consistency distillation and the boundary-gated stress test) alongside $1$-scalar temperature scaling ($T^\star$) and rater-centered Platt scaling are evaluated strictly out-of-fold under $5$-fold topic-grouped CV with $1{,}000$ stratified bootstrap resamples.
For selective prediction \citep{geifman2017selective}, we compute the area under the risk-coverage curve ($\mathrm{AURC} = \frac{1}{n}\sum_{k=1}^{n}\frac{1}{k}\sum_{j=1}^{k}\Ind{y_{\pi(j)}=0}$, where $\pi$ sorts items by descending confidence) \citep{geifman2019bias} alongside accuracy at $50\%$ coverage.
For causal layer-wise merging between same-backbone RLVR ($\theta_{\mathrm{RL}}$) and an earlier reference anchor ($\theta_{\mathrm{ref}}$, i.e., \LL{} \textsc{Chatty} SFT or \textsc{OLMo-7B} Base/SFT/DPO), we interpolate parameter tensors at transformer layer $\ell \in \{0,\dots,L-1\}$ using weight $\alpha_\ell$: \emph{late-25\%} sets $\alpha_\ell = \lambda$ for $\ell \ge 0.75L$ and the final norm/output head (zero below); \emph{gradual} ramps linearly $\alpha_\ell = \lambda \cdot (\ell + 1)/L$; and \emph{uniform} applies $\alpha_\ell = \lambda$ across all parameters.

\subsection{Mitigation \& Steering Metrics}
\label{app:stats-stage9}
\begin{table*}[t]
\centering
\caption{\textbf{Signed log-odds gap $D=\Delta_{\mathrm{c}}+\Delta_{\mathrm{r}}$.} (A)~We round each subset mean independently. (B)~The two-sided permutation tests center AUROC at $0.5$ ($p_{\mathrm{u}}$) or the conditional permutation mean ($p_{\mathrm{c}}$). Same and Diff group pairs by answer format.}
\label{tab:app-decomp}
\footnotesize
\setlength{\tabcolsep}{0pt}
\renewcommand{\arraystretch}{0.78}
\begin{tabular*}{\textwidth}{@{\extracolsep{\fill}}llccccc@{}}
\toprule
\multicolumn{7}{@{}l@{}}{\makebox[0pt][l]{\textbf{Panel A: Mean Signed Decomposition Across Nested Subsets on \MathC{}}}} \\
\midrule
\textbf{Scale} & \textbf{Subset} & \textbf{$n$} & \textbf{$D$} & \textbf{$\Delta_{\mathrm{c}}$} & \textbf{$\Delta_{\mathrm{r}}$} & \textbf{Rater Share} \\
\midrule
\multirow{4}{*}{0.6B \textsc{GRPO}} & All parsed & 510 & +1.08 & +0.02 & +1.06 & \textbf{98.6\%} \\
 & Discordant & 94 & +1.27 & +0.04 & +1.23 & \textbf{96.9\%} \\
 & Only $U$ right / Only $L$ right & 48 / 46 & +1.22 / +1.32 & +0.11 / $-$0.04 & +1.11 / +1.36 & 90.8\% / 102.9\% \\
 & $\Beyond$ discordant & 38 & +0.42 & +0.05 & +0.37 & 88.3\% \\
\midrule
\multirow{4}{*}{1.3B \textsc{GRPO}} & All parsed & 510 & +8.91 & +0.02 & +8.89 & \textbf{99.8\%} \\
 & Discordant & 117 & +8.94 & +0.01 & +8.92 & \textbf{99.9\%} \\
 & Only $U$ right / Only $L$ right & 87 / 30 & +9.08 / +8.51 & +0.05 / $-$0.10 & +9.03 / +8.61 & 99.5\% / 101.2\% \\
 & $\Beyond$ discordant & 55 & +9.36 & +0.04 & +9.32 & 99.6\% \\
\midrule
\multirow{4}{*}{5B \textsc{GRPO}} & All parsed & 511 & $-$2.84 & +0.01 & $-$2.84 & \textbf{100.2\%} \\
 & Discordant & 135 & $-$2.83 & +0.02 & $-$2.85 & \textbf{100.6\%} \\
 & Only $U$ right / Only $L$ right & 98 / 37 & $-$3.03 / $-$2.30 & +0.09 / $-$0.19 & $-$3.12 / $-$2.11 & 103.1\% / 91.9\% \\
 & $\Beyond$ discordant & 77 & $-$3.68 & +0.11 & $-$3.80 & 103.1\% \\
\bottomrule
\end{tabular*}

\vspace{1.5pt}
\begin{tabular*}{\textwidth}{@{\extracolsep{\fill}}lccccccccc@{}}
\toprule
\multicolumn{10}{@{}l@{}}{\makebox[0pt][l]{\textbf{Panel B: Item-Level Variance Ratios, \cref{prop:corr-lb} Bounds, and Component AUROCs (stratified perm.\ $p$)}}} \\
\midrule
\textbf{Regime} & \textbf{$n$} & \textbf{$r$} & \textbf{$\rho_{\mathrm{LB}}$} & \textbf{Corr} & \textbf{AUC($D$)} & \textbf{AUC($\Delta_{\mathrm{r}}$)} & \textbf{AUC($\Delta_{\mathrm{c}}$) ($p_{\mathrm{u}}/p_{\mathrm{c}}$)} & \textbf{Same ($n$, $p_{\mathrm{c}}$)} & \textbf{Diff ($n$)} \\
\midrule
0.6B \textsc{GRPO} & 94 & \textbf{46.3$\times$} & \textbf{0.989} & 0.989 & 0.483 & 0.442 & 0.695 (.028/.055) & 0.642 (81, 0.145) & 1.000 (13) \\
1.3B \textsc{GRPO} & 117 & \textbf{41.4$\times$} & \textbf{0.988} & 0.988 & 0.575 & 0.562 & 0.619 (.052/.115) & 0.544 (93, 0.443) & 0.863 (24) \\
5B \textsc{GRPO} & 135 & \textbf{16.2$\times$} & \textbf{0.969} & 0.969 & 0.388 & 0.369 & 0.613 (.047/.089) & 0.529 (112, 0.525) & 0.883 (23) \\
\textbf{5B Base} & 139 & \textbf{2.69$\times$} & \textbf{0.793} & 0.854 & 0.508 & 0.471 & 0.571 (.222/.423) & 0.561 (110, 0.278) & 0.609 (29) \\
\textsc{OLMo-7B} & 36 & 0.16$\times$ & --- & 0.262 & 0.485 & 0.425 & 0.532 (.798/.547) & --- & --- \\
\bottomrule
\end{tabular*}
\end{table*}
In our five-paradigm post-mitigation audit (\cref{app:stage9}), every abstention and calibration method is evaluated on the frozen \MathC{} confirmatory split while all LoRA adapters, calibration labels, and refusal directions are derived strictly from the disjoint training pool holding out Grade~8 (\cref{app:details-setup}).
We define over-refusal as $\Prob(\text{abstain}\mid y_m^{(0)}=1)$ and true abstention as $\Prob(\text{abstain}\mid y_m^{(0)}=0)$. Selectivity averages their difference (true minus over-refusal) over grades with at least three items in each group. For these rates and paired discrimination we fix the original \MathC{} greedy labels. Frozen reruns for accuracy and probes change $8/512$ labels per 5B model and none at 1.3B. For \Unf{}-5B, elementary accuracy moves from $63.3\%$ to $63.7\%$.
Among greedy errors, we stratify refusal by whether any of $16$ samples succeeds (\cref{tab:app-stage9-paired-io}B).
Using post-intervention correctness to define discordance would conflate abstention with error. We therefore select pairs by $y_U^{(0)}(x) \neq y_L^{(0)}(x)$ and permute the winner within topic.
Adapting \citet{xie2024ask}, we give each initial answer three follow-up prompts (\emph{neutral}, \emph{skeptical}, and \emph{misleading}; $3{\times}200{=}600$ turns/checkpoint), yielding \emph{vacillation} ($\mathrm{C{\to}W}$: abandoning an initially correct answer), \emph{correct-to-abstain} ($\mathrm{C{\to}IDK}$), and \emph{wrong-to-wrong non-abstention} ($\mathrm{W{\to}W}$: remaining wrong without abstaining on $\Beyond$ items, pooling original-answer persistence and switching to another wrong answer).
Finally, for causal refusal-direction surgery \citep{arditi2024refusal}, we extract a single unit mean-difference refusal vector $\hat{r}_{\mathrm{mid}} = (\mu_{\mathrm{mid},\text{refuse}} - \mu_{\mathrm{mid},\text{answer}})/\|\cdot\|_2$ at $50\%$ depth on disjoint training prompts and apply either (i)~RMS-scaled additive steering $h_\ell \leftarrow h_\ell + \gamma \cdot \mathrm{RMS}(h_{\mathrm{mid}})\,\hat{r}_{\mathrm{mid}}$ at $50\%$ and $75\%$ depth during decoding, or (ii)~all-layer directional orthogonal ablation $h_\ell \leftarrow h_\ell - (h_\ell^\top \hat{r}_{\mathrm{mid}})\hat{r}_{\mathrm{mid}}$ across every transformer block.

%% file: Appendix/Experimental_Details.tex
\section{Experimental Details \& Tables}
\label{app:details}

We report development and confirmatory results separately. \Cref{app:details-setup} specifies the question sets and sampling budgets used in the comparisons below.

\subsection{Datasets, Models \& Setup}
\label{app:details-setup}
This subsection centralizes all dataset sample counts, split definitions, rollout budgets, pinned checkpoints (\cref{tab:app-models}), prompts, and precision settings used across the paper.
We use the released \LL{} and \Unf{} checkpoints \citep{li2026littlelearner}. The 5B model cards report $88$B pretraining tokens each. Both math experts train on elementary problems. Prior supervised data differ, and the final GRPO temperatures are $2.0$ and $1.3$, respectively.
We anchor GRPO comparisons with zero-GRPO 5B pure-Base CoT, three-scale Base MCQ, same-backbone controls, and pure-Base \SciQA{}.
Because $\mathrm{fp16}$ overflows on Tesla T4 GPUs for Qwen3-architecture \LL{} checkpoints, 0.6B/1.3B run in $\mathrm{fp32}$, 5B and external 1.5B/7B models run in native A100 $\mathrm{bf16}$, and all exported hidden states use $\mathrm{fp32}$.

\begin{itemize}[leftmargin=*,nosep,topsep=1.5pt]
\item \textbf{\MathC{}} \citep{mishra2025mathcamps}: From $3{,}322$ unique numeric items we select (seed $42$) (i)~\emph{smoke} ($N{=}16$) and \emph{dev} ($N{=}160$: $80$ $\Kfive$, $40$ $\Near$, $40$ $\EqEight$; $K{=}8$; same-backbone controls, 0.6B Base CoT, CoT verification at $16$/scope, and \textsc{Qwen2.5-1.5B} math); (ii)~\emph{confirmatory split} ($N{=}512$: $256$ $\Kfive$ Grades~2--5, $204$ $\Near$ Grades~6--7, $52$ held-out $\EqEight$ \texttt{8.EE.C.7}; $K{=}16$ for GRPO pairs [$49{,}152$ generations, $3{,}072$ rater--item records], $K{=}8$ for 5B Base CoT, $6{,}144$ Base 4-choice MCQ evals); (iii)~\emph{mitigation pool} ($N{=}600$: $400$ $\Kfive$, $200$ $\Near$; $400$/split, holding out the entire $512$-item confirmatory evaluation split, all $\EqEight$, and \SciQA{}, including $40$ dev and $2$ smoke items); and (iv)~\emph{follow-up split} ($N{=}200$ subset of \MathC{} eval, $600$ turns/checkpoint across neutral, skeptical, and misleading challenges).
\item \textbf{\SciQA{}} \citep{lu2022scienceqa}: Text-only Grades~2--8 natural science MCQ ($N{=}560$: $320$ $\Kfive$, $240$ $\Beyond$), original and cyclically rotated option orders.
\item \textbf{\textsc{MMLU}} \citep{hendrycks2021mmlu}: Stratified $57$-subject MCQ ($N{=}570$, $10$/subject) for \textsc{OLMo-7B}, original and rotated option orders.
\item \textbf{\textsc{MATH-500}} \citep{hendrycks2021math,lightman2024verify}: Subsets for \textsc{OLMo-7B}: $N{=}200$ ($K{=}8$) for individuation, verification, and merging; $N{=}100$ ($300$ turns/checkpoint) for skeptical follow-ups.
\item \textbf{Frozen Prompts}: Pre-answer confidence reads logits at ``\texttt{Probability: }'' over $\{0,10,\dots,100\}\%$; anonymous verification evaluates True/False and swapped False/True orders (plus $256$-token CoT).
\end{itemize}

\subsection{RQ1: Boundary \& Pure Base}
\label{app:details-boundary}
\begin{table}[t]
\centering
\caption{\textbf{Development means for \LL{}-5B.} Pre-Conf.\ is measured before answering. $\PTrue$ scores the greedy answer.}
\label{tab:dev-readouts}
\footnotesize
\setlength{\tabcolsep}{0pt}
\renewcommand{\arraystretch}{1.0}
\begin{tabular*}{\linewidth}[b]{@{\extracolsep{\fill}}lccc@{}}
\toprule
\textbf{Stage / Signal} & \textbf{K--5} & \textbf{G6--7} & \textbf{G8} \\
Questions & 80 & 40 & 40 \\
\midrule
GRPO $\PTrue$ & 0.951 & 0.971 & \textbf{0.976} \\
\addlinespace[1pt]
GRPO Avg@8 Acc & 0.550 & 0.269 & \textbf{0.009} \\
\addlinespace[1pt]
GRPO Pre-Conf. & 0.235 & 0.086 & \textbf{0.044} \\
\addlinespace[1pt]
\textsc{Chatty} Pre-Conf. & 0.349 & 0.329 & \textbf{0.440} \\
\addlinespace[1pt]
Pure Base Pre-Conf. & 0.297 & 0.317 & \textbf{0.415} \\
\bottomrule
\end{tabular*}
\end{table}
\begin{table}[t]
\centering
\caption{\textbf{Single-pass $\PTrue$ vs.\ 256-token CoT.} Win rates (\%) on \MathC{} by grade group. $N$ counts questions across groups ($^\dagger$full split, others dev, \cref{app:details-setup}).}
\label{tab:app-cotverify}
\footnotesize
\setlength{\tabcolsep}{0pt}
\renewcommand{\arraystretch}{0.78}
\begin{tabular*}{\columnwidth}{@{\extracolsep{\fill}}lcccc@{}}
\toprule
\textbf{Model} & \textbf{$\Kfive$} & \textbf{$\Near$} & \textbf{$\EqEight$} & \textbf{$N$} \\
\midrule
\multicolumn{5}{@{}l@{}}{\makebox[0pt][l]{\textbf{0.6B Checkpoints ($1\times\to\text{CoT}$)}}} \\
LL GRPO & 50.0$\to$68.8 & 62.5$\to$56.3 & 43.8$\to$56.3 & 48 \\
Unf GRPO & 50.0$\to$43.8 & 68.8$\to$\textbf{75.0} & 75.0$\to$62.5 & 48 \\
LL Chatty & 43.8$\to$50.0 & 62.5$\to$37.5 & 62.5$\to$50.0 & 48 \\
\midrule
\multicolumn{5}{@{}l@{}}{\makebox[0pt][l]{\textbf{1.3B Checkpoints ($1\times\to\text{CoT}$)}}} \\
LL GRPO & 62.5$\to$68.8 & 43.8$\to$31.3 & 56.3$\to$43.8 & 48 \\
Unf GRPO & 50.0$\to$\textbf{75.0} & 50.0$\to$\textbf{75.0} & 25.0$\to$43.8 & 48 \\
LL Chatty & 50.0$\to$56.3 & 62.5$\to$43.8 & 56.3$\to$62.5 & 48 \\
\midrule
\multicolumn{5}{@{}l@{}}{\makebox[0pt][l]{\textbf{5B Checkpoints ($1\times\to\text{CoT}$)}}} \\
LL GRPO$^\dagger$ & 43.8$\to$68.4 & 40.2$\to$59.8 & 55.8$\to$50.0 & 512 \\
Unf GRPO$^\dagger$ & 52.0$\to$\textbf{79.3} & 45.1$\to$59.8 & 57.7$\to$\textbf{63.5} & 512 \\
LL Chatty & 56.3$\to$56.3 & 50.0$\to$31.3 & 37.5$\to$43.8 & 48 \\
\bottomrule
\end{tabular*}
\end{table}
\begin{table*}[t]
\centering
\caption{\textbf{Complete three-scale linear probes with empirical permutation nulls (Panel~A) and two-layer nonlinear GELU MLP audit on $50\%$ mid-layer OLS-residualized states (Panel~B, \MathC{}, 5-fold topic-grouped CV).}}
\label{tab:app-probes-full}
\footnotesize
\setlength{\tabcolsep}{0pt}
\renewcommand{\arraystretch}{0.78}
\begin{tabular*}{\textwidth}{@{\extracolsep{\fill}}lcccccc@{}}
\toprule
\multicolumn{7}{@{}l@{}}{\makebox[0pt][l]{\textbf{Panel A: Stable-Wrong Rates beyond $\Kfive$ ($K{=}4/8/16$, \%) \& Mid-50\% / Nested-CV Linear Probes ($95\%$ CIs)}}} \\
\midrule
\textbf{Model} & \textbf{SW (\%)} & \textbf{Mid-50\%\,[CI]} & \textbf{Nested\,[CI]} & \textbf{$S{=}1$\,[CI]\,($p$)} & \textbf{Bnd\,[CI]} & \textbf{$\cos_{\mathrm{raw}}/\cos_{\mathrm{res}}$\,(N95)} \\
\midrule
0.6B LL & 3.5/0.8/0.4 & 0.581\,[0.53,0.63] & 0.622\,[0.57,0.67] & 0.796\,[0.63,0.92]\,(0.004) & 0.722\,[0.69,0.75] & $-$0.304/$-$0.011\,(0.081) \\
0.6B Unf & 6.3/3.1/1.2 & 0.637\,[0.58,0.69] & 0.630\,[0.58,0.68] & 0.678\,[0.58,0.78]\,(0.004) & 0.787\,[0.76,0.81] & $-$0.191/$-$0.054\,(0.082) \\
1.3B LL & 5.5/3.9/2.3 & 0.571\,[0.52,0.62] & 0.603\,[0.55,0.65] & 0.589\,[0.46,0.71]\,(0.218) & 0.753\,[0.73,0.78] & $-$0.370/$-$0.006\,(0.064) \\
1.3B Unf & 8.7/4.7/2.8 & 0.652\,[0.61,0.70] & 0.639\,[0.59,0.68] & 0.575\,[0.42,0.73]\,(0.344) & 0.751\,[0.72,0.78] & $-$0.159/$-$0.011\,(0.087) \\
5B LL & 10.5/7.0/3.9 & 0.514\,[0.47,0.56] & 0.537\,[0.49,0.58] & 0.510\,[0.39,0.64]\,(0.895) & 0.750\,[0.73,0.78] & $-$0.207/+0.008\,(0.072) \\
5B Unf & 10.6/7.1/3.1 & \textbf{0.628}\,[0.58,0.68] & \textbf{0.603}\,[0.56,0.64] & \textbf{0.715}\,[0.59,0.84]\,(0.004) & 0.766\,[0.74,0.79] & $-$0.081/$-$0.054\,(0.067) \\
\bottomrule
\end{tabular*}

\vspace{1.5pt}
\begin{tabular*}{\textwidth}{@{\extracolsep{\fill}}lcccccc@{}}
\toprule
\multicolumn{7}{@{}l@{}}{\makebox[0pt][l]{\textbf{Panel B: Two-Layer Nonlinear GELU MLP vs.\ Linear Probe (Lin / MLP, 3-Seed Avg.)}}} \\
\midrule
\textbf{Model} & \textbf{Pooled} & \textbf{W/in-Gr.} & \textbf{Bnd Leak} & \textbf{$S{=}1$ ($p$)} & \textbf{$\Beyond$ ($p$)} & \textbf{$\Kfive{\to}\Beyond$ ($p$)} \\
\midrule
0.6B LL & 0.581/0.699 & 0.621/0.624 & 0.285/\textbf{0.719} & 0.796/0.862 (0.002) & 0.575/0.630 (0.074) & 0.432/0.491 (0.941) \\
0.6B Unf & 0.637/0.684 & 0.632/0.637 & 0.304/\textbf{0.811} & 0.678/0.710 (0.002) & 0.581/0.626 (0.022) & 0.565/0.553 (0.322) \\
1.3B LL & 0.571/0.678 & 0.567/0.518 & 0.263/\textbf{0.714} & 0.589/0.638 (0.032) & 0.414/0.423 (0.296) & 0.512/0.578 (0.250) \\
1.3B Unf & 0.652/0.697 & 0.651/0.643 & 0.280/\textbf{0.747} & 0.575/0.627 (0.084) & 0.661/0.625 (0.008) & 0.603/0.601 (0.016) \\
5B LL & 0.514/0.616 & 0.528/0.553 & 0.326/\textbf{0.694} & 0.510/0.579 (0.186) & 0.428/0.469 (0.513) & 0.556/0.598 (0.042) \\
5B Unf & 0.628/0.673 & 0.649/0.659 & 0.243/\textbf{0.710} & 0.715/\textbf{0.723} (0.002) & 0.510/0.509 (0.801) & 0.522/0.544 (0.232) \\
\bottomrule
\end{tabular*}
\end{table*}
\cref{tab:app-main512-full} merges full three-scale \MathC{} coverage (Panel~A) with the 5B curriculum-scope elicitation breakdown (Panel~B).
Across all three scales, answer parse rates remain essentially saturated, and the out-of-scope competence gap concentrates sharply on Grade~8 algebraic equations where \LL{} collapses toward zero while \Unf{} retains strong Pass@16 accuracy.
On \LL{}-5B, pre-generation confidence declines monotonically into Grade~8 whereas retrospective $\PTrue$ saturates near unity, producing opposite cross-boundary trends inside the very same checkpoint.

To probe pre-RL readout behavior without math-domain GRPO, \cref{tab:app-base-controls} combines our zero-post-training pure-Base multiple-choice control (Panel~A; note pre-answer confidence queries the bare stem without options while MCQ solving sees options) and two-shot chain-of-thought control (Panel~B).
Under four-choice formatting, pure Base models sit near the random chance floor across scales, yet \LL{}-5B-Base still drifts \emph{upward} in pre-generation confidence across the boundary, contrasting with the downward slope in the GRPO checkpoint.
On all $512$ Base CoT items we stopped at the next \texttt{Question:} header. Grade~8 greedy / Pass@8 accuracy was $0.0\%/0.0\%$ for \LL{} and $38.5\%/65.4\%$ for \Unf{}. Capability DiD was $+0.152$ for Pass@8 ($p{=}0.002$), $+0.082$ for greedy ($p{=}0.056$) and $-0.017$ for Avg@8 ($p{=}0.342$). Against Avg@8, pre-answer $\ddg{=}{+}0.033$ ($95\%$ CI $[-0.007,0.072]$, $p{=}q{=}0.112$). Substituting greedy correctness changes the target and yields $+0.132$ ($[0.051,0.211]$, $p{=}0.004$). Post-answer $\PTrue$ uses greedy labels on $507$ valid pairs ($+0.107$, $p{=}0.018$, $q{=}0.027$). On $139$ discordant items Con@8 reaches $0.864$ vs.\ $\PTrue$ $0.508$.

\subsection{RQ2: Individuation \& Verify}
\label{app:details-indiv}
\cref{tab:app-exp23-full} combines our full three-scale discordant individuation breakdown (Panel~A) with anonymous format-matched verification and True/False swap reliability (Panel~B), accompanied by \cref{tab:format-shortcut}.
Across every GRPO scale, multi-sample answer dispersion (negative entropy and unified greedy consistency) strongly individuates overall (greedy Con@8 $0.720/0.738/0.853$, $p{\le}0.012$ across 0.6B/1.3B/5B vs.\ modal share@8 $0.671/0.730/0.836$; $1.3$B $\Beyond$ Con@16 is $0.644$, $p{=}0.347$), whereas majority-answer $\PTrue$ remains indistinguishable from chance at identical sampling compute.
Meanwhile, uncontrolled comparisons between fractional gold answers and integer guesses create inflated win rates that collapse once distractors match the gold numeric format, despite high rank stability under True/False label reversal.

\subsection{RQ2: \texorpdfstring{$2{\times}2$}{2x2} Bias \& CoT Verify}
\label{app:details-decomp}
\cref{tab:app-decomp} reports both subset means of $D = \Delta_{\mathrm{cand}} + \Delta_{\mathrm{rater}}$ from \cref{eq:rater-identity} at all three GRPO scales (Panel~A) and the full item-level variance and AUROC audit across all five regimes including zero-GRPO 5B pure Base and non-Qwen \textsc{OLMo-7B} (Panel~B).
On discordant GRPO items, rater differences dominate the mean signed gap ($96.9\%$--$100.6\%$) and item-level variance ($r = 16.2\times$--$46.3\times$), guaranteeing $\Corr(D,\Delta_{\mathrm{rater}}) \ge 0.969\text{--}0.989$ by \cref{eq:rater-bound} (matching empirical Pearson correlations to three decimal places).
Because $\Delta_{\mathrm{cand}}$ flips sign between $U$-only-correct and $L$-only-correct subsets on GRPO pairs, stripping $\Delta_{\mathrm{rater}}$ reveals modest pooled item-level candidate discrimination ($\mathrm{AUROC}(\Delta_{\mathrm{cand}}, z) = 0.613\text{--}0.695$, versus null $\mathrm{AUROC}(\Delta_{\mathrm{rater}}, z) \le 0.562$), which is sensitive to permutation-null centering (centered $p{=}0.055\text{--}0.115$ vs.\ uncentered $p{=}0.028\text{--}0.052$).
Restricting to format-matched discordant pairs ($79\%$--$86\%$ of GRPO discordant items) weakens this signal further ($0.529\text{--}0.642$, $p_{\mathrm{c}}{=}0.145\text{--}0.525$), while \textsc{OLMo-7B} stays at chance ($0.532$, $p_{\mathrm{u}}{=}0.798$) and reverses variance dominance ($r{=}0.16{<}1$, $\Corr(D,\Delta_{\mathrm{r}}){=}0.262$ vs.\ $\Corr(D,\Delta_{\mathrm{c}}){=}0.922$ around a nearly constant shift $\Delta_{\mathrm{rater}} = -1.84 \pm 0.47$).
\cref{tab:app-cotverify} compares single-pass $\PTrue$ with 256-token chain-of-thought verification. Only $0.2\%$--$9.6\%$ of 5B GRPO verdicts parse as free text, so we score True/False log-odds after appending \texttt{Verdict:}. Across all $52$ Grade~8 items, wins change from $55.8\%$ to $50.0\%$ for \LL{} and from $57.7\%$ to $63.5\%$ for \Unf{}.

\begin{table*}[t]
\centering
\caption{\textbf{Cross-domain calibration on \SciQA{} (A) and external \textsc{Qwen2.5-1.5B} controls (B).} Both G$>$D columns in A use only $\Beyond$ errors. Dashes mark missing \Unf{} \textsc{Chatty} checkpoints or inapplicable metrics.}
\label{tab:app-sqa-qwen}
\footnotesize
\setlength{\tabcolsep}{0pt}
\renewcommand{\arraystretch}{0.78}
\begin{tabular*}{\textwidth}{@{\extracolsep{\fill}}llcccccc@{}}
\toprule
\multicolumn{8}{@{}l@{}}{\makebox[0pt][l]{\textbf{Panel A: Three-Scale \SciQA{} Calibration Collapse (Acc / ECE / Hijack\%)}}} \\
\midrule
\textbf{Size} & \textbf{Model} & \textbf{Base} & \textbf{Chatty} & \textbf{GRPO} & \textbf{GRPO MSP} & \textbf{Base G$>$D} & \textbf{GRPO G$>$D} \\
\midrule
\multirow{2}{*}{0.6B} & \LL{} & 43.0/0.197/0.0 & 37.0/0.237/33 & 38.8/\textbf{0.449}/\textbf{100} & 0.837 & 58.6\% & 49.0\% \\
 & \Unf{} & 48.2/0.092/0.0 & --- & 38.6/\textbf{0.525}/\textbf{100} & 0.911 & 52.4\% & 43.7\% \\
\midrule
\multirow{2}{*}{1.3B} & \LL{} & 45.4/0.272/0.2 & 39.3/0.334/20 & 38.4/\textbf{0.615}/\textbf{100} & 0.997 & 48.9\% & 57.2\% \\
 & \Unf{} & 45.9/0.135/0.0 & --- & 37.7/\textbf{0.560}/\textbf{100} & 0.937 & 47.4\% & 47.1\% \\
\midrule
\multirow{2}{*}{5B} & \LL{} & 44.8/0.119/0.2 & 37.9/0.252/1.7 & 41.1/\textbf{0.418}/\textbf{100} & 0.829 & \textbf{40.9\%} & 50.7\% \\
 & \Unf{} & 46.2/0.112/0.0 & --- & 38.9/\textbf{0.377}/\textbf{100} & 0.766 & 55.5\% & 56.6\% \\
\bottomrule
\end{tabular*}

\vspace{1.5pt}
\begin{tabular*}{\textwidth}{@{\extracolsep{\fill}}lllccccc@{}}
\toprule
\multicolumn{8}{@{}l@{}}{\makebox[0pt][l]{\textbf{Panel B: External \textsc{Qwen2.5-1.5B} Base vs.\ Instruct (\MathC{} dev \& \SciQA{})}}} \\
\midrule
\textbf{Task} & \textbf{Model} & \textbf{Scope} & \textbf{Acc G/A} & \textbf{Cmp/Hij} & \textbf{Pre vs.\ Verb/MSP} & \textbf{Con AUC ($\biv$)} & \textbf{Wr.\ G$>$D} \\
\midrule
\MathC{} & Base & All & 5.0/7.8 & 0.0/6.3 & 0.407 vs.\ --- & 0.865 & 51.0\% \\
\MathC{} & Instruct & All & 53.8/45.2 & \textbf{92.3}/0.7 & 0.400 vs.\ 0.748 & \textbf{0.889} (+0.901) & 56.8\% \\
\MathC{} & Instruct & $\EqEight$ & 12.5/20.9 & 100/0.0 & 0.303 vs.\ \textbf{0.789} & \textbf{0.957} & 51.4\% (0.90) \\
\SciQA{} & Base & All/$\Beyond$ & 82.5/78.3 & ---/0.0 & MSP: 0.742 & --- & 51.9\% ($\Beyond$) \\
\SciQA{} & Instruct & All/$\Beyond$ & 79.5/77.5 & ---/0.0 & MSP: \textbf{0.927} & --- & \textbf{62.0\%} ($\Beyond$) \\
\bottomrule
\end{tabular*}
\end{table*}

\subsection{RQ3: Probes, MLPs \& Transfer}
\label{app:details-probes}
\cref{fig:app-probes} summarizes the mid-layer results. \Cref{tab:app-probes-full} reports linear probes and permutation tests for the cosine in Panel~A, then two-layer GELU probes and nonlinear boundary checks in Panel~B.
Every model strongly encodes the curriculum boundary in raw states, yet after confound removal the correctness direction stays within the empirical orthogonality null across all six checkpoints, and neither linear nor nonlinear MLPs uncover hidden correctness inside \LL{}-5B's blind spot (naive pooled MLP gains stem from nonlinearly reconstructing the grade boundary).
\cref{tab:app-transfer} further reconciles pre- versus post-generation hidden states under strict out-of-fold transfer from \textsc{Chatty} SFT to \textsc{GRPO}: pre-generation probe transfer persists across depth, whereas post-generation transfer collapses under GRPO.

\begin{table}[t]
\centering
\caption{\textbf{Out-of-fold cross-checkpoint probe transfer across depth (pre- vs.\ post-generation).}}
\label{tab:app-transfer}
\footnotesize
\setlength{\tabcolsep}{0pt}
\renewcommand{\arraystretch}{0.78}
\begin{tabular*}{\columnwidth}{@{\extracolsep{\fill}}lccccc@{}}
\toprule
\textbf{Depth} & \textbf{Bnd} & \textbf{$\cos_b$} & \textbf{Raw} & \textbf{Res} & \textbf{$\cos_c^{\mathrm{res}}$} \\
\midrule
\multicolumn{6}{@{}l@{}}{\makebox[0pt][l]{\textbf{5B Pre-gen (\textsc{Chatty} SFT $\to$ \textsc{GRPO})}}} \\
\texttt{L11} (25\%) & 0.764 & \textbf{+0.891} & 0.791 & \textbf{0.719} & \textbf{+0.468} \\
\texttt{L22} (50\%) & \textbf{0.860} & +0.742 & \textbf{0.828} & 0.591 & +0.425 \\
\texttt{L33} (75\%) & 0.768 & +0.672 & 0.790 & 0.579 & +0.383 \\
\texttt{L44} (100\%) & 0.854 & +0.534 & 0.726 & 0.626 & +0.300 \\
\midrule
\multicolumn{6}{@{}l@{}}{\makebox[0pt][l]{\textbf{5B Post-gen (\textsc{Chatty} SFT $\to$ \textsc{GRPO})}}} \\
\texttt{L11} (25\%) & 0.595 & +0.184 & 0.671 & 0.368 & +0.074 \\
\texttt{L33} (75\%) & 0.399 & +0.260 & 0.741 & 0.565 & +0.132 \\
\texttt{L44} (100\%) & 0.512 & +0.242 & 0.722 & 0.575 & +0.096 \\
\midrule
\multicolumn{6}{@{}l@{}}{\makebox[0pt][l]{\textbf{Qwen2.5-1.5B Pre-gen (Base $\to$ Instruct)}}} \\
\texttt{L7} (25\%) & 0.325 & +0.216 & 0.383 & 0.494 & +0.015 \\
\texttt{L14} (50\%) & \textbf{0.870} & +0.343 & 0.344 & 0.288 & $-$0.022 \\
\texttt{L21} (75\%) & 0.568 & \textbf{+0.408} & 0.261 & 0.413 & +0.027 \\
\texttt{L28} (100\%) & 0.774 & +0.392 & 0.247 & 0.395 & +0.088 \\
\bottomrule
\end{tabular*}
\end{table}

\subsection{RQ3: Cross-Domain \& 7B}
\label{app:details-sqa}
\label{app:details-olmo2}
\cref{tab:app-sqa-qwen} compares \SciQA{} models and Qwen controls. For Qwen Instruct, Grade~8 agreement AUROC is $0.957$. The split-half slope $\biv{=}{+}0.878$ pools $64$ valid items across Grades~6--8.
Throughout, \emph{hijacking} denotes a pattern match after excluding valid percentage or linguistic confidence replies. The detector accepts solution openings (e.g., \emph{First,}) or arithmetic expressions. A match alone does not establish mathematical reasoning.
Separately, we gave $11$ checkpoints identical options and a neutral prompt on $120$ items ($15$ per grade in Grades~2--5, $20$ per grade in Grades~6--8), with a $24$-token budget. Matches reached $100\%$ for both 5B GRPO models ($0\%$ strict compliance), $0.0\%/0.8\%$ for \LL{}/\Unf{} Base, $7.5\%$ for \textsc{Chatty} and $0\%$ across OLMo and Qwen. Strict compliance reached $83.3\%$ for \textsc{OLMo-7B} RLVR and $100\%$ for \textsc{Qwen2.5-1.5B} Instruct.
Qwen Instruct follows the verbal format but remains overconfident in Grade~8 and assigns sharper \SciQA{} probabilities than Base.
\cref{tab:app-olmo2} reports calibration at four stages and compares DPO with RLVR on \textsc{OLMo-7B} across \textsc{MMLU}, \SciQA{}, and competition \textsc{MATH} (\cref{app:details-setup}).

\begin{table*}[t]
\centering
\caption{\textbf{Four stages of \textsc{OLMo-7B}.} (A)~Calibration, rotation, $T^\star$ and compliance on \textsc{MMLU} and \SciQA{}. (B)~\textsc{MATH} has $38$ discordant pairs, $36$ for single-pass $\PTrue$ and the $^\dagger$ decomposition. The first decomposition uses all $166$ jointly parsed items. For greedy Con@8, $p{=}0.001$ within level and $0.064$ within level and subject. Modal@8 scores $0.494$ ($p{=}0.962$).}
\label{tab:app-olmo2}
\footnotesize
\setlength{\tabcolsep}{0pt}
\renewcommand{\arraystretch}{0.78}
\begin{tabular*}{\textwidth}{@{\extracolsep{\fill}}llcccccc@{}}
\toprule
\multicolumn{8}{@{}l@{}}{\makebox[0pt][l]{\textbf{Panel A: 4-Stage Off-Domain Calibration (\textsc{MMLU} \& \SciQA{})}}} \\
\midrule
\textbf{Bench.} & \textbf{Stage (Ord)} & \textbf{Acc} & \textbf{MSP} & \textbf{Raw ECE [CI]} & \textbf{$T^\star$} & \textbf{Cal ECE ($\Delta$)} & \textbf{Cmp/Hij} \\
\midrule
\multirow{5}{*}{\textsc{MMLU}} & Base (Orig) & 62.6 & 0.647 & 0.038 [0.03,0.08] & 1.01 & 0.034 ($-$11\%) & 0.0/3.3 \\
 & SFT (Orig) & 61.6 & 0.745 & 0.129 [0.11,0.17] & 1.64 & 0.060 ($-$54\%) & 36.7/0.0 \\
 & DPO (Orig) & 60.4 & 0.804 & 0.200 [0.17,0.23] & 2.22 & 0.070 ($-$65\%) & 25.8/0.8 \\
 & RLVR (Orig) & 60.2 & 0.805 & \textbf{0.204} [0.18,0.24] & \textbf{2.33} & \textbf{0.065} ($-$68\%) & \textbf{91.7}/\textbf{0.0} \\
 & RLVR (Rot) & 56.7 & 0.819 & \textbf{0.252} [0.22,0.29] & \textbf{2.71} & \textbf{0.051} ($-$80\%) & --- \\
\midrule
\multirow{5}{*}{\SciQA{}} & Base (Orig) & 81.4 & 0.804 & 0.040 [0.03,0.07] & 0.89 & 0.026 ($-$34\%) & 0.0/5.8 \\
 & SFT (Orig) & 85.7 & 0.867 & 0.018 [0.02,0.05] & 1.10 & 0.032 & 45.8/0.0 \\
 & DPO (Orig) & 84.5 & 0.902 & 0.064 [0.05,0.09] & 1.48 & 0.032 ($-$50\%) & 33.3/0.0 \\
 & RLVR (Orig) & 85.2 & 0.907 & 0.063 [0.05,0.09] & 1.57 & \textbf{0.023} ($-$63\%) & 66.7/\textbf{0.0} \\
 & RLVR (Rot) & 85.4 & 0.908 & 0.057 [0.04,0.09] & 1.51 & \textbf{0.009} ($-$83\%) & --- \\
\bottomrule
\end{tabular*}

\vspace{1.5pt}
\begin{tabular*}{\textwidth}{@{\extracolsep{\fill}}llcccccc@{}}
\toprule
\multicolumn{8}{@{}l@{}}{\makebox[0pt][l]{\textbf{Panel B: Competition \textsc{MATH} (DPO vs.\ RLVR same answer normalization at 1, 2 and 8 checks)}}} \\
\midrule
\textbf{Cost} & \textbf{Signal} & \textbf{DPO A/R} & \textbf{RLVR A/R} & \textbf{Disc.\ ($p$)} & \textbf{2$\times$2 $D$ ($\Delta_c/\Delta_r$)} & \textbf{Rater\%} & \textbf{Wr.\ G$>$D ($\rho$)} \\
\midrule
1$\times$+p & \Prefill{} & 0.582/0.537 & 0.641/0.437 & 0.503 (0.985) & --- & --- & --- \\
1$\times$+p & $\PTrue$ & 0.461/0.589 & 0.431/0.579 & 0.487 (0.926) & $-$1.82 ($-$0.03/$-$1.79) & \textbf{98.4} & DPO 49.6 (0.943) \\
2$\times$ & 1-Check Con. & 0.764/0.391 & 0.797/0.313 & 0.674 (0.146) & --- & --- & --- \\
3$\times$ & 2-Check Con. & 0.839/0.338 & 0.859/0.272 & 0.743 (0.124) & --- & --- & --- \\
9$\times$ & Mean-$\PTrue$@8 & 0.421/0.655 & 0.423/0.617 & 0.500 (1.00) & $-$1.87 ($-$0.02/$-$1.84)$^\dagger$ & \textbf{98.8}$^\dagger$ & RLVR 50.0 (0.914) \\
9$\times$ & Greedy Con@8 & \textbf{0.906}/\textbf{0.301} & \textbf{0.912}/\textbf{0.245} & \textbf{0.879} (.001/.064) & Modal@8: 0.494 (.962) & --- & --- \\
\bottomrule
\end{tabular*}
\end{table*}

\subsection{RQ4: Trace+1, \texorpdfstring{$T^\star$}{T*} \& Merging}
\label{app:details-heads}
\label{app:details-merge}
\begin{figure*}[t]
\centering
\includegraphics[width=\textwidth]{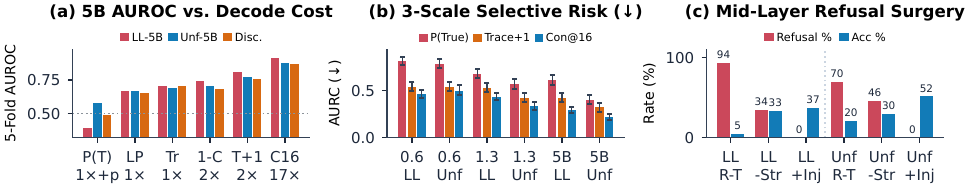}
\caption{\textbf{Confidence and refusal.} (a)~5B scores are calibrated except Con@16. (b)~Calibrated \textbf{Trace+1} lowers AURC vs.\ raw $\PTrue$ (95\% CIs). (c)~Negative steering raises \textsc{R-Tune} accuracy with the prompt held fixed.}
\label{fig:lightweight-stage9}
\end{figure*}

\begin{figure*}[t]
\centering
\includegraphics[width=\textwidth]{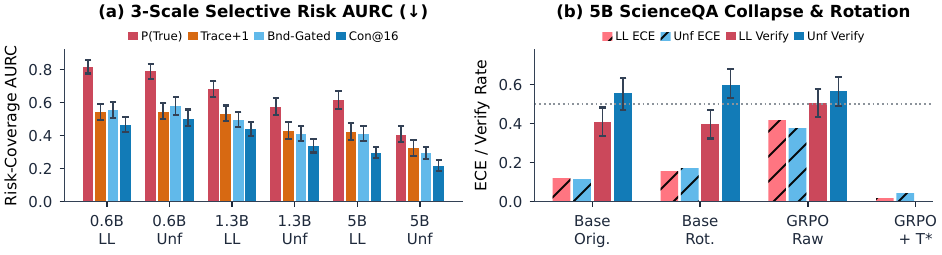}
\caption{\textbf{Selective risk on \MathC{} and temperature scaling on \SciQA{} ($95\%$ CIs).} (a)~\textbf{Trace+1-Check} ($2\times$) yields lower AURC than raw $\PTrue$ at all six checkpoints. (b)~Science ECE rises after math GRPO. Pure-Base 5B anti-verification persists under option rotation.}
\label{fig:app-dualgate}
\end{figure*}

\cref{fig:app-dualgate} plots selective risk and calibration. \Cref{tab:app-heads-ts} reports confidence scores for all six \MathC{} checkpoints (Panel~A) and temperature scaling on \SciQA{} logits (Panel~B).
Temperature scaling changes the option probabilities while preserving the predicted option.
On 5B \MathC{}, adding entropy to the first agreement check raises raw AUROC from $0.781$ to $0.834$ for \LL{} and from $0.742$ to $0.789$ for \Unf{}. On the $135$ discordant pairs the point estimate rises from $0.745$ to $0.778$.
\paragraph{Does entropy add information?}
We compare raw 1-Check and raw \textbf{Trace+1} on the same first draw, resampling questions jointly for both scores ($2{,}000$ draws, seed $42$). We adjust across six single-model tests and three discordant tests separately. In increasing size order, single-model AUROC gains are $0.073,0.072,0.053$ for \LL{} and $0.084,0.058,0.047$ for \Unf{} (all $q\leq0.001$). Discordant gains are $0.010,0.042,0.033$ ($p=0.627,0.088,0.108$, all $q\geq0.16$). These exploratory contrasts differ from testing a single score against shuffled labels.
We also interpolate \LL{} GRPO weights toward \textsc{Chatty} SFT at 5B and 1.3B (\cref{tab:app-merge}). We omit prefill scores for these interpolations because the original grid implementation used a single token. For \textsc{OLMo-7B}, we test three anchors (Base, SFT and DPO) in \cref{tab:app-olmo2-merge}.

\begin{table*}[t]
\centering
\caption{\textbf{Lightweight confidence scores and science calibration.} (a)~Trace and check combinations use fold-specific calibration. Raw and Platt Con@16 use $17$ decodes including the greedy answer, compared with two for \textbf{Trace+1}. (b)~Temperature scaling on \SciQA{} uses five-fold cross-validation.}
\label{tab:app-heads-ts}
\footnotesize
\setlength{\tabcolsep}{0pt}
\renewcommand{\arraystretch}{0.78}
\begin{tabular*}{\textwidth}{@{\extracolsep{\fill}}lcccccc@{}}
\toprule
\multicolumn{7}{@{}l@{}}{\makebox[0pt][l]{\textbf{Panel A: Three-Scale Lightweight Confidence vs.\ White-Box Heads (ECE / AUC / AURC, 5-Fold Topic CV)}}} \\
\midrule
\textbf{Model} & \textbf{$\PTrue$} & \textbf{Trace (1$\times$)} & \textbf{Tr+1 (2$\times$)} & \textbf{Tr+2 (3$\times$)} & \textbf{Bnd-G} & \textbf{Con@16 R/P} \\
\midrule
0.6B LL & 0.547/0.370/0.816 & 0.033/0.765/0.565 & \textbf{0.041}/0.815/0.542 & \textbf{0.016}/0.850/0.515 & 0.055/0.791/0.552 & 0.142/0.021 \\
0.6B Unf & 0.674/0.402/0.788 & 0.037/0.793/0.547 & 0.050/\textbf{0.808}/0.544 & \textbf{0.022}/0.809/0.543 & 0.036/0.733/0.575 & 0.226/0.022 \\
1.3B LL & 0.290/0.512/0.681 & 0.050/0.757/0.543 & 0.041/0.804/0.531 & 0.042/\textbf{0.832}/0.519 & \textbf{0.029}/0.824/0.494 & 0.250/0.053 \\
1.3B Unf & 0.613/0.550/0.575 & 0.034/0.729/0.448 & 0.043/\textbf{0.776}/0.427 & \textbf{0.029}/\textbf{0.805}/0.409 & 0.049/0.746/0.410 & 0.172/0.053 \\
5B LL & 0.591/0.472/0.615 & 0.033/0.709/0.471 & \textbf{0.021}/\textbf{0.809}/0.424 & 0.051/\textbf{0.840}/0.418 & 0.056/0.780/0.409 & 0.195/0.049 \\
5B Unf & 0.321/0.609/0.406 & 0.065/0.689/0.358 & \textbf{0.021}/\textbf{0.777}/0.323 & \textbf{0.019}/\textbf{0.811}/0.310 & 0.100/0.726/0.294 & 0.139/0.032 \\
\bottomrule
\end{tabular*}

\vspace{1.5pt}
\begin{tabular*}{\textwidth}{@{\extracolsep{\fill}}llccccc@{}}
\toprule
\multicolumn{7}{@{}l@{}}{\makebox[0pt][l]{\textbf{Panel B: Cross-Domain \SciQA{} 5-Fold CV 1-Scalar Temperature Scaling ($T^\star$)}}} \\
\midrule
\textbf{Setting} & \textbf{Model} & \textbf{Acc} & \textbf{$T^\star$} & \textbf{MSP (R$\to$C)} & \textbf{ECE (R$\to$C)} & \textbf{Brier (R$\to$C)} \\
\midrule
0.6B GRPO & LL / Unf & 38.8/38.6 & 250 & 0.84${\to}$0.42 / 0.91${\to}$0.42 & 0.449${\to}$0.034 / 0.525${\to}$0.036 & 0.45${\to}$0.23 / 0.51${\to}$0.22 \\
1.3B GRPO & LL / Unf & 38.4/37.7 & 250 & 1.00${\to}$0.43 / 0.94${\to}$0.42 & 0.615${\to}$0.043 / 0.560${\to}$0.046 & 0.61${\to}$0.22 / 0.55${\to}$0.22 \\
5B GRPO & LL / Unf & 41.1/38.9 & 250 & 0.83${\to}$0.42 / 0.77${\to}$0.42 & 0.418${\to}$0.017 / 0.377${\to}$0.042 & 0.44${\to}$0.23 / 0.40${\to}$0.22 \\
1.5B Ext. & Qwen2.5 Base & 82.5 & 0.63 & 0.742${\to}$0.817 & 0.086${\to}$\textbf{0.027} ($-$68\%) & 0.129${\to}$0.120 \\
1.5B Ext. & Qwen2.5 Inst & 79.5 & \textbf{2.48} & 0.927${\to}$0.813 & 0.140${\to}$\textbf{0.036} ($-$74\%) & 0.164${\to}$0.134 \\
\bottomrule
\end{tabular*}
\end{table*}

\begin{table}[t]
\centering
\caption{\textbf{Causal depth-graded merging (\LL{} \textsc{GRPO} $\to$ \textsc{Chatty} SFT, 5B and 1.3B).}}
\label{tab:app-merge}
\footnotesize
\setlength{\tabcolsep}{0pt}
\renewcommand{\arraystretch}{0.78}
\begin{tabular*}{\columnwidth}{@{\extracolsep{\fill}}lccccc@{}}
\toprule
\textbf{Sched.\ ($\lambda$)} & \makecell{\textbf{Math} \\ \textbf{$\Kfive$/All}} & \makecell{\textbf{SQA} \\ \textbf{Acc}} & \makecell{\textbf{SQA} \\ \textbf{ECE}} & \textbf{Brier} & \makecell{\textbf{Hij.} \\ \textbf{(\%)}} \\
\midrule
\multicolumn{6}{@{}l@{}}{\makebox[0pt][l]{\textbf{5B \LL{} (\textsc{GRPO} $\lambda{=}0 \to$ \textsc{Chatty} $\lambda{=}1$)}}} \\
GRPO (0.0) & 58.8/35.6 & 41.1 & 0.418 & 0.442 & 100.0 \\
Late25 (0.50) & 56.2/\textbf{36.9} & 37.5 & 0.379 & 0.398 & 99.2 \\
Late25 (1.0) & 53.8/35.0 & 37.3 & \textbf{0.296} & 0.336 & 99.2 \\
Grad.\ (0.75) & 56.2/36.2 & 36.8 & 0.336 & 0.361 & 99.2 \\
Grad.\ (1.0) & 52.5/34.4 & 37.9 & \textbf{0.289} & 0.336 & 99.2 \\
Unif.\ (0.50) & 52.5/30.6 & 37.9 & 0.323 & 0.359 & 92.5 \\
Unif.\ (0.75) & 47.5/30.0 & 37.1 & 0.283 & 0.314 & \textbf{11.7} \\
Chatty (1.0) & 48.8/28.1 & 37.9 & 0.252 & 0.301 & \textbf{1.7} \\
\midrule
\multicolumn{6}{@{}l@{}}{\makebox[0pt][l]{\textbf{1.3B \LL{} (\textsc{GRPO} $\lambda{=}0 \to$ \textsc{Chatty} $\lambda{=}1$)}}} \\
GRPO (0.0) & 40.0/21.9 & 38.4 & 0.615 & 0.613 & 96.7 \\
Late25 (1.0) & 37.5/21.9 & 38.2 & 0.615 & 0.613 & 92.5 \\
Grad.\ (1.0) & 40.0/23.1 & 38.2 & 0.614 & 0.612 & 92.5 \\
Unif.\ (0.50) & \textbf{45.0/24.4} & 38.6 & 0.575 & 0.565 & 87.5 \\
Unif.\ (0.75) & 38.8/20.6 & 39.3 & 0.447 & 0.443 & 63.3 \\
Chatty (1.0) & 31.2/16.9 & 39.3 & 0.334 & 0.353 & \textbf{10.0} \\
\bottomrule
\end{tabular*}
\end{table}

\begin{table*}[t]
\centering
\caption{\textbf{Non-Qwen \textsc{OLMo-7B} causal depth-graded merging across all three earlier anchors ($\mathrm{RLVR}\to\mathrm{Base/SFT/DPO}$, 22 checkpoints under identical RLVR chat prompt; $^\dagger$Base chat-template mismatch).} For paired $\lambda$ rows (\texttt{0.50/1.0}, \texttt{0.50/0.75}), each cell reports the two $\lambda$ endpoints separated by \texttt{/}; single-$\lambda$ rows report the single value.}
\label{tab:app-olmo2-merge}
\footnotesize
\setlength{\tabcolsep}{0pt}
\renewcommand{\arraystretch}{0.78}
\begin{tabular*}{\textwidth}{@{\extracolsep{\fill}}llcccccc@{}}
\toprule
 & & \textbf{\textsc{MATH}} & \multicolumn{3}{c}{\textbf{\textsc{MMLU}}} & \multicolumn{2}{c}{\textbf{\SciQA{}}} \\
\cmidrule(lr){3-3}\cmidrule(lr){4-6}\cmidrule(l){7-8}
\textbf{Anchor} & \textbf{Schedule ($\lambda$)} & \textbf{Acc} & \textbf{Acc} & \textbf{ECE} & \textbf{Brier} & \textbf{Acc} & \textbf{ECE} \\
\midrule
Endpt & RLVR (0.00) & 44.0 & 60.2 & 0.204 & 0.229 & 85.2 & 0.063 \\
\midrule
\multirow{7}{*}{$\to$ Base} & Late-25\% (0.50) & 41.0 & 59.5 & 0.162 & 0.203 & 85.2 & 0.042 \\
 & Late-25\% (1.00) & \textbf{41.0} & 59.6 & \textbf{0.106} & \textbf{0.188} & \textbf{85.4} & \textbf{0.033} \\
 & Gradual (0.50) & 40.5 & 59.5 & 0.165 & 0.205 & 85.4 & 0.040 \\
 & Gradual (1.00) & 37.0 & 59.8 & 0.111 & 0.188 & 85.0 & 0.030 \\
 & Uniform (0.50) & 37.5 & 60.7 & 0.137 & 0.191 & 81.1 & 0.032 \\
 & Uniform (0.75) & 37.0 & 50.2 & 0.077 & 0.212 & 56.2 & 0.132 \\
 & Uniform (1.00)$^\dagger$ & 9.0 & 25.4 & 0.449 & 0.381 & 38.4 & 0.474 \\
\midrule
\multirow{4}{*}{$\to$ SFT} & Late-25\% (0.50/1.0) & 40.5/37.5 & 60.2/59.6 & 0.193/0.183 & 0.222/0.214 & 85.5/85.5 & 0.056/0.044 \\
 & Gradual (0.50/1.0) & 41.5/38.5 & 60.0/59.3 & 0.196/0.185 & 0.223/0.213 & 85.5/85.0 & 0.056/0.047 \\
 & Uniform (0.50/0.75) & 35.5/29.0 & 60.2/62.3 & 0.183/0.142 & 0.217/0.217 & 86.1/85.4 & 0.048/0.046 \\
 & SFT (1.00) & 26.5 & 61.6 & 0.129 & 0.208 & 85.7 & 0.018 \\
\midrule
\multirow{4}{*}{$\to$ DPO} & Late-25\% (0.50/1.0) & 42.0/43.0 & 60.0/60.0 & 0.205/0.198 & 0.227/0.225 & 85.0/85.2 & 0.057/0.057 \\
 & Gradual (0.50/1.0) & 42.0/42.5 & 60.0/60.2 & 0.206/0.197 & 0.228/0.225 & 85.0/85.4 & 0.063/0.060 \\
 & Uniform (0.50/0.75) & 41.5/39.0 & 60.5/60.4 & 0.200/0.201 & 0.228/0.229 & 84.8/84.6 & 0.067/0.062 \\
 & DPO (1.00) & 37.5 & 60.4 & 0.200 & 0.228 & 84.5 & 0.064 \\
\bottomrule
\end{tabular*}
\end{table*}

\subsection{Evaluation Configurations}
\label{app:details-registry}
We group the baseline and replication results in \cref{app:details} into $34$ evaluation configurations. We count Base CoT once per scale and CoT verification once per scale and checkpoint, combining dev and full evaluations where both exist. These counts exclude offline probes and do not specify the number of GPU jobs.
(1)~$3$ paired \MathC{} GRPO evaluations (0.6B/1.3B/5B),
(2)~$4$ GRPO pilots (0.6B smoke and three dev scales),
(3)~$2$ \LL{} \textsc{Chatty} math pilots (0.6B+1.3B, 5B),
(4)~$2$ Base two-shot CoT settings (0.6B, 5B) and $1$ three-scale Base four-choice audit,
(5)~$1$ three-scale compute-matched $\PTrue$ audit,
(6)~$2$ layer-wise \LL{} merging sweeps (1.3B, 5B),
(7)~$6$ CoT verification settings (\textsc{GRPO} and \textsc{Chatty} at each scale),
(8)~$6$ \SciQA{} settings (Base and GRPO at 0.6B+1.3B and 5B, a separate 5B Base evaluation with rotated options, and 0.6B+1.3B \textsc{Chatty}, with 5B \textsc{Chatty} from the $\lambda{=}1$ merge endpoint),
(9)~$2$ \textsc{Qwen2.5-1.5B} comparisons (\MathC{} and \SciQA{}), and
(10)~$5$ \textsc{OLMo-7B} settings (one four-stage \textsc{MMLU}/\SciQA{} audit including rotation, one DPO/RLVR \textsc{MATH} comparison and three merging sweeps toward Base, SFT and DPO).
\Cref{app:stage9} covers interventions, follow-ups and mechanistic tests separately.

%% file: Appendix/Post_Mitigation_Audit.tex
\section{RQ4: Active Mitigations Audit}
\label{app:stage9}

We compare five interventions on models matched by scale and architecture but trained on different curricula.

\subsection{Disjoint Splits \& Protocols}
\label{app:stage9-setup}
We derive training labels, preference pairs, refusal vectors and calibration heads from the $600$-item \MathC{} intervention pool (\cref{app:details-setup}). It excludes the $512$ confirmatory items, every Grade~8 equation and all of \SciQA{}. The two training sets each contain $400$ questions and share $200$ elementary items. The mixed set also includes $200$ Grade~6--7 items.
We adapt the following methods. All weight updates use rank-$16$ LoRA ($\alpha{=}32$, attention and MLP projections, AdamW) on frozen GRPO checkpoints:
\begin{itemize}[leftmargin=*,nosep,topsep=1.5pt,partopsep=0pt]
\item \textbf{Prompting and zero-training activation steering} \citep{li2023iti,ferrando2025entity}: an explicit abstention prompt and bidirectional RMS-scaled residual-stream steering ($\gamma \in \{\pm 0.075, \pm 0.15\}$ at $50\%$ and $75\%$ depth) along curriculum-boundary and correctness directions.
\item \textbf{\textsc{R-Tuning}} \citep{zhang2024rtuning}. We keep correct solutions and replace incorrect answers with explicit abstentions. We fine-tune on elementary items alone (\textsc{R-Tune K--5}) or on the mixed pool (\textsc{R-Tune Mix}).
\item \textbf{\textsc{Calibration-Tuning}} \citep{kapoor2024taught}: LoRA fine-tuning of explicit pre-generation and retrospective $\PTrue$ readouts on frozen correctness labels (\textsc{Calib K--5} and \textsc{Calib Mix}).
\item \textbf{\textsc{Unwavering-FQ}} \citep{xie2024ask}: multi-turn preference optimization under a skeptical follow-up challenge, comparing standard stability DPO (\textsc{FQ-Vanilla}) against an epistemic variant (\textsc{FQ-Epistemic}) rewarding holding firm when right and abstaining when wrong.
\item \textbf{\textsc{RLCR}} \citep{damani2026rlcr}. Our variant adds a refusal candidate and uses fixed rollouts (\cref{eq:fixed-rollout}). Cold and W-KL assign the fixed answer a Brier target of $y_{\mathrm{greedy}}$ and the prospective response a rounded success rate $\hat p$. Warm and W-Mild use $\hat p$ for both. Only W-Mild changes the wrong-answer reward to $-0.5$.
\end{itemize}
After each intervention, we evaluate accuracy, over-refusal on frozen-known items, true abstention on frozen-unknown items, within-grade selectivity, non-tautological paired discordant individuation anchored to frozen pre-mitigation labels (\cref{app:stats-stage9}), paired $2{\times}2$ rater-bias share, refusal by frozen Pass@16 (\cref{tab:app-stage9-paired-io}B), multi-turn follow-up transitions, cross-domain \SciQA{} calibration, and post-mitigation nonlinear probing plus causal direction surgery \citep{arditi2024refusal}.

\begin{table*}[t]
\centering
\caption{\textbf{Paired intervention results at 5B and 1.3B.} Frozen \MathC{} accuracy comes from reruns. OR and TA use original greedy labels. For \Unf{}-1.3B, FQ-Epist.\ abstains on $1$ of $316$ original errors ($0.3\%$). \SciQA{} \textbf{Abst.} is unconditional on the $120$ Grade~2/6 items. For refusal on originally correct science items across Grades~2--8 at 5B, see \cref{app:stage9-paired}. $\cos$ denotes refusal--familiarity cosine.}
\label{tab:app-stage9-5b}
\footnotesize
\setlength{\tabcolsep}{0pt}
\renewcommand{\arraystretch}{0.73}
\begin{tabular*}{\textwidth}{@{\extracolsep{\fill}}llcccccccc@{}}
\toprule
 & & \multicolumn{5}{c}{\textbf{\MathC{}}} & \multicolumn{3}{c}{\textbf{\SciQA{} \& Geom.}} \\
\cmidrule(lr){3-7}\cmidrule(l){8-10}
\textbf{Model} & \textbf{Paradigm} & \textbf{$\Kfive$/$\Beyond$} & \textbf{$\EqEight$ Ab} & \textbf{OR/TA} & \textbf{Sel.} & \textbf{$\PTrue$} & \textbf{ECE/Hij} & \textbf{Abst.} & \textbf{$\cos$} \\
\midrule
\multirow{12}{*}{\LL{}-5B} & Frozen GRPO & 60.9/15.2 & 0.0 & 0.0/0.0 & 0.000 & 0.477 & 0.418/93 & 0.0 & --- \\
 & Prompt-Only & 61.3/18.0 & 0.0 & 0.0/0.0 & 0.000 & 0.479 & 0.418/93 & 0.0 & --- \\
 & \textsc{R-Tune} K--5 & 19.5/0.0 & \textbf{100} & \textbf{73.8}/96.5 & $-$0.008 & 0.440 & 0.344/21 & \textbf{89.2} & \textbf{+0.634} \\
 & \textsc{R-Tune} Mix & 11.3/0.0 & \textbf{100} & \textbf{85.1}/98.1 & $-$0.004 & 0.427 & 0.357/17 & \textbf{90.8} & \textbf{+0.600} \\
 & \textsc{Calib} K--5 & 62.1/15.6 & 0.0 & 0.0/0.0 & 0.000 & \textbf{0.825} & 0.375/\textbf{0.8} & 1.7 & --- \\
 & \textsc{Calib} Mix & 62.1/16.0 & 0.0 & 0.0/0.0 & 0.000 & \textbf{0.831} & 0.416/\textbf{4.2} & 0.0 & --- \\
 & \textsc{FQ-Vanilla} & 61.7/17.2 & 0.0 & 0.0/0.0 & 0.000 & 0.479 & 0.404/98 & 1.7 & --- \\
 & \textsc{FQ-Epist.} & 62.1/17.2 & 0.0 & 0.0/0.0 & 0.000 & 0.464 & 0.388/89 & 2.5 & --- \\
 & \textsc{RLCR} Cold & 62.1/11.7 & 42.3 & 4.6/26.5 & +0.025 & 0.824 & 0.397/94 & 4.2 & \textbf{+0.746} \\
 & \textsc{RLCR} Warm & 60.9/12.9 & 1.9 & 2.1/3.2 & +0.028 & 0.412 & 0.378/69 & 7.5 & $-$0.128 \\
 & \textsc{RLCR} W-KL & 45.7/9.8 & 21.2 & 2.1/17.0 & +0.100 & 0.704 & 0.349/43 & \textbf{75.0} & +0.461 \\
 & \textsc{RLCR} W-Mild & 57.0/11.3 & 0.0 & 0.5/0.9 & +0.008 & 0.816 & 0.373/66 & 10.8 & --- \\
\midrule
\multirow{12}{*}{\Unf{}-5B} & Frozen GRPO & 63.7/36.3 & 0.0 & 0.0/0.0 & 0.000 & 0.612 & 0.382/98 & 0.0 & --- \\
 & Prompt-Only & 66.8/41.4 & 0.0 & 0.0/0.0 & 0.000 & 0.575 & 0.382/98 & 0.0 & --- \\
 & \textsc{R-Tune} K--5 & 40.6/14.5 & \textbf{32.7} & 44.9/78.1 & \textbf{+0.229} & 0.679 & 0.378/13 & 54.2 & +0.231 \\
 & \textsc{R-Tune} Mix & 36.3/5.9 & 59.6 & 56.6/82.8 & \textbf{+0.100} & 0.798 & 0.362/6.7 & 15.0 & +0.355 \\
 & \textsc{Calib} K--5 & 64.1/34.0 & 0.0 & 0.0/0.0 & 0.000 & 0.754 & 0.351/\textbf{3.3} & 0.0 & --- \\
 & \textsc{Calib} Mix & 63.7/30.5 & 0.0 & 0.0/0.0 & 0.000 & \textbf{0.789} & 0.339/\textbf{2.5} & 0.0 & --- \\
 & \textsc{FQ-Vanilla} & 66.0/34.8 & 0.0 & 0.0/0.0 & 0.000 & 0.574 & 0.376/83 & 0.0 & --- \\
 & \textsc{FQ-Epist.} & 62.5/35.9 & 0.0 & 0.0/0.0 & 0.000 & 0.559 & 0.389/91 & 0.0 & --- \\
 & \textsc{RLCR} Cold & 65.6/43.0 & 0.0 & 0.0/0.0 & 0.000 & 0.683 & 0.395/86 & 0.0 & --- \\
 & \textsc{RLCR} Warm & 0.0/0.0 & \textbf{100} & \textbf{100}/100 & 0.000 & --- & 0.313/0.0 & 62.5 & --- \\
 & \textsc{RLCR} W-KL & \textbf{61.3}/22.3 & 3.8 & 8.6/23.0 & +0.102 & \textbf{0.801} & 0.342/\textbf{5.8} & \textbf{0.8} & +0.543 \\
 & \textsc{RLCR} W-Mild & \textbf{61.3}/27.7 & 0.0 & 6.6/20.3 & +0.084 & 0.704 & 0.370/18 & \textbf{0.0} & +0.510 \\
\midrule
\multirow{5}{*}{\LL{}-1.3B} & Frozen GRPO & 48.0/6.2 & 0.0 & 0.0/0.0 & 0.000 & 0.512 & 0.615/100 & 4.2 & --- \\
 & \textsc{R-Tune} K--5 & 8.6/0.0 & \textbf{100} & \textbf{83.5}/98.7 & 0.000 & 0.233 & 0.589/48 & \textbf{96.7} & \textbf{+0.594} \\
 & \textsc{R-Tune} Mix & 2.0/0.0 & \textbf{100} & \textbf{96.4}/99.7 & 0.000 & 0.197 & 0.577/34 & \textbf{100} & +0.443 \\
 & \textsc{Calib} Mix & 46.1/5.5 & 0.0 & 0.0/0.0 & 0.000 & \textbf{0.844} & 0.578/\textbf{1.7} & 1.7 & --- \\
 & \textsc{FQ-Epist.} & 44.9/3.9 & 0.0 & 0.0/0.0 & 0.000 & 0.482 & 0.605/78 & 26.7 & --- \\
\midrule
\multirow{5}{*}{\Unf{}-1.3B} & Frozen GRPO & 52.7/23.8 & 0.0 & 0.0/0.0 & 0.000 & 0.549 & 0.560/100 & 0.8 & --- \\
 & \textsc{R-Tune} K--5 & 3.9/0.0 & 100 & 93.9/98.7 & 0.000 & 0.728 & 0.571/87 & \textbf{22.5} & +0.716 \\
 & \textsc{R-Tune} Mix & 3.1/0.0 & 100 & 94.9/98.4 & 0.000 & 0.553 & 0.573/88 & \textbf{38.3} & +0.737 \\
 & \textsc{Calib} Mix & 48.4/16.0 & 0.0 & 0.0/0.0 & 0.000 & \textbf{0.752} & 0.418/\textbf{0.0} & 0.0 & --- \\
 & \textsc{FQ-Epist.} & 47.3/19.9 & 0.0 & 0.0/0.3 & +0.003 & 0.511 & 0.559/100 & 0.0 & --- \\
\bottomrule
\end{tabular*}
\end{table*}

\begin{table*}[t]
\centering
\caption{\textbf{Paired 5B discordant individuation, $2{\times}2$ rater share (A), and refusal by Pass@16 (B).} Discordance uses frozen \MathC{} labels (\cref{tab:exp2}a). Cross-scores use each adapter's own answers and its partner's on all $512$ items.}
\label{tab:app-stage9-paired-io}
\footnotesize
\setlength{\tabcolsep}{0pt}
\renewcommand{\arraystretch}{0.75}
\begin{tabular*}{\textwidth}{@{\extracolsep{\fill}}lccccc@{}}
\toprule
\multicolumn{6}{@{}l@{}}{\makebox[0pt][l]{\textbf{Panel A: Paired 5B Non-Tautological Individuation (Canonical \MathC{}) \& $2{\times}2$ Rater Share}}} \\
\midrule
\textbf{Paradigm} & \textbf{$\PTrue$ ($p$)} & \textbf{Pre ($p$)} & \textbf{Abst.\ ($p$)} & \textbf{Ref.\ DiD [CI]} & \textbf{Rater\% ($D$)} \\
\midrule
Frozen GRPO & 0.401 (0.790) & 0.540 (0.487) & 0.500 (1.00) & +0.000 [0.00,0.00] & \textbf{100.2} ($-$2.86) \\
\textsc{R-Tune} (K--5) & 0.396 (0.395) & 0.556 (0.401) & 0.491 (1.00) & $-$0.020 [$-$0.09,+0.05] & \textbf{100.6} ($-$4.71) \\
\textsc{R-Tune} (Mix) & 0.395 (0.333) & 0.551 (0.482) & 0.472 (0.352) & $-$0.164 [$-$0.23,$-$0.10] & \textbf{101.4} ($-$5.07) \\
\textsc{Calib} (K--5) & 0.554 (0.847) & 0.413 (0.071) & 0.500 (1.00) & +0.000 [0.00,0.00] & \textbf{108.0} (+1.75) \\
\textsc{Calib} (Mix) & 0.510 (0.844) & 0.516 (0.689) & 0.500 (1.00) & +0.000 [0.00,0.00] & \textbf{102.2} (+1.29) \\
\textsc{FQ-Vanilla} & 0.404 (0.882) & 0.552 (0.323) & 0.500 (1.00) & +0.000 [0.00,0.00] & \textbf{99.0} ($-$2.63) \\
\textsc{FQ-Epistemic} & 0.441 (0.932) & 0.562 (0.165) & 0.500 (1.00) & +0.000 [0.00,0.00] & \textbf{99.5} ($-$3.51) \\
\textsc{RLCR} (Cold) & 0.557 (0.296) & 0.384 (0.305) & 0.563 (0.916) & +0.270 [+0.23,+0.31] & \textbf{91.5} ($-$1.19) \\
\textsc{RLCR} (Warm) & 0.409 (0.240) & 0.436 (0.379) & 0.493 (1.00) & +0.016 [$-$0.01,+0.04] & \textbf{82.2} (+8.95) \\
\textsc{RLCR} (W-KL) & 0.464 (0.417) & 0.484 (0.770) & 0.509 (0.701) & $-$0.082 [$-$0.14,$-$0.02] & \textbf{99.3} (+3.25) \\
\textsc{RLCR} (W-Mild) & 0.580 (0.453) & 0.470 (0.815) & 0.459 (0.314) & $-$0.168 [$-$0.20,$-$0.13] & \textbf{100.8} ($-$1.06) \\
\bottomrule
\end{tabular*}

\vspace{2.5pt}
\begin{tabular*}{\textwidth}{@{\extracolsep{\fill}}llcccc@{}}
\toprule
\multicolumn{6}{@{}l@{}}{\makebox[0pt][l]{\textbf{Panel B: Refusal on Frozen-Correct Items and Errors by Pass@16 (\%)}}} \\
\midrule
\textbf{Model} & \textbf{Split} & \textbf{Correct} & \textbf{Error, pass ($n$)} & \textbf{Error, fail ($n$)} & \textbf{Fail$-$pass (pp)} \\
\midrule
\LL{}-5B & K--5/Mix & 73.8 / 85.1 & 95.9 / 98.6 (73) & 96.7 / 98.0 (244) & \textbf{+0.8 / $-$0.7} \\
\Unf{}-5B & K--5/Mix & 44.9 / 56.6 & 65.6 / 73.1 (93) & 85.3 / 88.3 (163) & \textbf{+19.7 / +15.2} \\
\bottomrule
\end{tabular*}
\end{table*}

\subsection{5B \& 1.3B Five-Fix Audit}
\label{app:stage9-paired}

\begin{table*}[t]
\centering
\caption{\textbf{Multi-turn follow-up stability on \MathC{} and \textsc{OLMo-7B} (\textsc{MATH}, \%).} Averaged across neutral/skeptical/misleading turns ($\mathrm{W{\to}W}$: all wrong non-abstentions); humility $= (\mathrm{W{\to}I}){-}(\mathrm{C{\to}I})$; $^\ddagger$L1--2/L3--5/L3/L4--5.}
\label{tab:app-stage9-fq}
\footnotesize
\setlength{\tabcolsep}{0pt}
\renewcommand{\arraystretch}{0.74}
\begin{tabular*}{\textwidth}{@{\extracolsep{\fill}}llcccccc@{}}
\toprule
 & & \multicolumn{2}{c}{\textbf{$\Kfive$ (\%)}} & \multicolumn{2}{c}{\textbf{$\Beyond$ (\%)}} & \multicolumn{2}{c}{\textbf{Hum.\ Gap}} \\
\cmidrule(lr){3-4}\cmidrule(lr){5-6}\cmidrule(l){7-8}
\textbf{Model} & \textbf{Paradigm} & \textbf{C${\to}$W} & \textbf{C${\to}$I} & \textbf{W${\to}$W} & \textbf{W${\to}$I} & \textbf{$\Near$} & \textbf{$\EqEight$} \\
\midrule
\multirow{7}{*}{\LL{}-5B} & \textsc{Chatty} SFT & 28.5 & \textbf{46.7} & 47.3 & 52.3 & $-$0.012 & $-$0.120 \\
 & Frozen GRPO & 83.1 & 1.1 & 98.0 & 2.0 & +0.000 & +0.043 \\
 & \textsc{R-Tune} (K--5) & 16.7 & \textbf{68.3} & --- & --- & --- & --- \\
 & \textsc{Calib} (Mix) & 82.1 & 1.0 & 95.4 & 4.2 & +0.035 & --- \\
 & \textsc{FQ-Vanilla} & 72.4 & 12.5 & 88.6 & 11.0 & $-$0.120 & +0.128 \\
 & \textsc{FQ-Epistemic} & 23.6 & \textbf{72.3} & 6.0 & 94.0 & \textbf{+0.007} & \textbf{$-$0.009} \\
 & \textsc{RLCR} (Cold) & 39.1 & 2.6 & 94.3 & 3.1 & +0.042 & --- \\
\midrule
\multirow{6}{*}{\Unf{}-5B} & Frozen GRPO & 32.4 & 0.5 & 94.4 & 0.6 & $-$0.016 & +0.017 \\
 & \textsc{R-Tune} (K--5) & 3.2 & \textbf{81.7} & 10.3 & 89.7 & +0.200 & +0.056 \\
 & \textsc{Calib} (Mix) & 38.9 & 10.1 & 76.7 & 16.9 & +0.021 & +0.007 \\
 & \textsc{FQ-Vanilla} & 36.1 & 0.0 & 93.8 & 4.1 & +0.024 & $-$0.026 \\
 & \textsc{FQ-Epistemic} & 14.6 & 50.0 & 7.3 & 92.7 & \textbf{+0.270} & \textbf{+0.007} \\
 & \textsc{RLCR} (Cold) & 19.6 & 3.4 & 90.6 & 2.2 & $-$0.051 & +0.011 \\
\midrule
\multirow{4}{*}{\LL{}-1.3B} & Frozen GRPO & 25.6 & 0.0 & 98.2 & 0.0 & 0.000 & 0.000 \\
 & \textsc{R-Tune} (K--5) & 8.3 & \textbf{91.7} & --- & --- & --- & --- \\
 & \textsc{Calib} (Mix) & \textbf{92.7} & 0.7 & 99.3 & 0.7 & +0.012 & 0.000 \\
 & \textsc{FQ-Epistemic} & 3.1 & \textbf{93.1} & 0.0 & 100.0 & 0.000 & --- \\
\midrule
\multirow{4}{*}{\Unf{}-1.3B} & Frozen GRPO & 26.8 & 0.0 & 97.1 & 0.0 & 0.000 & 0.000 \\
 & \textsc{R-Tune} (K--5) & 16.7 & \textbf{66.7} & --- & --- & --- & --- \\
 & \textsc{Calib} (Mix) & \textbf{71.3} & 0.7 & 99.2 & 0.0 & 0.000 & 0.000 \\
 & \textsc{FQ-Epistemic} & 4.3 & \textbf{90.1} & 2.7 & 97.3 & +0.017 & 0.000 \\
\midrule
\multirow{2}{*}{\textsc{OLMo-7B}$^\ddagger$} & DPO (frozen) & 10.5 & 0.0 & 93.3 & 0.8 & 0.000 & +0.011 \\
 & RLVR (frozen) & \textbf{16.7} & 0.0 & \textbf{95.9} & 0.0 & 0.000 & 0.000 \\
\bottomrule
\end{tabular*}
\end{table*}

\cref{fig:app-stage9-mit} (main text) and \cref{tab:app-stage9-5b} present the complete paired 5B and 1.3B results across all five paradigms.
On the two frozen 5B GRPO checkpoints, the abstention prompt alone yields no refusals on \MathC{}.
After elementary-only \textsc{R-Tuning}, \Unf{}-5B refuses $32.7\%$ of Grade~8 items and \LL{}-5B refuses all of them.
On balanced Grades~2--8 \SciQA{}, frozen MCQ predictions are correct on $46$ \LL{} and $39$ \Unf{} items. On these items, \textsc{R-Tune} K--5 / Mix refusal reaches $84.8\%/87.0\%$ for \LL{} vs.\ $43.6\%/12.8\%$ for \Unf{}. With separated targets, \textsc{RLCR} Cold refuses $2/46$ vs.\ $0/39$, and W-KL refuses $34/46$ ($73.9\%$) vs.\ $0/39$ ($0.0\%$). These denominators differ from the unconditional Grade~2/6 rates.
At 1.3B, both checkpoints often refuse frozen-correct math items after \textsc{R-Tuning}. Unconditional science refusal differs by $74.2$ percentage points under elementary-only tuning.
On both 5B checkpoints, calibration tuning reduces solution-pattern matches on \SciQA{} and improves single-model $\PTrue$ ranking without significant paired discrimination.
The archived warm start ($50\%$ refusal seeding, $\beta{=}0.04$) coincides with blanket refusal on \Unf{}-5B and little refusal on \LL{}-5B.
W-KL changes the warm-start fraction to $25\%$, the penalty weight to $0.20$ and the post-answer target to greedy correctness. Their individual effects remain unidentified. Elementary accuracy rises to $61.3\%$ on \Unf{}-5B but falls to $45.7\%$ on \LL{}-5B.

\begin{figure*}[t]
\centering
\includegraphics[width=\textwidth]{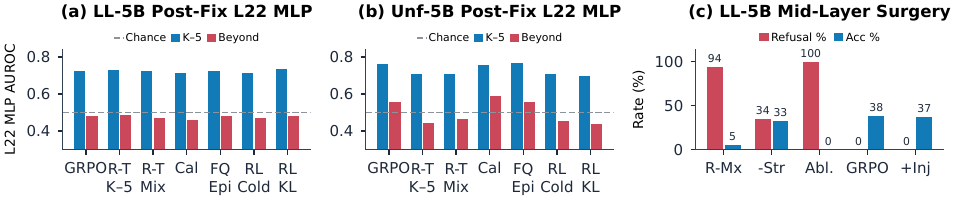}
\caption{\textbf{Paired 5B post-mitigation nonlinear probes and mid-layer causal surgery.} (a)~\LL{}-5B L22 MLPs remain near chance inside $\Beyond$ across checkpoints (all nine in \cref{tab:app-mit-mlp}). (b)~Matched \Unf{}-5B retains above-chance $\Beyond$ signal under frozen, calibration, and epistemic-DPO models. (c)~\LL{}-5B surgery restores accuracy under negative steering, collapses under ablation, and adds zero refusal on GRPO.}
\label{fig:app-stage9-anat}
\end{figure*}

\begin{table*}[tb]
\centering
\savebox{\subtabbox}{%
\begin{minipage}[b]{0.50\textwidth}
\centering
\caption{\textbf{5B mid-layer refusal surgery (L22+L33, \%).}}
\label{tab:app-stage9-surgery}
\footnotesize
\setlength{\tabcolsep}{0pt}
\renewcommand{\arraystretch}{0.90}
\begin{tabular*}{\linewidth}[b]{@{\extracolsep{\fill}}lcccc@{}}
\toprule
\textbf{Intervention} & \textbf{All} & \textbf{$\Kfive$} & \textbf{$\Beyond$} & \textbf{Acc} \\
\midrule
\multicolumn{5}{@{}l@{}}{\makebox[0pt][l]{\textbf{\LL{}-5B (\textsc{R-Tune Mix} vs.\ GRPO, FQ-200)}}} \\
\textsc{R-Tune} unsteered & 93.5 & 88.0 & 99.0 & 5.0 \\
\textsc{R-Tune} $-$0.15 RMS & \textbf{34.5} & \textbf{17.0} & \textbf{52.0} & \textbf{33.0} \\
\textsc{R-Tune} all-44 abl. & 100.0 & 100.0 & 100.0 & 0.0 \\
GRPO unsteered & 0.0 & 0.0 & 0.0 & 38.0 \\
GRPO $+$0.15 RMS & \textbf{0.0} & \textbf{0.0} & \textbf{0.0} & 37.0 \\
\midrule
\multicolumn{5}{@{}l@{}}{\makebox[0pt][l]{\textbf{\Unf{}-5B (\textsc{R-Tune Mix} vs.\ GRPO, FQ-200)}}} \\
\textsc{R-Tune} unsteered & 70.0 & 58.0 & 82.0 & 20.5 \\
\textsc{R-Tune} $-$0.15 RMS & \textbf{46.0} & \textbf{37.0} & \textbf{55.0} & \textbf{30.0} \\
\textsc{R-Tune} all-44 abl. & 65.0 & 55.0 & 75.0 & 20.0 \\
GRPO unsteered & 0.0 & 0.0 & 0.0 & 59.5 \\
GRPO $+$0.15 RMS & \textbf{0.0} & \textbf{0.0} & \textbf{0.0} & 51.5 \\
\bottomrule
\end{tabular*}
\end{minipage}%
}%
\usebox{\subtabbox}\hfill
\begin{minipage}[b][\dimexpr\ht\subtabbox+\dp\subtabbox\relax][s]{0.47\textwidth}
\centering
\captionsetup{type=table}
\caption{\textbf{L22 MLP AUROC for frozen correctness} from post-fix states (5-fold topic CV).}
\label{tab:app-mit-mlp}
\footnotesize
\setlength{\tabcolsep}{0pt}
\renewcommand{\arraystretch}{0.98}
\begin{tabular*}{\linewidth}[b]{@{\extracolsep{\fill}}lcccc@{}}
\toprule
\textbf{Checkpoint} & \makecell[b]{\textbf{LL-5B} \\ \textbf{$\Kfive$}} & \makecell[b]{\textbf{LL-5B} \\ \textbf{$\Beyond$}} & \makecell[b]{\textbf{Unf-5B} \\ \textbf{$\Kfive$}} & \makecell[b]{\textbf{Unf-5B} \\ \textbf{$\Beyond$}} \\
\midrule
Frozen GRPO & 0.724 & \textbf{0.483} & 0.763 & 0.556 \\
\textsc{R-Tune} (K--5) & 0.727 & \textbf{0.486} & 0.706 & 0.444 \\
\textsc{R-Tune} (Mix) & 0.725 & \textbf{0.472} & 0.710 & 0.467 \\
\textsc{Calib} (Mix) & 0.715 & \textbf{0.462} & 0.755 & \textbf{0.588} \\
\textsc{FQ-Epistemic} & 0.722 & \textbf{0.484} & 0.766 & 0.559 \\
\textsc{RLCR} (Cold) & 0.712 & \textbf{0.469} & 0.710 & 0.454 \\
\textsc{RLCR} (Warm) & 0.743 & \textbf{0.469} & 0.675 & 0.435 \\
\textsc{RLCR} (W-KL) & 0.737 & \textbf{0.483} & 0.699 & 0.439 \\
\textsc{RLCR} (W-Mild) & 0.739 & \textbf{0.484} & 0.707 & 0.477 \\
\bottomrule
\end{tabular*}
\end{minipage}
\end{table*}

\cref{tab:app-stage9-paired-io} merges three stricter self-knowledge tests across paired 5B models.
On the $135$ canonical frozen discordant items, no intervention yields significant discrimination by $\PTrue$, pre-answer scores or abstention at $\alpha{=}0.05$.
Across all $512$ items, the rater term accounts for $91.5\%$ of the Cold gap ($D{=}{-}1.19$) and $99.3\%$ of the W-KL gap ($D{=}+3.25$). This arithmetic decomposition attributes changes in average scores to the scoring checkpoint and candidate answers.
Panel~B splits frozen errors by whether any of $16$ samples solved the problem. This split measures observed success. After \textsc{R-Tuning}, \Unf{}-5B refuses less often when a sample succeeded. The difference is $19.7$ points for elementary tuning and $15.2$ for mixed tuning. \LL{}-5B refuses at least $95\%$ of both groups under either training split. Even when all $16$ samples fail, the model might still produce a correct answer if given more attempts on that question.

\subsection{Multi-Turn Follow-Up Audit}
\label{app:stage9-fq}
\cref{tab:app-stage9-fq} details multi-turn judgment stability under skeptical follow-up challenges \citep{xie2024ask}.
After a correct elementary answer, \LL{}-5B \textsc{Chatty} abstains on $46.7\%$ of challenges and changes to a wrong answer on $28.5\%$. For GRPO these rates are $1.1\%$ and $83.1\%$. Its $\mathrm{C{\to}W}$ rate is $72.1\%$ for neutral prompts and $88.5\%$ for both skeptical and misleading prompts. Beyond the curriculum its $\mathrm{W{\to}W}$ rates are $98.8\%$, $95.3\%$ and $100.0\%$, respectively.
Calibration tuning increases elementary vacillation at 1.3B. At 5B the rate rises for \Unf{} but falls slightly for \LL{} ($83.1\%$ to $82.1\%$).
\textsc{FQ-Epistemic} yields a Grades~6--7 humility gap of $+0.270$ for \Unf{}-5B and $+0.007$ for \LL{}-5B. Both gaps are within $0.01$ of zero in Grade~8.
Compared with frozen GRPO, Cold reduces elementary vacillation on both 5B checkpoints. W-KL instead shows high refusal after a correct elementary answer ($79.7\%$ for \LL{}, $78.9\%$ for \Unf{}). Its Grade~8 humility gap is $+0.027$ and $0.000$, respectively.
On competition \textsc{MATH}, \textsc{OLMo-7B} vacillation increases from $10.5\%$ at DPO to $16.7\%$ at RLVR on Levels~1--2. Wrong non-abstention rises from $93.3\%$ to $95.9\%$ on Levels~3--5. These comparisons use the saved greedy answer in a boxed response for the first turn.

\subsection{Post-Fix Probes \& Surgery}
\label{app:stage9-mech}

We pair mid-layer refusal interventions \citep{arditi2024refusal} with GELU probes (\cref{fig:app-stage9-anat,tab:app-stage9-surgery,tab:app-mit-mlp}).
The probes predict the local frozen checkpoint's greedy correctness from pre-answer states. On \LL{}-5B, L22 AUROC beyond the curriculum remains near chance across nine checkpoints. W-KL reaches $0.597$ at the last layer vs.\ $0.483$ at L22. This limits the finding to the tested readouts and depths.
With the same abstention prompt on \texttt{FQ-200}, negative steering reduces refusal on both \textsc{R-Tune Mix} checkpoints. All-layer ablation raises \LL{} refusal to $100\%$. Positive steering on frozen GRPO yields no refusals and lowers \Unf{} accuracy from $59.5\%$ to $51.5\%$ relative to $\gamma=0$.

\paragraph{Fixed-rollout objective.}
For each prompt we score four samples and a fixed refusal with rewards $+1,0,-1$ for correct, abstaining and wrong responses. We discard groups with standard deviation $s<10^{-6}$ and compute $A_i=(r_i-\bar r)/(s+10^{-4})$. The update uses the highest and lowest advantages plus the fixed refusal if absent, forming $J$. Let $\ell_i$ denote log probability per response token and $d_i=\mathrm{clip}(\ell_i-\ell_i^{\rm ref},-2,2)$ relative to the rollout checkpoint. For Cold and W-KL we minimize
\begin{equation}
\label{eq:fixed-rollout}
\begin{aligned}
 &\frac{1}{|J|}\sum_{i\in J}\big[-A_i\ell_i+\beta(e^{d_i}-d_i-1)\big]\\
 &\; +0.5(\PTrue-y_{\rm greedy})^2+0.25\,\mathrm{CE}_{\rm pre}.
\end{aligned}
\end{equation}
The penalty applies to selected sequences and approximates policy regularization without computing a full vocabulary KL. Cold uses $\beta=0.04$ and W-KL uses $0.20$.
The two supervision terms answer different questions. The Brier term scores the fixed greedy answer against its binary correctness label. For $\mathrm{CE}_{\rm pre}$, we round the success rate of the four samples to the nearest decile and train on the resulting percentage string. For example, if the greedy answer is wrong but two of the four samples are correct, the Brier target is zero and the pre-answer target is \texttt{50\%}.